\documentclass[10pt,twocolumn,letterpaper]{article}
\usepackage[OT1]{fontenc}%

\usepackage[pagenumbers]{cvpr}      %

\definecolor{cvprblue}{rgb}{0.21,0.49,0.74}
\usepackage[pagebackref,breaklinks,colorlinks,allcolors=cvprblue]{hyperref}

\usepackage{algorithm}
\usepackage{algpseudocode}
\usepackage{multirow}
\usepackage[capitalize]{cleveref}
\usepackage{amsthm}
\usepackage{capt-of}
\newtheorem{proposition}{Proposition}

\newcommand{\bx}{\mathbf{x}}
\newcommand{\bK}{K}
\newcommand{\bJ}{J}
\newcommand{\bS}{S}
\newcommand{\bF}{F}
\newcommand{\be}{e}
\newcommand{\btheta}{\theta}
\newcommand{\diag}{\mathrm{diag}}
\newcommand{\R}{\mathbb{R}}
\newcommand{\E}{\mathbb{E}}
\newcommand{\op}[1]{\left\lVert #1 \right\rVert_{\mathrm{op}}}
\newcommand{\norm}[1]{\left\lVert #1 \right\rVert}
\newcommand{\iga}{\textup{\textsc{iga}}}
\newcommand{\fsd}{\textup{\textbf{FSD}}}
\newcommand{\adam}{\textup{\textsc{adam}}}
\DeclareRobustCommand{\fsdj}{\fsd{}\nobreakdash-J}  %
\DeclareRobustCommand{\frinr}{FR\nobreakdash-INR}
\newcommand{\eNTK}{eNTK}

\title{Fast INR Training by NTK Preconditioning\\ without the NTK}

\author{Ido Nitzan Hidekel \qquad Dan Raviv\\
School of Electrical Engineering, Tel Aviv University, Israel}

\begin{document}
\twocolumn[{%
\renewcommand\twocolumn[1][]{#1}%
\maketitle
\begin{center}
\includegraphics[width=\linewidth]{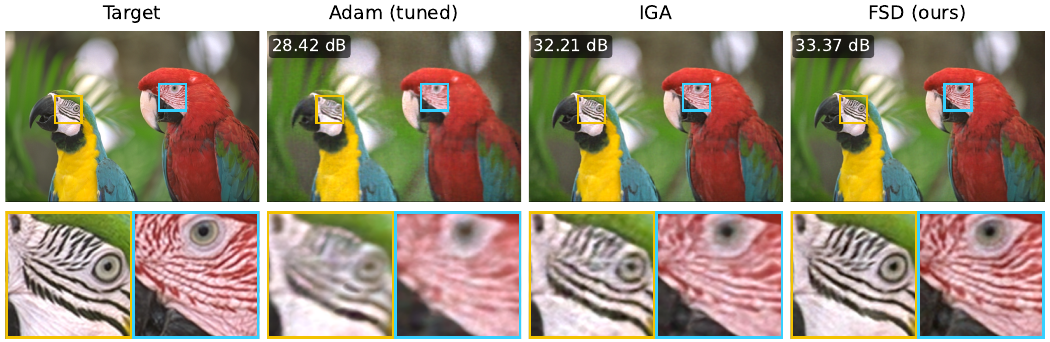}
\captionsetup{hypcap=false}
\captionof{figure}{\textbf{Sharper detail within the same time budget.}
With a ReLU network with positional encoding (ReLU+PE) and approximately
$30$\,s of fitting, \fsd{}-J (\cref{sec:fsdj}) recovers finer detail than
tuned \adam{} and \iga{}~\cite{shi2025iga}. Bottom: enlarged crops.}
\label{fig:teaser}
\end{center}
}]

\begin{abstract}
Implicit neural representations (INRs) learn fine detail slowly.
Gradient training favors the large-eigenvalue directions of the
network's neural tangent kernel (NTK), which typically correspond to low
frequencies, so high frequencies are learned last, a phenomenon called
\textbf{spectral bias}. Preconditioning the
gradients can balance the NTK spectrum and speed up convergence, but
current methods build and
eigendecompose a sampled kernel at every step, which is expensive and
grows quickly with resolution. To avoid this cost, we present
Fourier-shell damping (\textbf{FSD}). Spectral bias concerns how fast each
signal frequency is learned, and for INRs the frequencies are known in
advance from the domain. FSD therefore needs no NTK eigenvectors. It
measures only the network's NTK rate in each frequency band, with backward
passes or, in its forward-mode variant \mbox{FSD-J}, with Jacobian--vector
products, and balances convergence in the frequency basis with two FFTs,
leaving the network unchanged. In image fitting, \mbox{FSD-J} reaches tuned
\adam{}'s final quality in under half the time on every architecture, up
to $8\times$ faster, and beats the baseline, Inductive Gradient
Adjustment (\textbf{IGA}), on all of them for at most $10\%$ extra cost
per step. FSD is a cheap add-on to state-of-the-art INRs such as FINER
and \frinr{}, at least halves the training time of panoramas and video,
and at 6.3 megapixels one FSD step costs a sixth of an IGA step.
Code will be released.
\end{abstract}

\section{Introduction}
\label{sec:intro}

Implicit neural representations (INRs) model images, shapes, and
radiance fields as continuous functions
$f_\theta:\Omega\to\mathbb{R}^c$ from coordinates to attributes.
Training them is slow: coarse structure appears quickly, but fine detail
takes many more optimization steps.

A major cause is spectral bias, the tendency of neural networks to
learn low-frequency components before high-frequency
ones~\cite{rahaman2019spectral,basri2020frequency}. Fourier encodings
and specialized activation functions counter it by changing the
network~\cite{tancik2020fourier,sitzmann2020siren,liu2024finer,saragadam2023wire}.
The optimizer can counter it too. In the neural tangent kernel (NTK)
regime~\cite{jacot2018ntk}, spectral balancing damps fast kernel
directions so that larger stable steps accelerate the slow
ones~\cite{geifman2023msk}. Inductive Gradient Adjustment
(\textbf{IGA})~\cite{shi2025iga} brings this to INRs, but builds and
eigendecomposes a sampled empirical NTK at every step. Tracking the
evolving kernel~\cite{fort2020deep} this way costs much of the time that
fewer iterations save, and the cost grows with resolution: at
$6.3$\,MP, an \iga{} step costs $8.8\times$ an \adam{} step.

We argue that this is wasteful for INRs. What spectral bias slows down
is the learning of individual signal frequencies, and for INRs these are
known in advance: Fourier modes on grids and spherical harmonics on the
sphere. We therefore do not need the NTK's eigenvectors, only the kernel's rate
for each frequency, which we measure from the network. When the kernel respects the domain's symmetry, these
frequency modes are exactly its
eigenvectors~\cite{atkinson2012spherical,basri2019convergence,tancik2020fourier}
and the result coincides with NTK spectral balancing, as in classical
circulant preconditioning, where fast transforms diagonalize stationary
operators~\cite{strang1986proposal,chan1988optimal}.

We bridge this gap with Fourier-shell damping (\textbf{FSD}), which
combines a signal-processing prior with data-driven NTK measurements: the
domain supplies the frequency basis, and randomized probes of the
network supply the rate of each frequency, re-measured as training
proceeds. Each step filters the residual with two FFTs and passes it to standard \adam{},
without forming the kernel. The probes measure each band's rate without
bias (\cref{prop:unbiased}), and balancing is exact when the kernel is
diagonal in the basis and the rates are measured exactly
(\cref{prop:exact}). \fsd{} probes with backward
passes, and its variant \fsdj{} reads all bands from two forward-mode
Jacobian--vector products and models directional anisotropy
(\cref{sec:fsdj}). We use \fsdj{} for images and \fsd{} elsewhere. \fsd{} is NTK preconditioning without the
NTK, at the cost of an FFT.

\fsd{} changes only the optimizer step, so it accelerates published
INRs as they are (\cref{tab:main,tab:addon}). In \textbf{image fitting},
\fsdj{} improves six architectures, including FINER~\cite{liu2024finer} and
FINER++~\cite{zhu2024finerpp}, and on every one it reaches tuned
\adam{}'s final quality in under half the time and sooner than \iga{}. As
an add-on, it lifts \frinr{}~\cite{shi2024frinr} by about $2$\,dB at equal
time, whereas \iga{} makes \frinr{} worse. Panoramas and
video train in at most half of \adam{}'s time. In 3D
occupancy and NeRF, \fsd{} matches \adam{} at equal time and
outperforms \iga{}. As \textbf{resolution} grows, its step cost stays
close to \adam{}'s while \iga{}'s grows to almost nine times
(\cref{fig:scaling}), and its memory stays near \adam{}'s.

Our contributions are:
\begin{itemize}
\item \textbf{NTK balancing without eigendecomposition.} The domain
supplies the frequency basis, and randomized forward or backward passes
measure the evolving kernel's rates per frequency band, including their anisotropy,
without forming a matrix. Balancing is exact
when the kernel is diagonal in the basis and the rates are exact.
\item \textbf{A plug-in optimizer step for published INRs.} \fsd{}
improves SIREN, FINER, both FINER++ variants, and \frinr{} for at most
a tenth more per step (\fsdj{}), with no change to the model.
\item \textbf{Faster training at close to \adam{}'s cost.} \fsd{} speeds
up image, panorama, and video fitting, matches \adam{} in 3D occupancy
and NeRF, and keeps its step cost near \adam{}'s as resolution grows.
\end{itemize}

\section{Related work}
\label{sec:related}

\paragraph{Implicit neural representations.}
INRs express signals as continuous coordinate functions, supporting
shapes~\cite{park2019deepsdf,mescheder2019occnet}, radiance
fields~\cite{mildenhall2020nerf}, and image, video, and audio
representations~\cite{sitzmann2020siren,dupont2021coin,chen2021nerv}.
\citet{essakine2025wherewestand} survey these applications.
Recovering fine detail depends on the network's frequency behavior.
Fourier encodings~\cite{tancik2020fourier} and band-limited
networks~\cite{fathony2021mfn,lindell2022bacon} make frequency content
an explicit design choice. Activation design shapes this behavior
through nonperiodic or localized
functions~\cite{ramasinghe2022gauss,saragadam2023wire,saratchandran2024sinc}
and tunable
variants~\cite{kazerouni2024incode,liu2024finer,zhu2024finerpp,rezaeian2025sl2a}.
Initialization~\cite{novello2025tuner,yeom2025scaling} and
target-adapted embeddings~\cite{kania2025fresh,ke2026cafe} further
adjust the initial frequency bias, while spherical
encodings~\cite{russwurm2024geographic,hanon2025herglotz} adapt the
representation to its domain. Faster fitting can also come from
structured representations~\cite{muller2022instantngp,chen2022tensorf,reiser2021kilonerf,saragadam2022miner}
or learned initializations~\cite{tancik2021learnedinit,dupont2022functa}.
\fsd{} preconditions the residual while retaining the coordinate network.

\paragraph{Spectral bias and training dynamics.}
Spectral bias describes the tendency to learn low frequencies
first~\cite{rahaman2019spectral,xu2020frequency}. The NTK connects
this behavior to optimization: for a fixed kernel, eigenvalues
control residual decay~\cite{jacot2018ntk,arora2019finegrained,lee2019wide}
and can decrease with
frequency~\cite{basri2019convergence,basri2020frequency,cao2021spectral}.
Harmonic analyses make this connection explicit for rotation-invariant
MLP kernels~\cite{basri2019convergence,bietti2019inductive} and
Fourier-feature networks~\cite{tancik2020fourier,wang2021eigenvector}.
Related perspectives characterize neural fields~\cite{yuce2022dictionary},
balance the loss terms of physics-informed neural networks by their NTK
traces~\cite{wang2022pinnntk}, and extend NTK regression to neural
fields~\cite{mallak2026kernelreboot}.
This motivates training interventions through
reparameterization~\cite{shi2024frinr,shukla2026fire},
normalization~\cite{cai2024batchnorm}, and
sampling~\cite{kheradmand2024softmining,zhang2025evos}.
\iga{}~\cite{shi2025iga} acts directly on the sampled kernel spectrum
by clipping its leading eigenvalues. Since empirical kernels change
during training~\cite{fort2020deep} and are costly to
construct~\cite{novak2022fast}, \fsd{} estimates their band rates
periodically and applies the correction in a fixed basis.

\paragraph{Kernel and parameter preconditioning.}
EigenPro~\cite{ma2017eigenpro} and modified spectrum kernels
(MSK)~\cite{geifman2023msk} improve
conditioning by balancing a fixed kernel spectrum. \fsd{} retains
this principle while tracking the evolving kernel with randomized
probes~\cite{hutchinson1990stochastic}. Its measured rates approximate the
spectrum of the optimal circulant approximation of the
NTK~\cite{strang1986proposal,chan1988optimal}, linking kernel balancing
to classical circulant preconditioning (\cref{sec:circulant}).
Related approaches use Fourier preconditioning for
feature learning~\cite{pitzer2026fourierprecond} and fitting a blurred
field through stochastic coordinate perturbations~\cite{ling2025stochastic},
whereas \fsd{} derives its residual filter from measured kernel rates.
Preconditioning also acts in parameter space:
\adam{}~\cite{kingma2015adam}, natural gradient~\cite{amari1998natural},
K-FAC~\cite{martens2015kfac}, and Shampoo~\cite{gupta2018shampoo},
with benefits that depend on the neural-field
architecture~\cite{chng2025neuralfields}. \fsd{} acts in output space
and leaves the parameter-space optimizer unchanged. Gauss--Newton and
natural-gradient solvers require linear
solves~\cite{muller2023engd,rathore2024challenges}.
Domain symmetries also guide equivariant
networks~\cite{cohen2016gcnn,cohen2018spherical,esteves2018so3} and
neural operators~\cite{li2021fno,bonev2023sfno}, and \fsd{} uses them to
choose an efficient residual basis.

\paragraph{Frequency-domain objectives.}
Frequency-domain losses emphasize difficult signal components.
Focal Frequency Loss weights Fourier errors by their
magnitude~\cite{jiang2021ffl}, while Sobolev objectives penalize
derivatives~\cite{czarnecki2017sobolev,yuan2022sobolevinr}.
Fixed Sobolev-type weights $(1{+}|k|)^{2s}$ also rescale kernel
rates~\cite{yu2023tuning,lu2022sobolev}. On a uniform grid, \fsd{}
produces the update $\bJ^\top\bF^{-1}\diag(s)\bF\be$ (\cref{sec:fsd}), with
damping determined by measured rates and a reference threshold. The filter responds to learning speed, whereas
coarse-to-fine schedules control when high-frequency components are
introduced~\cite{lin2021barf,hertz2021sape}.

\section{Method}
\label{sec:method}

\subsection{Spectral bias as a conditioning problem}
\label{sec:setup}

Let $f_\btheta$ fit targets $y$ at $N$ coordinates $X$ on a uniform grid with loss
$\tfrac{1}{2N}\norm{\be}_2^2$, where $\be=f_\btheta(X)-y$.
We use scalar notation and treat vector-valued signals channelwise. With
$\bJ=\partial f_\btheta(X)/\partial\btheta$ and empirical NTK
(\eNTK{}) $\bK_t=\bJ_t\bJ_t^\top$~\cite{jacot2018ntk}, linearizing a
gradient-descent step gives
$\be_{t+1}\approx(I-\tfrac{\eta}{N}\bK_t)\be_t$.
Both $\bJ_t$ and $\bK_t$ change during training. Freezing the kernel
only for this local analysis yields the modal dynamics
\begin{equation}
  \label{eq:mode-decay}
  \be_t=\textstyle\sum_i c_i\bigl(1-\tfrac{\eta\lambda_i}{N}\bigr)^t v_i,
  \qquad \be_0=\textstyle\sum_i c_iv_i,
\end{equation}
where $\bK=\sum_i\lambda_i v_iv_i^\top$ and the $v_i$ are
orthonormal. The largest eigenvalue limits the stable step size to
$\eta<2N/\lambda_{\max}$. A slow positive mode consequently requires
a number of steps scaling with $\lambda_{\max}/\lambda_i$.
Rates that decrease with frequency produce spectral
bias~\cite{basri2019convergence,basri2020frequency}.

\paragraph{Spectral balancing.}
Replacing the gradient $\bJ^\top\be/N$ by
$\bJ^\top\bS\be/N$ gives the linearized update
$\be_{t+1}\approx(I-\tfrac{\eta}{N}\bK\bS)\be_t$.
For a positive reference rate $\lambda_{\mathrm{ref}}$, define
$g(\lambda)=\min(1,\lambda_{\mathrm{ref}}/\lambda)$ for $\lambda>0$
and $g(0)=1$. The ideal balancing operator
\begin{equation}
  \label{eq:balancing-rule}
  \bS^\star=\textstyle\sum_i g(\lambda_i)\,v_iv_i^\top
\end{equation}
clips each effective eigenvalue to
$\min(\lambda_i,\lambda_{\mathrm{ref}})$. Capping the fast modes
relaxes the step-size constraint, allowing larger stable steps to
accelerate the slow modes responsible for spectral bias. At a fixed
step size, the unclipped modes are unchanged. This conditioning view
motivates the filter. Our experiments train with \adam{}, whose
per-parameter scaling changes these dynamics, and there the filter acts
mainly by turning the update away from the dominant low-frequency
residual (\cref{sec:limitations}).
MSK~\cite{geifman2023msk} applies this rule to a fixed NTK
eigendecomposition, following the kernel-preconditioning principle
of EigenPro~\cite{ma2017eigenpro}. For INRs,
\iga{}~\cite{shi2025iga} accelerates convergence by clipping the
largest eigenvalues of a sampled Gram matrix and broadcasting the
correction to sampling patches. \iga{} repeats this computation every
step, including an $O(n^3)$ eigendecomposition for $n$ sampled
coordinates (\cref{sec:cost}). Building the sampled kernel at every
step eats into the time it saves. \fsd{} applies the same rule
without building the kernel.

\subsection{A frequency basis from the domain}
\label{sec:prior}

Instead of eigendecomposing the evolving NTK, we fix a basis $B$ of
frequency modes given by the domain and measure the kernel's rate in
each band of it. These band-averaged rates are re-measured
every $T_{\mathrm{probe}}$ steps, and the filter is reused between
measurements.

The frequency basis also allows direct control of frequency learning,
even when NTK eigenvectors mix signal frequencies. Domain symmetry
motivates the basis in the ideal case:
a self-adjoint kernel commuting with the symmetries preserves their
invariant subspaces. For a multiplicity-free representation, Schur's
lemma makes it scalar on each irreducible subspace. Two cases
motivate \fsd{}:
\begin{itemize}
\item \textbf{Periodic grids: Fourier modes.}
A stationary kernel $k(\bx,\bx')=\kappa(\bx-\bx')$ is circulant
on a periodic grid and diagonalized by the DFT,
$\bK=\bF^{*}\diag(\Lambda(k))\bF$. Isotropy motivates radial grouping by $|k|$. Idealized Fourier-feature MLP
NTKs have stationary structure~\cite{tancik2020fourier}.
\item \textbf{The sphere: spherical harmonics.}
A zonal kernel $k(\bx,\bx')=\kappa(\bx^\top\bx')$ acts on every
spherical harmonic $Y_{lm}$ of degree $l$ by the same scalar $\mu_l$
(Funk--Hecke~\cite{atkinson2012spherical,schoenberg1942positive}).
Rotation-invariant MLP NTKs are zonal, and idealized ReLU NTKs exhibit
polynomial spectral decay~\cite{basri2019convergence,bietti2019inductive}.
\end{itemize}
We partition the orthonormal frequency basis $B$ into bands
$\{b_r\}_{r=1}^R$, estimating one rate per band. These are
band-averaged kernel responses. When the kernel is diagonal in this
basis, they average its decoupled modal rates.
On grids, $B=\bF^{*}$ and the bands are Fourier shells. On the sphere,
the bands group harmonics by degree. Finite width, anisotropic encodings,
boundaries, and training can break symmetry. \Cref{prop:exact}
analyzes the approximation and \cref{sec:howgood} measures it.

\subsection{Probing band rates}
\label{sec:probing}

The kernel evolves with the network at every step. We read its rate in
each frequency band without constructing it (\cref{alg:probe}). At a
refresh step $t$, a random probe $u_r=B\xi_r$ is drawn for each band $r$:
$\xi_r$ is supported on $b_r$, its entries have modulus $|b_r|^{-1/2}$ and
random phases (random signs in a real basis), and conjugate symmetry
makes $u_r$ real. We compute
\begin{equation}
  \label{eq:probe}
  \hat\lambda_t(r)=u_r^\top\bK_t u_r=\norm{\bJ_t^\top u_r}^2.
\end{equation}
The vector $\bJ_t^\top u_r$ is the gradient of
$f_{\btheta_t}(X)^\top u_r$. Thus one backward pass measures the
current kernel's response to a band probe, without forming either
the Jacobian or kernel matrix. We omit $t$ below for a single refresh.
RGB probes use the channel-summed output, with the spatial filter
shared across channels (supplement, Sec.~B).

\begin{algorithm}[t]
\caption{Band-rate probe at a refresh step.}
\label{alg:probe}
\footnotesize
\begin{algorithmic}[1]
\Require network $f_\btheta$, samples $X$, basis $B$ (inverse FFT on grids), probed bands $\{b_r\}$
\For{each probed band $r$}
  \State $\xi_r\gets$ random phases on $b_r$, modulus $|b_r|^{-1/2}$, zero elsewhere
  \State $u_r\gets B\xi_r$ \Comment{one inverse FFT, real by conjugate symmetry}
  \State $g_r\gets\nabla_\btheta\,\langle f_\btheta(X),u_r\rangle$ \Comment{one backward pass, $=\bJ^\top u_r$}
  \State $\hat\lambda(r)\gets\norm{g_r}^2$ \Comment{\cref{eq:probe}}
\EndFor
\State interpolate $\log\hat\lambda$ over $\log|k|$ to every frequency
\State \Return $\hat\lambda$
\end{algorithmic}
\end{algorithm}

\begin{proposition}[Band probe]
\label{prop:unbiased}
Let $M=B^{*}\bK B$. Then
\[\E[\hat\lambda(r)]=|b_r|^{-1}\textstyle\sum_{j\in b_r}M_{jj},\]
the band's mean kernel diagonal. The variance depends only on off-diagonal
entries within that band. If $M$ is diagonal, every draw returns
the band's mean eigenvalue exactly.
\end{proposition}
This band-restricted Hutchinson
estimator~\cite{hutchinson1990stochastic} is unbiased whether or not $M$
is diagonal. Our code uses the normalized real part of an inverse FFT of random
phases, whose moduli vary within a band. It keeps the band-mean
expectation up to a negligible DC/Nyquist reweighting, and its variance
gains a term from the band diagonal (supplement, Sec.~B).

We probe $16$ log-spaced bands and the reference band
(single-radius annuli on grids, plus $|k|=0$), then interpolate the
rates in log-log coordinates.
Rates and filter coefficients are reused for $T_{\mathrm{probe}}=100$
steps.
The supplement measures probe
variance and its effect on the residual (supplement, Sec.~B).

\subsection{Residual filtering and guarantees}
\label{sec:fsd}

\paragraph{\fsd{} update.}
Set $\lambda_{\mathrm{ref}}=\hat\lambda(k_{\mathrm{ref}})>0$ and
$s(k)=g(\hat\lambda(|k|))$. Each training step uses
\begin{equation}
  \label{eq:fsd-transform}
  \be'_t=\bS_B\be_t,\qquad
  \bS_B=B\,\diag(s)\,B^{*}.
\end{equation}
This requires two FFTs on grids. The spherical extension uses
a longitude FFT and latitude Legendre transform on
$S^2$~\cite{driscoll1994computing,bonev2023sfno}. We compute
$\bJ^\top\be'_t/N$ by a vector--Jacobian product and pass it to
standard \adam{} (\cref{alg:fsd}, supplement, Sec.~A). Between
refreshes, $\bS_B$ is fixed and positive semidefinite, so
$\bJ^\top\bS_B\be/N$ is the gradient of $\tfrac{1}{2N}\be^\top\bS_B\be$:
\fsd{} runs \adam{} on a residual-weighted loss whose weights are
measured from the kernel and re-measured as it evolves.
The reference frequency, or degree $l_{\mathrm{ref}}$ on $S^2$, stays
fixed during training, while its measured rate $\lambda_{\mathrm{ref}}$ is
updated at each refresh.

\begin{algorithm}[t]
\caption{\fsd{} on a uniform grid with frequency basis $B$.}
\label{alg:fsd}
\footnotesize
\begin{algorithmic}[1]
\Require network $f_\btheta$, samples $X$, target $y$, basis $B$ with bands $\{b_r\}$, $k_{\mathrm{ref}}$, $T_{\mathrm{probe}}$
\For{$t=0,1,\dots,t_{\max}-1$}
  \If{$t\bmod T_{\mathrm{probe}}=0$}
    \State $\hat\lambda\gets$ band rates by \cref{alg:probe}
    \State $s(k)\gets g\bigl(\hat\lambda(|k|)\bigr)$ with $\lambda_{\mathrm{ref}}=\hat\lambda(k_{\mathrm{ref}})$
  \EndIf
  \State $\be\gets f_\btheta(X)-y$; $\be'\gets B\,\diag(s)\,B^{*}\be$ \Comment{two transforms}
  \State $\btheta\gets\textsc{AdamStep}\bigl(\btheta,\tfrac1N\bJ^\top\be'\bigr)$
\EndFor
\end{algorithmic}
\end{algorithm}

\begin{proposition}[Approximation to spectral balancing]
\label{prop:exact}
Let $B$ be a complete orthonormal basis and
$M=B^{*}\bK B=\Lambda+E$, where $\Lambda=\diag(M)$.
Let $\hat\Lambda$ contain \fsd{}'s nonnegative per-mode rate
estimates. Using the same $\lambda_{\mathrm{ref}}>0$ in both filters,
\begin{equation}
  \label{eq:gapfree}
  \op{\bS_B-\bS^\star}
  \le\frac{\bigl(\norm{E}_F^2+
  \norm{\Lambda-\hat\Lambda}_F^2\bigr)^{1/2}}
  {\lambda_{\mathrm{ref}}}.
\end{equation}
In particular, $\bS_B=\bS^\star$ when $E=0$ and
$\hat\Lambda=\Lambda$.
\end{proposition}
The bound separates basis mismatch ($E$) from rate error (band
averaging, probe noise, drift) (proof: supplement, Sec.~C). Trained networks develop
off-diagonal structure that loosens the bound, so both propositions
motivate the design but do not describe the training dynamics
exactly. The property the update needs is that the fast kernel directions
lie in the bands \fsd{} damps, which we measure in \cref{sec:howgood}.

\paragraph{Relation to circulant preconditioning.}
\label{sec:circulant}
On a periodic grid, the operator diagonal in $B$ that is closest to $\bK$
is T.~Chan's optimal circulant preconditioner~\cite{chan1988optimal}, so
\fsd{} is clipped circulant preconditioning with eigenvalues estimated
from the network (supplement, Sec.~C).

\paragraph{Forward-mode probe (\fsdj{}).}
\label{sec:fsdj}
One Jacobian--vector product (JVP) $w=\bJ v$, $v\sim\mathcal N(0,I_P)$, measures all bands at
once: as $\E[ww^\top]=\bK$, band means of $|(B^{*}w)_j|^2$ are
unbiased for the mean diagonals of \cref{prop:unbiased}. \fsdj{}
averages two JVPs, keeps backward probes on the three lowest annuli,
smooths $\log\hat\lambda$ across refreshes, and fits
$\log\hat\lambda(r,\phi)=a_r+c_r\cos4\phi$ per annulus, with $\phi$ the angle of the frequency
(supplement, Sec.~B). \Cref{prop:exact} applies to the modeled
diagonal $\hat\Lambda$. \Cref{tab:fixedfilter} separates the effect of
measuring the rates from that of averaging two probes and modeling
anisotropy.
We use \fsdj{} for the Kodak and \frinr{} results and the fixed-filter
comparison, while DIV2K, DIV8K, the other ablations, and the other
modalities use \cref{eq:probe}.

\subsection{Cost and scaling}
\label{sec:cost}

With a fixed probe count, \fsd{} adds approximately $0.17$
forward--backward passes and two transforms per step. The transform
cost is $O(N\log N)$ on grids and $O(N\sqrt{N})$ for our spherical
implementation, and each contributes less than $1\%$ of network FLOPs in
the evaluated settings. The resulting cost is approximately
$1.17\times$ \adam{}'s FLOPs per step, and $1.19$--$1.23\times$ its measured step time on Kodak (\cref{tab:main}). By comparison, \iga{} constructs its
sampled Gram matrix in $O(n^2P)$ operations and eigendecomposes it in
$O(n^3)$, where $P$ is the parameter count. \iga{} samples one
coordinate per fixed-size patch, so $n$ grows with resolution. We measure the resulting time and memory
costs in \cref{sec:efficiency}.

\paragraph{Other geometries.}
The derivations assume a uniform grid. On other geometries,
quadrature weights account for the volume measure induced by the
metric. The corresponding loss, probes, and transforms are detailed
in the supplement (Secs.~A--C).

\section{Experiments}
\label{sec:experiments}

\begin{figure*}[t]
\centering
\includegraphics[width=0.92\linewidth]{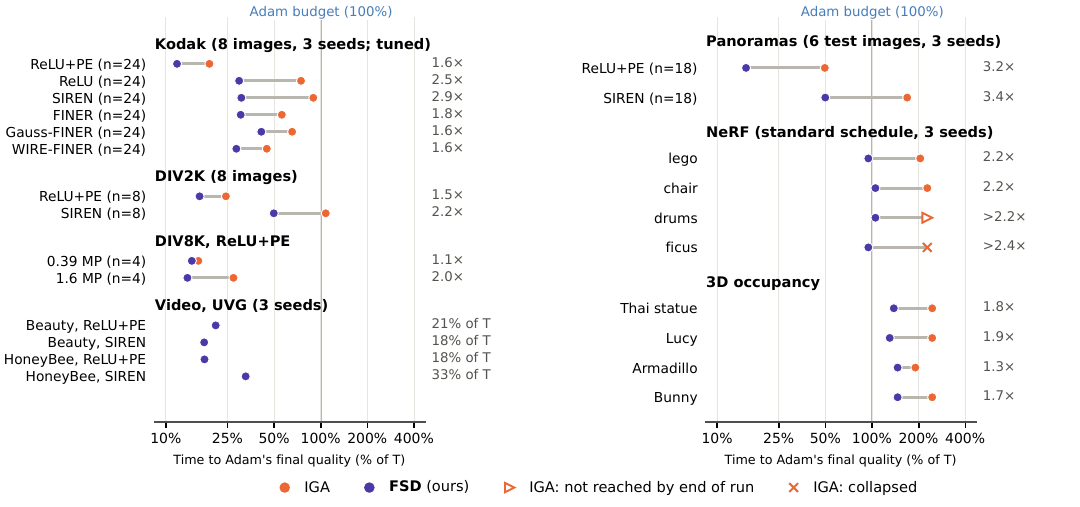}
\caption{\textbf{Time to quality across modalities.} Time to reach \adam{}'s final
quality, as a percentage of its training time $T$. Lower is better.
Numbers at the right of each row give \fsd{}'s speedup over \iga{}. Open
triangles mark \iga{} runs that never reach the target within their run,
and crosses mark runs that collapse. Kodak: \fsdj{} vs.\ tuned baselines
(\cref{tab:main}). Video labels give the fraction of \adam{}'s budget used. 3D uses $200$-epoch runs
and NeRF the standard schedule.}
\label{fig:crossmodal}
\end{figure*}

We compare \fsd{} with \adam{} and with \iga{}~\cite{shi2025iga} as
published, using its official code where available and adapting its rule
to spherical samples. Time is the number of steps times the idle-L40S
step cost, probes included (supplement, Sec.~E), and $T$ is \adam{}'s
full scheduled time. Budgeted PSNR is best-so-far (last evaluation
for NeRF), and time to quality is first attainment.
\Cref{fig:crossmodal} summarizes time to quality on all tasks.

\subsection{Image fitting}
\label{sec:img2d}

\paragraph{Setup.}

We use \iga{}'s MLPs and image-fitting code on Kodak~\cite{kodak}
with six architectures: ReLU with positional encoding~\cite{tancik2020fourier}
(ReLU+PE), ReLU, SIREN~\cite{sitzmann2020siren},
FINER~\cite{liu2024finer}, and the Gaussian and WIRE variants of
FINER++~\cite{zhu2024finerpp} (Gauss-FINER, WIRE-FINER), as implemented in \iga{}'s released code. Every method is tuned on two development
images by PSNR--time AUC over the learning rate, \iga{}'s cutoff $m$, and
\fsd{}'s $k_{\mathrm{ref}}$ (fixed on the FINER variants), and trains for \adam{}'s $10$k-step time $T$, with one
$\times0.1$ decay at $0.3$ of its own steps. Tests use eight images at
three seeds and all 22 non-development ones at one seed (supplement, Secs.~D.1--D.3). We additionally test ReLU+PE
and SIREN on eight DIV2K validation images~\cite{agustsson2017div2k}
at $768\times512$, with \fsd{} under \iga{}'s step-indexed protocol (supplement, Sec.~D.5).

\begin{table*}[t]
\centering\footnotesize
\setlength{\tabcolsep}{3pt}
\resizebox{\linewidth}{!}{%
\begin{tabular}{@{}l ccc cccc cccc cccc ccc@{}}
\toprule
 & \multicolumn{3}{c}{Step cost ($\times$\adam{})} & \multicolumn{4}{c}{PSNR at $T$ $\uparrow$} & \multicolumn{4}{c}{SSIM at $T$ $\uparrow$} & \multicolumn{4}{c}{LPIPS at $T$ $\downarrow$} & \multicolumn{3}{c}{Time to \adam{} final $\downarrow$} \\
\cmidrule(lr){2-4}\cmidrule(lr){5-8}\cmidrule(lr){9-12}\cmidrule(lr){13-16}\cmidrule(l){17-19}
Arch & \iga{} & \fsd{} & \fsdj{} & \adam{} & \iga{} & \fsd{} & \fsdj{} & \adam{} & \iga{} & \fsd{} & \fsdj{} & \adam{} & \iga{} & \fsd{} & \fsdj{} & \iga{} & \fsd{} & \fsdj{} \\
\midrule
ReLU+PE & 1.91 & 1.22 & 1.10 & 29.89 & 32.84 & 33.05 & \textbf{\boldmath 33.39} & 0.806 & 0.875 & 0.881 & \textbf{\boldmath 0.886} & 0.259 & 0.155 & 0.151 & \textbf{\boldmath 0.142} & 19\% & 14\% & \textbf{\boldmath 12\%} \\
ReLU & 1.99 & 1.23 & 1.10 & 23.13 & 23.37 & 23.58 & \textbf{\boldmath 23.94} & 0.564 & 0.565 & 0.574 & \textbf{\boldmath 0.584} & 0.657 & 0.654 & 0.628 & \textbf{\boldmath 0.609} & 74\% & 68\% & \textbf{\boldmath 30\%} \\
SIREN & 1.74 & 1.21 & 1.09 & 34.02 & 34.16 & 35.02 & \textbf{\boldmath 35.47} & 0.907 & 0.909 & 0.919 & \textbf{\boldmath 0.925} & 0.107 & 0.122 & 0.098 & \textbf{\boldmath 0.092} & 89\% & 38\% & \textbf{\boldmath 31\%} \\
FINER & 1.64 & 1.20 & 1.09 & 36.45 & 37.03 & 36.93 & \textbf{\boldmath 37.43} & 0.936 & 0.943 & 0.941 & \textbf{\boldmath 0.945} & 0.043 & 0.040 & 0.039 & \textbf{\boldmath 0.035} & 56\% & 44\% & \textbf{\boldmath 30\%} \\
Gauss-FINER & 1.53 & 1.19 & 1.07 & 34.97 & 35.47 & 35.90 & \textbf{\boldmath 35.99} & 0.914 & 0.923 & 0.927 & \textbf{\boldmath 0.928} & 0.070 & 0.065 & 0.057 & \textbf{\boldmath 0.056} & 65\% & 45\% & \textbf{\boldmath 41\%} \\
WIRE-FINER & 1.49 & 1.19 & 1.07 & 32.20 & 32.84 & 33.13 & \textbf{\boldmath 33.16} & 0.866 & 0.878 & \textbf{\boldmath 0.883} & \textbf{\boldmath 0.883} & 0.174 & 0.161 & 0.151 & \textbf{\boldmath 0.150} & 45\% & 30\% & \textbf{\boldmath 28\%} \\
\bottomrule
\end{tabular}}
\caption{\textbf{Kodak image fitting at matched time.} Tuned methods on 8 test images
$\times$ 3 seeds, best in bold. $T$ is \adam{}'s 10k-step time, and step costs are measured on an idle GPU
(\fsdj{}: \cref{sec:fsdj}). PSNR is in dB, and SSIM~\cite{wang2004ssim} and LPIPS~\cite{zhang2018lpips} (AlexNet) are measured on the model at the end of each run.
Time to quality is the median \% of $T$ at first attainment. AUC and MS-SSIM~\cite{wang2003msssim} are in the supplement (Sec.~D.9), as is the protocol (Secs.~D.1--D.3).}
\label{tab:main}
\end{table*}

\paragraph{Results.}
At matched time, \fsdj{} is the best method on all six architectures
in PSNR, SSIM, and LPIPS, and it reaches \adam{}'s final quality in under
half of \adam{}'s time on every one, and sooner than \iga{}
(\cref{tab:main}). Paired bootstrap intervals exclude zero on every architecture, and
\fsdj{} wins nearly every paired run against both baselines
(supplement, Secs.~D.8, D.9). Beyond its cheaper steps, \fsdj{} needs fewer
steps than \iga{} on five of the six architectures. Probe refreshes cause brief dips on under $1\%$ of steps
(median $0.05$--$0.3$\,dB, at most $4.4$\,dB). \fsdj{} holds the target
from $29$--$41\%$ of $T$ on the 50-step evaluation curve and from
$65$--$96\%$ on per-step logs on four architectures, while \iga{} never
holds it on ReLU and SIREN (supplement, Sec.~D.8). The same ordering holds on all 22 non-development images
(supplement, Sec.~D.3), and the gain is concentrated in the high-frequency bands that
hold most of \adam{}'s remaining error (supplement, Sec.~D.9).

\begin{table}[t]
\centering\small
\setlength{\tabcolsep}{3pt}
\resizebox{\linewidth}{!}{%
\begin{tabular}{@{}llccccc@{}}
\toprule
\frinr{} & & Step cost & PSNR & SSIM & LPIPS & Time to \\
 & & ($\times$\adam{}) & at $T$ & at $T$ & at $T$ & \adam{} final \\
\midrule
ReLU+PE    & alone (\adam{}) & $1.00\times$ & 33.77 & 0.895 & 0.131 & 99\% \\
           & $+$\iga{}         & $5.21\times$ & 31.08 & 0.844 & 0.233 & -- \\
           & $+$\fsdj{}       & $1.09\times$ & \textbf{35.88} & \textbf{0.924} & \textbf{0.080} & \textbf{33\%} \\
\midrule
SIREN      & alone (\adam{}) & $1.00\times$ & 37.09 & 0.942 & 0.041 & 99\% \\
           & $+$\iga{}         & $4.19\times$ & 36.23 & 0.935 & 0.057 & -- \\
           & $+$\fsdj{}       & $1.08\times$ & \textbf{39.05} & \textbf{0.958} & \textbf{0.029} & \textbf{36\%} \\
\bottomrule
\end{tabular}}
\caption{\textbf{\fsd{} as an add-on to \frinr{}.} \frinr{}~\cite{shi2024frinr}
on its ReLU+PE and SIREN backbones with its own recipe, alone or with \iga{}
or \fsdj{} added, on Kodak (8 test images $\times$ 3 seeds) at matched time
$T$. Columns as in \cref{tab:main}. Quality is best-so-far, so \adam{} reaches
its own final quality slightly before $T$, and -- marks a method that never
reaches it. AUC is in the supplement (Sec.~D.4).}
\label{tab:addon}
\end{table}

\paragraph{\fsd{} as an add-on.} FINER and the FINER++ variants above are
published INRs that \fsdj{} improves without modification.
\frinr{}~\cite{shi2024frinr} goes further and reparameterizes every layer
in a Fourier basis. We keep its model and recipe and only add the
optimizer step. \fsdj{} improves both \frinr{} variants in every metric
and reaches their final quality in about a third of the time
(\cref{tab:addon}). \iga{} as the same add-on is several times more
expensive per step on this large network and ends below \frinr{} alone
(supplement, Sec.~D.4).

\subsection{Spherical panorama fitting}
\label{sec:sphere}

Spherical panoramas test a domain where harmonics diagonalize
rotation-invariant kernels (\cref{sec:howgood}).

\paragraph{Setup.}
We use six held-out CC0 panoramas~\cite{polyhaven}, two development
panoramas, and three seeds, on a $256\times512$ Gauss--Legendre grid
($10$k steps, $\times0.1$ decay at step $3000$).
ReLU+PE and SIREN receive unit coordinates on $S^2$ and use
quadrature-weighted loss and PSNR. \fsd{} applies the
spherical harmonic transform (SHT)~\cite{bonev2023sfno}, and our \iga{} adaptation samples one
maximum-error coordinate per spatial block. The pre-specified
protocol and development search are detailed in the supplement, Sec.~L.

\begin{table}[t]
\centering\small
\setlength{\tabcolsep}{2.8pt}
\resizebox{\linewidth}{!}{%
\begin{tabular}{@{}lcccccc@{}}
\toprule
 & \multicolumn{3}{c}{ReLU+PE} & \multicolumn{3}{c}{SIREN} \\
\cmidrule(lr){2-4}\cmidrule(l){5-7}
 & \adam{} & \iga{} & \fsd{} & \adam{} & \iga{} & \fsd{} \\
\midrule
PSNR at $T/8$ & 29.95 & 31.45 & \textbf{35.23} & 35.10 & 33.49 & \textbf{37.02} \\
PSNR at $T/2$ & 33.67 & 35.83 & \textbf{38.68} & 38.78 & 37.91 & \textbf{40.78} \\
PSNR at $T$   & 35.83 & 38.32 & \textbf{39.75} & 40.85 & 39.84 & \textbf{42.06} \\
Final (10k steps) & 35.82 & 39.96 & \textbf{40.19} & 40.84 & 41.60 & \textbf{42.29} \\
Time to \adam{} final & 100\% & 50\% & \textbf{15\%} & 100\% & 169\% & \textbf{50\%} \\
Step cost ($\times$\adam{}) & $1.00$ & $2.96$ & $1.23$ & $1.00$ & $2.50$ & $1.22$ \\
\bottomrule
\end{tabular}}
\caption{\textbf{Panorama fitting at matched time.} Mean spherical PSNR (dB)
over six test panoramas and three seeds. $T$ is \adam{}'s training time.
PSNR at a budget is best-so-far, and the final PSNR is the last iterate.
Time to reach \adam{}'s final quality is a median percentage of $T$.}
\label{tab:sphere}
\end{table}

\begin{figure*}[t]
\centering
\includegraphics[width=0.99\linewidth]{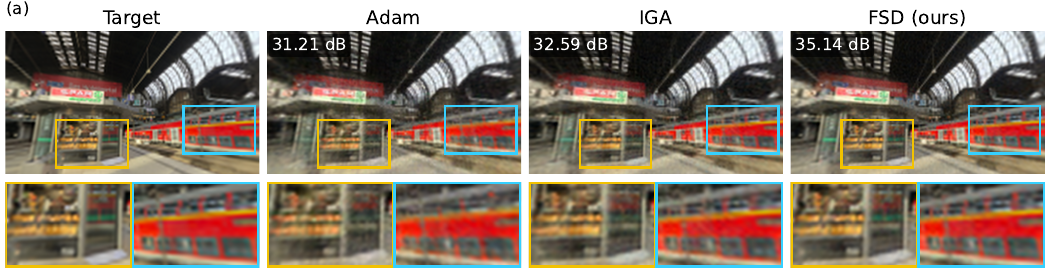}\\
\includegraphics[width=0.92\linewidth]{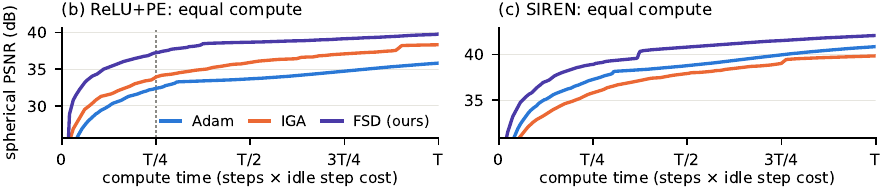}
\caption{\textbf{Faster recovery of panoramic detail.} (a) A $90^\circ$ viewport
after $25$\,s of ReLU+PE fitting, one quarter of \adam{}'s training budget.
(b) ReLU+PE and (c) SIREN: mean spherical PSNR versus time over six test panoramas and three seeds.
\fsd{} recovers detail earlier and maintains higher quality at matched time.}
\label{fig:spheremain}
\end{figure*}

\paragraph{Results.}
\fsd{} reaches \adam{}'s final quality in at most half of \adam{}'s
time and more than three times sooner than our \iga{} adaptation, still
about twice as soon after FLOP normalization
(\cref{tab:sphere,fig:spheremain}, supplement, Sec.~E.1). It leads both baselines
at every budget we evaluate, most at the shortest one.

\subsection{3D occupancy and radiance fields}
\label{sec:3d}\label{sec:nerf}

\paragraph{3D occupancy.} We fit four occupancy volumes from \iga{}'s
benchmark with ReLU+PE, sampling random $64^3$ sub-cubes so that \fsd{}
can use a 3D FFT ($k_{\mathrm{ref}}=4$, \iga{} cutoff $m=6$), with each
method's learning-rate decay scaled to its budget. \fsd{} matches
\adam{}'s IoU at $T$, outperforms \iga{} on seven of eight shape--seed
runs, and costs less per step than \iga{} (supplement, Sec.~I).

\paragraph{Neural radiance fields.} We use \iga{}'s NeRF code on four
half-resolution Blender scenes~\cite{mildenhall2020nerf} with
the standard schedule of nerf-pytorch~\cite{lin2020nerfpytorch}, $25$k iterations, jittered
$32\times32$ ray grids, three \adam{}-screened seeds, and $k_{\mathrm{ref}}=3$, evaluating
on the held-out test views. \fsd{} matches \adam{} at equal
compute and outperforms \iga{} early and at $T$.
On Ficus, \iga{} collapses to a flat background on two of three seeds.
\fsd{} adds little to the step cost, while \iga{} more than doubles it
(\cref{fig:crossmodal}, supplement, Sec.~M).

\subsection{Video}
\label{sec:video}

We fit two held-out UVG clips~\cite{mercat2020uvg} of size
$64\times256\times256$, using a 3D FFT, two architectures, and three
seeds. \iga{} has no video code, so we compare with \adam{}. \fsd{}
reaches \adam{}'s final PSNR in at most a third of \adam{}'s training
time and leads at equal time in every run, despite a larger per-step
overhead on video (\cref{fig:crossmodal}, supplement, Sec.~N).

\subsection{Efficiency and scaling}
\label{sec:efficiency}

\paragraph{Per-step cost and memory.}
Including all probing costs, \fsdj{} adds at most a tenth to \adam{}'s
step on Kodak and \fsd{} about a fifth, while \iga{} adds up to a full
extra step (\cref{tab:main}). Counted in FLOPs instead of time, \fsd{}
still reaches the target sooner than \iga{} on the two Kodak
architectures we measured in FLOPs and on panoramas
(supplement, Secs.~D.8 and E.1). Peak memory stays close to \adam{}'s and below
\iga{}'s on most architectures (supplement, Sec.~E).

\begin{figure}[t]
\centering
\includegraphics[width=\linewidth]{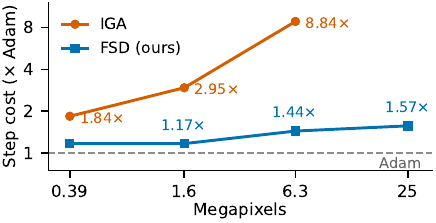}
\caption{\textbf{Step cost versus resolution.} ReLU+PE on four DIV8K
photographs, idle-GPU step time relative to \adam{}. \iga{}'s sampled
kernel grows with the image, while \fsd{}'s overhead grows only with the
cost of its FFTs. \iga{} was
not benchmarked at 25\,MP.}
\label{fig:scaling}
\end{figure}

\paragraph{Scaling with resolution.}
On four DIV8K photographs~\cite{gu2019div8k} with ReLU+PE, \iga{}'s step
cost grows steeply with resolution, to almost nine times \adam{}'s at
$6.3$\,MP, while \fsd{}'s stays close to \adam{}'s (\cref{fig:scaling}).
At $1.6$\,MP \fsd{} improves on \iga{} on every image at every time
budget, and at $6.3$\,MP it improves on \adam{} on both tested images
(supplement, Sec.~K).

\subsection{Ablations and analysis}
\label{sec:ablations}

\paragraph{Preconditioning versus frequency losses.}
Frequency-weighted losses (Focal Frequency Loss~\cite{jiang2021ffl}
and an untuned two-band Fourier weight) recover less than half of
\fsd{}'s gain over \adam{} (supplement, Sec.~G).
Alternative clipping rules and
learned exponents~\cite{baydin2018hypergradient} give no consistent
improvement, and boosting slow bands fails (supplement, Sec.~F).

\paragraph{Does the frequency basis fit the NTK?}
\label{sec:howgood}
On trained ReLU+PE image networks, the NTK's fast directions keep
$85$--$96\%$ of their energy in the bands \fsd{} damps, and \fsd{}'s
correction to the update is nearly parallel to \iga{}'s, which comes from
the full eigendecomposition (median cosine $1.00$). At initialization on the sphere,
the kernel is almost diagonal in spherical harmonics, with $0.6$--$1.3\%$
of its energy off the diagonal (supplement, Secs.~C and L).

\paragraph{Why measure the rates?}
The kernel changes during training and differs across architectures.
Probing only at initialization costs $12.7$\,dB AUC on SIREN, $3.5$\,dB on
FINER, and $1.0$\,dB on WIRE-FINER (supplement, Sec.~F). The measured kernels also
differ in shape: SIREN's is isotropic within an annulus (coefficient of
variation $0.03$), whereas ReLU+PE's rates differ by up to $12$--$26\times$
between axis and diagonal directions, which \fsdj{}'s anisotropic rate
model captures (supplement, Sec.~D.6).

\paragraph{Measured rates versus a tuned fixed filter.}
Replacing the measured rates by a clipped power law
$\min(1,(|k|/k_{\mathrm{ref}})^{p})$, with $p$ searched per architecture
on the development images, separates what measuring the rates buys from
what the anisotropic model buys (\cref{tab:fixedfilter}). On ReLU+PE,
whose kernel is not a power law, an isotropic filter with measured rates
(\fsdj{}$_{\mathrm{iso}}$, one JVP) already beats the best fixed filter in
every run, and the anisotropic model adds a smaller further gain. Measured
rates also beat the tuned filter on Gauss-FINER and WIRE-FINER and tie on
ReLU. On SIREN and FINER, whose spectra are close to power laws, a single
JVP is too noisy to match the tuned exponent, and \fsdj{}'s two-probe
average closes the gap. Measuring the rates thus matches or beats a tuned power law in PSNR at
$T$ on every architecture without an exponent search, in which the wrong
exponent costs $2$--$6$\,dB. The tuned power law has a slightly higher AUC
on four architectures (at most $0.23$\,dB, supplement, Sec.~G).

\begin{table}[t]
\centering\small
\setlength{\tabcolsep}{2.5pt}
\resizebox{\linewidth}{!}{%
\begin{tabular}{@{}lc ccc cc@{}}
\toprule
 & & Fixed & \fsdj{}$_{\mathrm{iso}}$ & \fsdj{} & iso $-$ & \fsdj{} $-$ \\
Arch & $p$ & iso., tuned & iso., measured & aniso., measured & fixed & fixed \\
\midrule
ReLU+PE     & 1.0 & 32.24 & 33.22 & \textbf{33.39} & $+0.98$ (24) & $+1.15$ (24) \\
ReLU        & 2.0 & 24.00 & \textbf{24.02} & 23.94 & $+0.01$ (14) & $-0.07$ (8) \\
SIREN       & 1.0 & 35.39 & 34.99 & \textbf{35.47} & $-0.41$ (7) & $+0.08$ (18) \\
FINER       & 1.0 & 37.27 & 36.96 & \textbf{37.43} & $-0.30$ (14) & $+0.16$ (19) \\
Gauss-FINER & 0.5 & 35.79 & \textbf{35.99} & \textbf{35.99} & $+0.19$ (20) & $+0.20$ (21) \\
WIRE-FINER  & 1.0 & 33.04 & \textbf{33.21} & 33.16 & $+0.17$ (20) & $+0.12$ (17) \\
\bottomrule
\end{tabular}}
\caption{\textbf{Measured rates versus a tuned fixed filter.} PSNR at
$T$ (dB) on Kodak, 8 test images $\times$ 3 seeds, with exponent $p$ tuned per
architecture on the development images. \fsdj{}$_{\mathrm{iso}}$ measures the
rates with one JVP and an isotropic model. Parentheses count wins of the
measured filter in 24 paired runs. AUC and the exponent sweep are in the
supplement (Sec.~G).}
\label{tab:fixedfilter}
\end{table}

\paragraph{Refresh interval and sensitivity.}
Refreshes need not be frequent: intervals from $1$ to $1000$ steps change
maximum PSNR by at most $0.1$\,dB on the cadence-test images.
Replacing the DFT with a DCT changes AUC by less than $0.1$\,dB, and
adding two hidden layers preserves the advantage over \iga{} (supplement, Sec.~F).

\section{Limitations and conclusion}
\label{sec:limitations}

\paragraph{Limitations and future work.}
\fsd{} needs structured samples and a fast transform. In 3D occupancy and
NeRF, whose kernels are far from diagonal in our basis, it only matches
\adam{}. Learning a basis decoupled from the sampling would extend it to
irregular domains such as NeRF ray batches and 3D Gaussian
Splatting~\cite{kerbl2023gaussians}. The basis
also fits trained kernels less well than initial ones (supplement,
Sec.~C), which low-rank corrections could address. A theory of residual
preconditioning under \adam{}, and its combination with K-FAC, Shampoo,
or SOAP~\cite{martens2015kfac,gupta2018shampoo,vyas2025soap}, remains
open.

\paragraph{Conclusion.}
\fsd{} shows that NTK preconditioning for INRs does not need the NTK. The
domain supplies the frequency basis and a few random probes of the
network supply the kernel's rate for each frequency, replacing the
per-step eigendecomposition of \iga{}. The result is a plug-in optimizer
step that, as \fsdj{}, costs at most a tenth more per step than \adam{}. It
reaches \adam{}'s final quality in under half the time on every image
architecture, outperforms \iga{} on every task where both run,
improves FINER and \frinr{}, at least halves the
training time of panoramas and video, and keeps its step cost near
\adam{}'s as resolution grows, while \iga{}'s nears nine times.
This makes NTK spectral balancing cheap enough to use by default.
\label{sec:main-end}

\section*{LLM Usage Statement}
We used Claude (Anthropic), a large language model, as a coding and
writing assistant. In the research, it helped write and debug the
experiment and evaluation scripts, launch and monitor runs, aggregate
logs into the reported tables and figures, and cross-check reported
numbers against the logs. In the writing, it drafted and edited text in
all sections of the paper and the supplement, including grammar and
wording, and checked citations and cross-references. The authors
directed the research, verified the code, results, and text, and take
full responsibility for the content of this paper.

{\small
\bibliographystyle{ieeenat_fullname}
\bibliography{refs}
}

\clearpage
\appendix
\setcounter{section}{0}\setcounter{figure}{0}\setcounter{table}{0}\setcounter{equation}{0}
\renewcommand{\thetable}{S\arabic{table}}
\renewcommand{\thefigure}{S\arabic{figure}}
\renewcommand{\thesection}{\Alph{section}}
\twocolumn[{
\centering
\Large\textbf{Supplementary Material}\\[1.5em]
}]

\section{Notation and implementation}
\label{sec:supp-notation}
This supplement gives implementation details, proofs and the full
experimental results. We measure fitting efficiency by the time to a common
quality target and by reconstruction quality within a shared time budget,
and report equal-step endpoints alongside. All results are computed from
saved training logs, and \cref{sec:supp-toy} is an illustrative example.
\begin{table}[h]
\centering\small
\resizebox{\linewidth}{!}{%
\begin{tabular}{@{}ll@{}}
\toprule
Symbol & Meaning \\
\midrule
$f_\btheta$ & coordinate network, params $\btheta\in\R^P$ \\
$X$, $y$ & sample coordinates / targets, $N$ samples, $c$ channels \\
$\be_t = f_{\btheta_t}(X)-y$ & residual at step $t$, $\in\R^{Nc}$ \\
$\bJ_t = \partial f_{\btheta_t}(X)/\partial\btheta$ & Jacobian, $\R^{Nc\times P}$ \\
$\bK_t = \bJ_t\bJ_t^\top$ & empirical NTK (\eNTK{}), $\R^{Nc\times Nc}$ \\
$W$ & positive diagonal quadrature weights ($I$ on grids) \\
$\lambda_i$, $v_i$ & eigenpairs of $\bK$ (or $\bK W$ with quadrature) \\
$\eta$ & learning rate \\
$\bS$ & residual-preconditioning operator \\
$\bF$ & unitary (multi-dim.) discrete Fourier transform \\
$k$ & Fourier frequency (index or vector) \\
$|k|$, $r$ & radial frequency magnitude / shell index \\
$S_r$ & set of frequencies in shell $r$ \\
$u_r$ & unit random-phase probe supported on shell $r$ \\
$\hat\lambda(r)$, $\hat\lambda(k)$ & probed / interpolated kernel rate \\
$k_{\mathrm{ref}}$, $\lambda_{\mathrm{ref}}$ & reference frequency / rate for damping \\
$s(k)$ & \fsd{}'s per-frequency damping weight \\
$n$ & \# \iga{} representative (anchor) points \\
$\tilde X$, $\tilde\bK$ & \iga{}'s sampled points / small Gram matrix \\
$K_m(\bK,\be)$ & residual-seeded Krylov subspace, order $m$ \\
$d_I = \bS_{\iga}\be-\be$ & \iga{}'s correction \\
$d_\parallel$, $d_\perp$ & $\ell^2$-projection of $d_I$ onto $K_m$ / remainder \\
$T$ & \adam{}'s full training time for the task \\
$M=B^{*}W\bK WB$ & weighted basis kernel ($B^{*}\bK B$ on grids) \\
\bottomrule
\end{tabular}}
\caption{Notation used throughout the main paper and this supplement.}
\label{tab:supp-notation}
\end{table}

\paragraph{An evolving kernel in a fixed basis.}
Each network update changes $\bJ_t$ and $\bK_t=\bJ_t\bJ_t^\top$.
The identity $u_r^\top\bK_tu_r=\norm{\bJ_t^\top u_r}^2$ reads the current
kernel's band rate with one backward pass per band, without forming or
decomposing the kernel. \fsd{} fixes the prior basis and re-measures the
band rates periodically to update the damping weights. Every gradient
update uses the current Jacobian. The reference frequency
$k_{\mathrm{ref}}$ is fixed, while its measured rate is updated with the other
bands.

\paragraph{Geometric weighting.}
The main paper derives \fsd{} on uniform grids. On a Riemannian
domain with metric tensor $G$, integration uses the volume element
$d\mu=\sqrt{\det G}\,dx$ in local coordinates. The sphere uses its
surface-area measure. Discretizing this measure gives a positive
diagonal quadrature matrix $W$, with constant grid weights absorbed
into the loss normalization so that $W=I$ on uniform grids. These
weights describe the integration measure, not a curvature correction.
Writing $\norm{v}_W^2=v^\top Wv$, the weighted loss is
$\tfrac{1}{2N}\norm{\be}_W^2$, with linearized
dynamics $\be_{t+1}\approx(I-\tfrac{\eta}{N}\bK W)\be_t$.
The ideal balancing operator extends to $\bS^\star=g(\bK W)$.

\paragraph{Weighted algorithm.}
Algorithm~1 in the main paper uses an orthonormal prior basis and
uniform weights. For quadrature, use $B^{*}WB=I$ and the following
weighted operations:
\begin{align*}
\hat\lambda(r)&=\norm{\bJ^\top Wu_r}^{2},\\
\be'&=B\,\diag(s)\,B^{*}W\be,\\
\btheta&\gets\textsc{AdamStep}\!\left(\btheta,
\tfrac1N\bJ^\top W\be'\right).
\end{align*}
The clipping rule and probe-refresh schedule are unchanged. The
following proofs include these weights and reduce to the main-paper
statements when $W=I$.

\paragraph{Backpropagating the filtered residual.}
The update uses a vector--Jacobian product, with $W\be'/N$ supplied
as the incoming gradient at the network output. An equivalent
autodiff implementation differentiates the scalar surrogate
\[
  L_{\mathrm{sur}}=\tfrac1N f_\btheta(X)^\top\mathrm{sg}[W\be'],
  \qquad \nabla_\btheta L_{\mathrm{sur}}=\tfrac1N\bJ^\top W\be',
\]
where $\mathrm{sg}$ holds its argument fixed during backpropagation.
This produces the intended preconditioned gradient without
differentiating through the residual filter or rate estimates.
Removing $\mathrm{sg}$ from this bilinear surrogate introduces
additional derivatives and changes the update. Neither implementation
forms $\bJ$ explicitly.

\Cref{tab:supp-selected,tab:supp-hparams} list the reference frequency
of \fsd{} and the cutoff index of \iga{} for each architecture.

\section{Proof of the band probe (main paper, Proposition~1)}
\label{sec:supp-proof-unbiased}

\paragraph{General prior basis.} Let $B$ be orthonormal w.r.t.\ the quadrature
weights $W$ ($B^{*}WB=I$), $M=B^{*}W\bK WB$, and $u_r=B\xi_r$ with $\xi_r$
supported on band $b_r$, $|\xi_{r,j}|=|b_r|^{-1/2}$. Then
$\hat\lambda(r)=u_r^\top W\bK Wu_r=\xi_r^{*}M\xi_r$. For real spherical harmonics,
the probe of Proposition~1 draws i.i.d.\ Rademacher signs, so $\E[\xi_{r,j}\xi_{r,j'}]=\delta_{jj'}/|b_r|$ and
$\E[\hat\lambda(r)]=|b_r|^{-1}\sum_{j\in b_r}M_{jj}$ by linearity. The Fourier case
($W=I$, $B=\bF^{*}$) needs conjugate-symmetric phases so that $u_r$ is real. We
give that case in full below.

\paragraph{Multi-channel outputs.}
For the RGB Kodak experiments, probes use the channel-summed output:
$\bJ_\Sigma=\sum_c\bJ_c$ and
$\bK_\Sigma=\bJ_\Sigma\bJ_\Sigma^\top$, where $\bJ_c$ is the
Jacobian of channel $c$. Proposition~1 applies to this scalar-output
kernel, and the resulting spatial filter is shared across channels.
The probe targets this kernel, not the full $Nc\times Nc$ block NTK,
and the approximation bound of \cref{sec:supp-proof-perturb} is stated
for it.

We restate the scalar setup. $\bK\in\R^{N\times N}$ is symmetric PSD,
and $\bF$ is the unitary $N$-point DFT. Conditional on the current
network, probe randomness is independent of $\bK$.
Write $M=\bF\bK\bF^{*}$ for
the kernel expressed in Fourier coordinates, and let $\Lambda=\diag(M)$ be its
diagonal and $E=M-\Lambda$ its off-diagonal part.

A real-valued signal $u\in\R^N$ has Fourier coefficients obeying the conjugate
symmetry $\hat u(-k) = \hat u(k)^{*}$. Fix a shell $S_r$ closed under
$k\mapsto-k$ that does not contain
the DC or Nyquist frequency (both self-paired under $k\mapsto -k$, and the same
argument applies to them with a trivial one-dimensional modification noted at
the end). Partition $S_r$ into conjugate pairs $\{k,-k\}$ and pick one
representative $k$ from each pair, giving an index set $S_r^{+}$ with
$|S_r^{+}| = |S_r|/2$. Define
\[
  \begin{aligned}
  \hat u_r(k) &= |S_r|^{-1/2} e^{i\phi_k}, \\
  \hat u_r(-k) &= \hat u_r(k)^{*} = |S_r|^{-1/2} e^{-i\phi_k},
  \end{aligned}
\]
for $k\in S_r^{+}$, with $\phi_k\stackrel{\mathrm{iid}}{\sim}\mathrm{Unif}[0,2\pi)$,
and $\hat u_r(k)=0$ for $k\notin S_r$. This choice guarantees $u_r=\bF^{*}\hat u_r$
is real, and $\norm{u_r}^2 = \norm{\hat u_r}^2 = \sum_{k\in S_r}|S_r|^{-1} = 1$ by
Parseval, so $u_r$ is a unit vector.

By Parseval, $u_r^\top \bK u_r = \hat u_r^{*} M \hat u_r = \sum_{k,k'\in S_r}
\hat u_r(k)^{*} M_{kk'}\hat u_r(k')$. Split the sum into diagonal terms
($k=k'$) and off-diagonal terms ($k\neq k'$):
\[
  u_r^\top \bK u_r = \sum_{k\in S_r} |\hat u_r(k)|^2 M_{kk}
  + \sum_{\substack{k,k'\in S_r \\ k\neq k'}} \hat u_r(k)^{*}\hat u_r(k') M_{kk'}.
\]
The first term is deterministic: $|\hat u_r(k)|^2 = |S_r|^{-1}$ for every
$k\in S_r$, so it equals $|S_r|^{-1}\sum_{k\in S_r}M_{kk} = |S_r|^{-1}\sum_{k\in
S_r}\Lambda_k$, the average diagonal entry over the shell.

For the second (off-diagonal) term, we show its expectation vanishes. Consider
a pair $(k,k')$ with $k\neq k'$, both in $S_r^{+}$ (the case where one or both
indices are the conjugate partner $-k$ of a representative is handled
identically using $\hat u_r(-k)=\hat u_r(k)^{*}$, which only conjugates the
phase factor and does not introduce dependence between different $\phi_k$'s).
Then $\hat u_r(k)^{*}\hat u_r(k') = |S_r|^{-1}e^{-i\phi_k}e^{i\phi_{k'}}$, and
since $\phi_k$ and $\phi_{k'}$ are independent and each uniform on
$[0,2\pi)$, $\E[e^{-i\phi_k}] = \E[e^{i\phi_{k'}}] = 0$, hence
$\E[\hat u_r(k)^{*}\hat u_r(k')] = 0$ by independence. (For a pair $(k,-k)$
within the same conjugate pair, $\hat u_r(k)^{*}\hat u_r(-k) =
|S_r|^{-1}e^{-2i\phi_k}$, which also has zero expectation under
$\phi_k\sim\mathrm{Unif}[0,2\pi)$.) Since $M$ is a fixed matrix independent of
the random phases, linearity of expectation gives
$\E\bigl[\sum_{k\neq k'}\hat u_r(k)^{*}\hat u_r(k')M_{kk'}\bigr]=0$.

Combining the two terms,
\[
  \E\bigl[u_r^\top \bK u_r\bigr] = \frac{1}{|S_r|}\sum_{k\in S_r}\Lambda_k,
\]
which is Proposition~1 of the main paper. If $S_r$ contains the DC or Nyquist frequency,
each self-conjugate coefficient must be real. Draw an independent random sign
$\hat u_r(k)=\pm|S_r|^{-1/2}$ for each such mode. Their cross terms have zero
expectation, so the same argument applies, including in multiple dimensions.
$\blacksquare$

\paragraph{Variance and the stationary special case.} The estimator's variance
is
\[
  \mathrm{Var}\bigl[u_r^\top\bK u_r\bigr] = \E\Bigl[\Bigl(\sum_{k\neq k'}\hat
  u_r(k)^{*}\hat u_r(k')M_{kk'}\Bigr)^2\Bigr],
\]
which depends only on the off-diagonal entries $E_{kk'}=M_{kk'}$ for
$k,k'\in S_r$, $k\neq k'$, and vanishes identically when $\bK$ is exactly
diagonal in the Fourier basis. The estimator is then exact, with zero
variance, for any single draw of the phases.

\paragraph{Probes as implemented.}
The code draws independent uniform phases $\phi_k$ on every coefficient
of a band, takes the real part of the inverse DFT and normalizes it:
$u_r=\mathrm{Re}(\bF^{*}\tilde\xi_r)/\norm{\mathrm{Re}(\bF^{*}\tilde\xi_r)}$.
Its coefficients $\xi_r=\bF u_r$ are conjugate symmetric and supported on
the band. Their moduli, proportional to
$|\cos\frac{\phi_k+\phi_{-k}}{2}|$, vary within the band, and their phases
$\psi_k=\frac{\phi_k-\phi_{-k}}{2}$ are uniform and independent of the
moduli. Hence $\E[\xi_{r,k}^{*}\xi_{r,k'}]=0$ for $k'\neq k$ (for $k'=-k$
because $\E[e^{-2i\psi_k}]=0$), and, since the moduli are exchangeable
within the band and $\norm{\xi_r}=1$, $\E|\xi_{r,k}|^2=1/|S_r|$ when the
band consists of conjugate pairs only, and the estimate is unbiased, as
in Proposition~1. A self-conjugate (DC or Nyquist) mode has a real
coefficient and is not exchangeable with the pairs after normalization.
On our grids only the outermost probed annulus mixes one to three such
modes with at least $1.5\times10^{3}$ paired ones (the DC band is a single
mode and is exact), and a Monte Carlo check puts their weight within
sampling error ($\approx1\%$) of uniform, a negligible effect. \fsd{}-J's
backward probes use only the three lowest annuli. The variance gains the
term $\mathrm{Var}[\sum_k|\xi_{r,k}|^2M_{kk}]$, so the zero-variance case
above applies to the constant-modulus probe of Proposition~1. On $S^2$,
the code projects Gaussian noise on the quadrature grid onto degree $l$
and normalizes it in $\norm{\cdot}_W$. Off-diagonal terms vanish in
expectation as before, and the diagonal is weighted by the Gauss--Legendre
weights ($0.8$--$1.3\times$ uniform across $m$), which gives the band
mean when the degree-$l$ diagonal is constant, as for zonal kernels. On grids the bands are single-radius annuli
$|k|\approx r$ in index units (ellipses in physical frequency on
$512\times768$ images): $r=0$, 16 log-spaced integer radii up to
$\min(H,W)/2$, and the reference radius ($R\approx17$). $\log\hat\lambda$ is
interpolated linearly in $\log|k|$ between them and held constant beyond
$\min(H,W)/2$. Proposition~2 holds for any such diagonal $\hat\Lambda$.

\paragraph{Forward-mode probe and \fsd{}-J.}
For $v\sim\mathcal N(0,I_P)$, drawn independently of the network,
$w=\bJ v$ is one Jacobian--vector product of the channel-summed output,
and $\E[ww^\top]=\bJ\bJ^\top=\bK$. With the orthonormal DFT,
$\E|(\bF w)_k|^2=(\bF\bK\bF^{*})_{kk}=M_{kk}$, so the mean of
$|(\bF w)_k|^2$ over any band is an unbiased estimate of the same band-mean
diagonal as Proposition~1, for every band from the same $w$, and $n$ JVPs are
averaged. Low annuli contain few modes, where one $w$ is noisy, so
\fsd{}-J keeps the backward probe (main paper, Eq.~3) on the three lowest
annuli. Across refreshes, $\log\hat\lambda$ is smoothed by an exponential
moving average with weight $0.5$. On every JVP-estimated annulus it fits
$\log\hat\lambda(r,\phi)=a_r+c_r\cos4\phi$, where $\phi$ is the angle of the frequency, $a_r$ is the log
annulus rate and $b_r=\tfrac12\log(\bar m_{\mathrm{axis}}/\bar m_{\mathrm{diag}})$,
the means of $|(\bF w)_k|^2$ over $\cos4\phi>0.3$ (near the frequency
axes) and $\cos4\phi<-0.3$ (near the diagonals). We set $c_r=0$ on the exact
annuli, and $\lambda_{\mathrm{ref}}$ uses $a_r$. The filter is
$s(k)=g(\hat\lambda(|k|,\angle k))$, interpolated in $\log|k|$ as before.
The moving average and the angular fit are estimators built on unbiased
band means, not unbiased themselves. Still, $\hat\Lambda$ remains diagonal in
$\bF$, so Proposition~2 holds for these rates. A refresh costs two JVPs and
three backward probes instead of 17 backward probes, $1.07$--$1.10\times$
\adam{} per step on Kodak (\cref{sec:supp-cost}). The isotropic variant
\fsd{}-J$_{\mathrm{iso}}$ (one JVP, no angular model) appears in
\cref{sec:supp-devgrid-new,sec:supp-22}. The angular model targets the
within-annulus anisotropy of image kernels (\cref{sec:supp-negative}).

\begin{figure}[t]
\centering
\includegraphics[width=\linewidth]{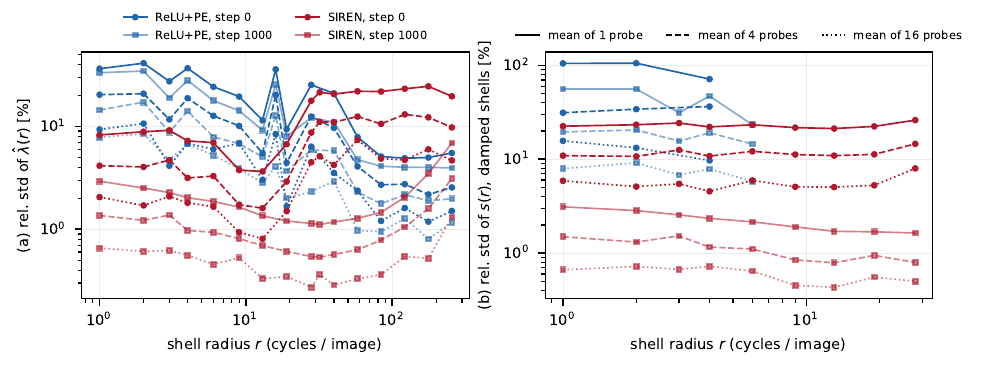}
\caption{\textbf{Accuracy of band-rate probes.} Relative error in
(a) the estimated rates and (b) the damping weights, using 1, 4, or 16 probes.
Measurements compare initialization with step 1000, using 256 probes as the reference.}
\label{fig:supp-probevar}
\end{figure}

\paragraph{Measured variance.}
Single-probe noise decreases during fitting and has a smaller effect on the
filtered residual than on individual damping weights.
We draw 256 independent probes per shell on \texttt{kodim05}, seed 4096,
at initialization and after 1000 \fsd{} steps, using the benchmark
ReLU+PE and SIREN settings (\cref{fig:supp-probevar}).
The median relative standard deviation of the band rates falls from
20\% to 12\% for ReLU+PE and from 13\% to 1.8\% for SIREN.
Averaging 16 probes reduces these values to 3.8\% and 2.9\%
for ReLU+PE, and 3.2\% and 0.5\% for SIREN, respectively.

The ratio to the reference rate amplifies this noise in the damping
weights: on initially damped ReLU+PE shells, the median relative RMS
error is 105\% for one probe and 13\% for 16 probes. Unbiased rates do
not give unbiased damping weights, because clipping and the ratio to the
estimated reference rate are nonlinear.
A single-probe filtered residual differs from the 256-probe
reference by a median 7.9\% initially and 1.3\% after training, and the
corresponding SIREN values are 3.4\% and 0.3\%. On \texttt{kodim01} the
values are 10.2\% and 1.6\% for ReLU+PE, and 2.7\% and 0.2\% for SIREN.
Panel (a) reports rate standard deviations, and panel (b) reports RMS
deviations of damping weights relative to the 256-probe reference.

\section{Proof of the approximation bound (main paper, Proposition~2)}
\label{sec:supp-proof-perturb}

\paragraph{Optimal circulant approximation.}
The operator $\mathbf{C}=B\Lambda B^{*}$, with $\Lambda=\diag(B^{*}\bK B)$, is the
approximation of $\bK$ nearest in Frobenius norm among operators diagonal
in $B$. On a periodic grid, it is T.~Chan's optimal circulant
preconditioner~\cite{chan1988optimal} (its BCCB analogue in 2D).
By Proposition~1 of the main paper, each backward probe estimates its band
mean at the probed bands (up to the reweighting of the implemented probe,
\cref{sec:supp-proof-unbiased}), and \fsd{} interpolates these means
across frequencies, so its rates $\hat\Lambda$ estimate the eigenvalues
$\Lambda$ of $\mathbf{C}$ (constant within a band: an isotropic circulant
on grids and a rotation-invariant operator on $S^2$). The mismatch in
Proposition~2 is exactly $\norm{E}_F=\norm{\bK-\mathbf{C}}_F$, and the
estimation error enters as $\norm{\Lambda-\hat\Lambda}_F$. \fsd{} thus applies clipped circulant
preconditioning with eigenvalues estimated from the evolving network.

\paragraph{Frobenius bound (main paper, Eq.~5).}
Let $W$ be positive diagonal and $B^{*}WB=I$. The matrix
$M=B^{*}W\bK WB$ is Hermitian positive semidefinite. Write
$M=\Lambda+E$, where $\Lambda=\diag(M)$, and let $\hat\Lambda$
be nonnegative and diagonal. Fix $\lambda_{\mathrm{ref}}>0$ and define
$g(\lambda)=\min(1,\lambda_{\mathrm{ref}}/\lambda)$ for $\lambda>0$
and $g(\lambda)=1$ for $\lambda\le0$. Both filters use this same
reference, including when it is estimated from probes. The Frobenius
bound below holds whether or not $B$ is complete, but identifying it
with the full residual operators additionally requires $BB^{*}W=I$.

\emph{Step 1 (scalar Lipschitz bound).}
The function $g$ is constant below $\lambda_{\mathrm{ref}}$, continuous
at that threshold, and has derivative magnitude
$\lambda_{\mathrm{ref}}/\lambda^2\le1/\lambda_{\mathrm{ref}}$ above it.
Hence $|g(a)-g(b)|\le|a-b|/\lambda_{\mathrm{ref}}$ for all real $a,b$.

\emph{Step 2 (Hermitian matrices in Frobenius norm).}
Let $M=\sum_i a_i p_i p_i^{*}$ and
$\hat\Lambda=\sum_j b_j q_j q_j^{*}$ be orthonormal eigendecompositions.
Then
\begin{align*}
q_j^{*}[g(M)-g(\hat\Lambda)]p_i
  &=[g(a_i)-g(b_j)]q_j^{*}p_i,\\
q_j^{*}(M-\hat\Lambda)p_i
  &=(a_i-b_j)q_j^{*}p_i.
\end{align*}
Unitary invariance of the Frobenius norm therefore gives
\begin{align*}
\norm{g(M)-g(\hat\Lambda)}_F^2
 &=\sum_{i,j}|g(a_i)-g(b_j)|^2|q_j^{*}p_i|^2\\
 &\le\frac{1}{\lambda_{\mathrm{ref}}^2}
   \sum_{i,j}|a_i-b_j|^2|q_j^{*}p_i|^2\\
 &=\frac{\norm{M-\hat\Lambda}_F^2}{\lambda_{\mathrm{ref}}^2}.
\end{align*}
In the Frobenius norm, the scalar Lipschitz constant carries over to
Hermitian matrices directly.

\emph{Step 3 (full residual operators).}
For complete $B$, $Q=W^{1/2}B$ is unitary and
$W^{1/2}\bK W^{1/2}=QMQ^{*}$. Consequently,
\begin{align*}
\bS^\star&=g(\bK W)=B\,g(M)\,B^{*}W,\\
\bS_B&=B\,g(\hat\Lambda)\,B^{*}W.
\end{align*}
Define $\norm{A}_{W\to W}=\op{W^{1/2}AW^{-1/2}}$.
Unitary invariance and $\op{X}\le\norm{X}_F$ yield
\begin{align*}
\norm{\bS^\star-\bS_B}_{W\to W}
 &=\op{g(M)-g(\hat\Lambda)}\\
 &\le\frac{\norm{M-\hat\Lambda}_F}{\lambda_{\mathrm{ref}}}.
\end{align*}
Finally, $E$ is off-diagonal and $\Lambda-\hat\Lambda$ is diagonal,
so $\norm{M-\hat\Lambda}_F^2=\norm{E}_F^2+
\norm{\Lambda-\hat\Lambda}_F^2$. Taking $W=I$ proves the
main-paper statement. $\blacksquare$

\paragraph{Interpretation.}
The bound needs no spectral gap. It separates basis mismatch from
assigned-rate error, which covers band averaging, interpolation, probe
noise and kernel drift between refreshes. A diagonal kernel with assigned
rates equal to its diagonal suffices for exact balancing. Since $g$ is
constant below the threshold, it is not necessary. The bound
is loose when $\norm{E}_F$ is large relative to $\lambda_{\mathrm{ref}}$,
even if the off-diagonal energy share is small. It bounds the error of
the gradient-descent operator, and \cref{sec:supp-local-rate} turns it into a
contraction rate for a fixed kernel. A truncated basis gives a bound for
the compressed kernel. When $E\ne0$, $\bS_B$ and $\bK W$ need not commute,
and their product need not be self-adjoint in the weighted inner product.

\paragraph{Band resolution and estimation error.}
For band-constant assignments, define
$\bar\lambda_r=|b_r|^{-1}\sum_{j\in b_r}M_{jj}$ and
$\hat\Lambda_{jj}=\hat\lambda_r$ for $j\in b_r$. Then
\begin{align*}
\norm{M-\hat\Lambda}_F^2
={}&\norm{E}_F^2
+\sum_r\sum_{j\in b_r}(M_{jj}-\bar\lambda_r)^2\\
&+\sum_r|b_r|(\bar\lambda_r-\hat\lambda_r)^2.
\end{align*}
The cross term vanishes because each band's deviations from its
mean sum to zero. Thus within-band variation remains even with exact
band averages: rates $1$ and $9$ in one band, with reference $1$,
yield the shared multiplier $1/5$ instead of the ideal multipliers
$1$ and $1/9$. This decomposition assumes band-constant assignments,
while the general bound also covers per-mode interpolation.

\paragraph{From filter error to local convergence.}
\label{sec:supp-local-rate}
For a fixed scalar-output kernel $\bK\succ0$ on a uniform grid,
let $m=\lambda_{\min}(\bK)$, $L=\lambda_{\max}(\bK)$,
$a=\min(m,\lambda_{\mathrm{ref}})$, and
$b=\min(L,\lambda_{\mathrm{ref}})$.
Suppose a fixed symmetric filter satisfies
$\op{\bS_B-\bS^\star}\le\delta$ and set $\epsilon=L\delta$.
Then, with $A=\bK^{1/2}\bS_B\bK^{1/2}$,
\[
 \op{A-\bK^{1/2}\bS^\star\bK^{1/2}}\le\epsilon.
\]
Weyl's inequality places every eigenvalue of $A$ in
$[a-\epsilon,b+\epsilon]$. If $\epsilon<a$, the fixed linear
update $\be_{t+1}=(I-h\bK\bS_B)\be_t$, with
$h=\eta/N=2/(a+b)$, therefore obeys
\[
 \norm{\bK^{-1/2}\be_t}_2
 \le\left(\frac{b-a+2\epsilon}{a+b}\right)^t
       \norm{\bK^{-1/2}\be_0}_2.
\]
Indeed, $z_t=\bK^{-1/2}\be_t$ evolves by the symmetric matrix
$I-hA$, whose spectral radius has the stated bound. Compared with
unpreconditioned gradient descent at its optimal constant step,
whose worst-case contraction factor is $(L-m)/(L+m)$, this bound
is strictly smaller when
\[
 \epsilon<\frac{aL-bm}{L+m}.
\]
For a singular kernel, restrict to its range, use the smallest
positive eigenvalue for $m$ and the restricted inverse, and assume
the initial residual lies in that range.

As an arithmetic illustration, take
$\bK=\left(\begin{smallmatrix}1&0.02\\0.02&9\end{smallmatrix}\right)$,
$B=I$, $\hat\Lambda=\diag(1,9)$, and
$\lambda_{\mathrm{ref}}=3$. The approximation bound gives
$\delta\le\sqrt{2}(0.02)/3$, hence $\epsilon\approx0.085$.
The certified contraction factor is below $0.543$, compared with
the unpreconditioned factor $0.800$, so the condition is satisfiable.
The result holds for a fixed kernel and filter and bounds the
per-iteration contraction in the $\bK^{-1/2}$-weighted norm.

\paragraph{Measured off-diagonal energy.}
Basis alignment varies by domain and changes during training, and
global alignment alone does not determine the quality--time advantage.
On two $64\times64$ image fits with a Fourier-feature ReLU network,
the exact kernel's off-diagonal energy share
$\norm{E}_F^2/\norm{\bK}_F^2$ is 0.236 for a DIV2K crop and 0.264
for a synthetic grain texture after 1000 \adam{} steps, and the
residual-weighted ratios $\norm{E\be_t}/\norm{\bK\be_t}$ are
0.35/0.37 and 0.37/0.40 at steps 1000/3000. \fsd{} outperforms
\iga{} on the first target and underperforms on the second.

The spherical-harmonic basis is better aligned at initialization.
Using degrees $l<32$ on a $512\times1024$ Gauss--Legendre grid,
the off-diagonal share is 0.0093 for ReLU, 0.0063 for ReLU+PE,
and 0.0128 for SIREN on one development panorama (0.0058--0.0121
across degree cutoffs). After 1000 \adam{} steps, the shares
rise to 0.15--0.37, 0.07--0.26, and 0.08--0.11, respectively.
For plain ReLU with a rotation-invariant first layer, finite-width
variation causes most of the initial mismatch: 16 width-256 draws
range from 0.004 to 0.027, while their averaged kernel has share 0.0009.

\paragraph{At Kodak resolution.} With the paper's architectures and settings
(six images, kodim01/03/07/12/17/23, full $768\times512$ grid, matrix-free exact
\eNTK{}, \adam{} checkpoints) the share is higher than at $64^2$:
$0.31$ $[0.17,0.45]$ (ReLU+PE) and $0.55$ $[0.41,0.75]$ (SIREN) after 1000 steps,
and $0.46$ and $0.66$ after 3000 (medians [range]).

\begin{figure*}[t]
\centering
\includegraphics[width=0.9\linewidth]{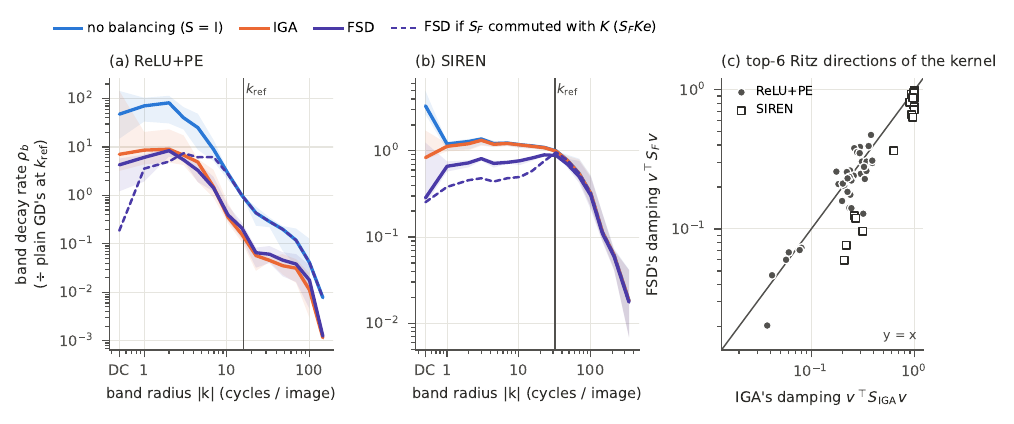}
\caption{\textbf{Spectral correction in a fixed basis.}
(a, b) Bandwise residual-decay rates on six Kodak images, normalized by
the plain-gradient rate at $k_{\mathrm{ref}}$. Bands show the range.
Dashed curves assume the filter commutes with the kernel.
(c) Attenuation of the six fastest kernel directions. The line denotes equal attenuation.}
\label{fig:supp-mechanism}
\end{figure*}

\paragraph{Correction of fast kernel directions.}
Useful spectral adjustment does not require eigenbasis alignment.
We examine six Kodak images at checkpoints from steps 500--3000
(\cref{fig:supp-mechanism}). For ReLU+PE, the six fastest Ritz
directions place 85--96\% of their energy in the bands damped by
\fsd{}, and \fsd{} attenuates them as much as \iga{} does (median
ratio 0.96). Neither equals ideal eigenvalue clipping. Both corrections
remove 86--93\% of the plain gradient-descent update and are nearly
parallel, with median cosine 1.00 and minimum 0.88.

These similarities hold despite non-commutativity. The ratio
$\norm{\bK\bS_F\be-\bS_F\bK\be}/\norm{\bK\bS_F\be}$ is
1.7--2.1 for \fsd{} and 1.8--2.1 for \iga{}.
For any unit direction $v$, attenuation is
$v^\top\bS_Fv=\sum_k s(|k|)|\hat v(k)|^2$, so its frequency support
determines it even when $v$ is not a Fourier mode.
On SIREN, \iga{} changes the update by 6--8\% at steps 500--1000, whereas \fsd{}
applies about 20\% damping below $k_{\mathrm{ref}}$.

At \adam{} checkpoints, both operators reduce ReLU+PE rates across
bands by about tenfold. The flat profile appears along \fsd{}'s own
trajectory. Alignment does not rank the per-image AUC gains: the
correlations between off-diagonal share and gain over the six images
are $+0.49$ for ReLU+PE and $-1.00$ for SIREN.
Panels (a, b) use step-1000 checkpoints, and panel (c) pools steps 500--3000.

\paragraph{The probe as a trace estimator.} The probe is a one-sample,
per-band Hutchinson-type estimator~\cite{hutchinson1990stochastic}: unbiased for the
average diagonal of the kernel on a band (not for an eigenvalue), with variance
driven only by the band's off-diagonal entries (\cref{sec:supp-proof-unbiased}).

\paragraph{Measured spectral decay.} On Kodak, the probed shell rates of a
ReLU+PE network at the end of training follow a power law with log-log slope
$\approx-1.8$ over shells $2$--$128$ (mean over 24 images). The rate at shell 16
is $\approx19\times$ that at shell 58 and $\approx150\times$ that at shell 122.
Plain ReLU is steeper ($\approx-2.7$), and the periodic-activation networks are
much flatter (slopes $-0.5$ to $-1.0$). These are band-mean kernel rates, the
quantity \fsd{} damps.

\section{Kodak experiments: protocol details and full results}
\label{sec:supp-kodak}

\subsection{Matched-time protocol, tuning and selected settings}
\label{sec:supp-protocol-new}

This subsection gives the protocol of the main paper's Table~1.
\Cref{sec:supp-oldprotocol} covers \iga{}'s step-indexed protocol.

\paragraph{Code and networks.} We use \iga{}'s official image-fitting code and
networks (4-layer MLPs with 3 hidden layers of 256 units, and \iga{} with
$32\times32$ patches). \fsd{} and \fsd{}-J (\cref{sec:supp-proof-unbiased})
filter the residual before an unmodified \adam{} step.

\paragraph{Idle clock.} Per-step costs come from a dedicated bench on an
exclusive GPU with pinned cores (8 threads): 330 steps per arm, three
interleaved rounds, cost $=$ median over rounds of the mean step time over
steps 30--330, probes at their real cadence (\cref{tab:t2-cost}). An
end-to-end check of full runs on the idle GPU agrees to within $1.3\%$, and
a second pinned bench to within $0.7\%$. The runs themselves shared GPUs,
so the time axis is steps $\times$ idle cost. \fsd{}-J's step budgets were
set from a cost extrapolation ($1.09$--$1.12\times$) before its direct
bench ($1.07$--$1.10\times$, rounds within $1.1\%$), so its runs stop
$1$--$2\%$ short of $T$, which can only lower its numbers.

\paragraph{Budget and schedule.} $T=10\,000\times$ \adam{}'s step cost.
Every other arm runs $\mathrm{round}(T/\mathrm{cost})$ steps, with its
single $\times0.1$ learning-rate decay at $0.3$ of its own steps.

\paragraph{Metrics.} PSNR@$T$ is the best-so-far PSNR at $T$, which is the
best PSNR of the run, since each run ends at $T$. AUC$[0,T]$ integrates the
best-so-far curve. Time to target is the first time the best-so-far PSNR
reaches the final PSNR of the \adam{} run of the same image and seed,
reported as a median fraction of $T$ over runs together with the fraction of
runs that reach it.

\paragraph{Selection.} The rule was declared before any test run: per
architecture and method, the configuration with the highest mean
development AUC over \texttt{kodim05/06} (seed 4096). Ties within $0.05$\,dB
go to the published setting, otherwise to the smaller learning rate.
The \adam{} grid has nine learning rates ($10^{-4}$ to $10^{-2}$ in half decades)
on ReLU+PE, ReLU and SIREN and $\{5.6,10,18\}\times10^{-4}$ on the FINER
variants. The \iga{} grid is learning rate $\{1,2.5,5\}\times10^{-3}$ $\times$ cutoff
$m$. The \fsd{} and \fsd{}-J grid is learning rate $\{1,2.5,5\}\times10^{-3}$ $\times$
$k_{\mathrm{ref}}\in\{8,16,32\}$, with $k_{\mathrm{ref}}$ and \iga{}'s cutoff $m$ fixed to the step-indexed protocol's
values ($m=20$) on the three FINER variants. We froze the selection, with SHA-256
hashes of its inputs, before the test runs (\cref{tab:supp-selected}).
WIRE-FINER's \adam{} optimum lies at the top of its three-point grid. Two
extension runs at $3.2$ and $5.6\times10^{-3}$ end lower on both
development images ($26.40$/$26.79$ and $25.43$/$28.47$ vs.\
$27.17$/$29.18$\,dB final PSNR), so the frozen choice stands.
After freezing, we extended the baseline grids: \iga{}'s learning rate
to $10^{-2}$ on ReLU+PE, to $2.5$ and $5\times10^{-4}$ on ReLU, and to
$5\times10^{-4}$ on SIREN and the FINER variants, each with its full cutoff
grid. \adam{}'s optimum is interior on every architecture. No extension
point beats a frozen \adam{} or \iga{} cell beyond the $0.05$\,dB tie
margin (the closest is ReLU \iga{} at $5\times10^{-4}$, $m=35$, $+0.02$\,dB),
so every baseline setting stands.
We swept $k_{\mathrm{ref}}\in\{8,16,32,64\}$ for \fsd{} and \fsd{}-J on the
FINER variants (where the frozen grid had kept $k_{\mathrm{ref}}$ fixed) and
added one learning rate beyond each \fsd{}/\fsd{}-J grid edge. Three
development optima move: FINER \fsd{} to $k_{\mathrm{ref}}=16$ ($+0.42$\,dB
development AUC), Gauss-FINER \fsd{}-J to $32$ ($+0.07$) and WIRE-FINER
\fsd{}-J to $4$ ($+0.07$). Table~1 keeps the frozen selections. The moved
settings give $36.12$, $36.14$ and $33.13$\,dB at $T$ on the test set
(frozen: $36.94$, $35.99$, $33.16$, with $n=24$ each), which changes no ordering.
The FINER \fsd{} drop is a development--test mismatch: $k_{\mathrm{ref}}=16$
gains on the hard images (\texttt{kodim01/08}, like the development pair) and
loses $2$--$3$\,dB on the easy ones.

\paragraph{Test.} \texttt{kodim01}--\texttt{04} and \texttt{07}--\texttt{10}
$\times$ seeds $\{4096,1,2\}$ ($n=24$ per cell, as in Table~1 of the main paper), and
all 22 non-development images at seed 4096 (\cref{sec:supp-22}). The
development images never enter a test number.

\begin{table}[h]
\centering\small
\setlength{\tabcolsep}{3pt}
\resizebox{\linewidth}{!}{%
\begin{tabular}{@{}lcccccc@{}}
\toprule
 & \adam{} & \multicolumn{2}{c}{\iga{}} & \multicolumn{2}{c}{\fsd{} / \fsd{}-J} \\
\cmidrule(lr){2-2}\cmidrule(lr){3-4}\cmidrule(l){5-6}
Arch & lr & lr & $m$ & lr & $k_{\mathrm{ref}}$ \\
\midrule
ReLU+PE     & $1.8\!\times\!10^{-3}$ & $5\!\times\!10^{-3}$ & 20 & $2.5\!\times\!10^{-3}$ / $2.5\!\times\!10^{-3}$ & 32 / 32 \\
ReLU        & $1.8\!\times\!10^{-3}$ & $10^{-3}$ & 25 & $2.5\!\times\!10^{-3}$ / $10^{-3}$ & 8 / 8 \\
SIREN       & $10^{-3}$ & $10^{-3}$ & 20 & $10^{-3}$ / $10^{-3}$ & 32 / 32 \\
FINER       & $10^{-3}$ & $10^{-3}$ & 20 & $10^{-3}$ / $10^{-3}$ & 32 / 32 \\
Gauss-FINER & $10^{-3}$ & $10^{-3}$ & 20 & $10^{-3}$ / $10^{-3}$ & 16 / 16 \\
WIRE-FINER  & $1.8\!\times\!10^{-3}$ & $10^{-3}$ & 20 & $10^{-3}$ / $10^{-3}$ & 16 / 16 \\
\bottomrule
\end{tabular}}
\caption{\textbf{Selected settings for the main paper's Table~1.}
Mean development AUC on \texttt{kodim05/06}, with the tie rule above.
Both \fsd{} variants probe every 100 steps.}
\label{tab:supp-selected}
\end{table}

\subsection{Development grid}
\label{sec:supp-devgrid-new}

\Cref{tab:supp-devbest} gives the best mean development AUC of every method
over its grid. Two frozen selections differ from the raw best cell by the
tie rule: ReLU \fsd{}-J learning rate $10^{-3}$ for $2.5\times10^{-3}$
($19.96$ vs.\ $19.99$) and SIREN \iga{} $m=20$ for $m=30$ ($28.50$ vs.\
$28.53$).

\begin{table}[h]
\centering\small
\setlength{\tabcolsep}{4pt}
\begin{tabular}{@{}lccccc@{}}
\toprule
Arch & \adam{} & \iga{} & \fsd{} & \fsd{}-J$_{\mathrm{iso}}$ & \fsd{}-J \\
\midrule
ReLU+PE     & 24.61 & 27.01 & 27.17 & 27.44 & \textbf{27.66} \\
ReLU        & 19.40 & 19.84 & 19.74 & 19.94 & \textbf{19.99} \\
SIREN       & 28.88 & 28.53 & 29.47 & 29.84 & \textbf{29.94} \\
FINER       & 31.66 & 31.68 & 31.85 & 32.42 & \textbf{32.43} \\
Gauss-FINER & 29.92 & 30.05 & 30.45 & \textbf{30.49} & \textbf{30.49} \\
WIRE-FINER  & 26.79 & 27.67 & 27.87 & \textbf{27.92} & 27.81 \\
\bottomrule
\end{tabular}
\caption{\textbf{Development grid, best against best.}
Mean AUC$[0,T]$ (dB) over \texttt{kodim05/06}, seed 4096, at matched time.
\fsd{}-J$_{\mathrm{iso}}$: one JVP, three exact annuli and the moving average,
without the anisotropic model.}
\label{tab:supp-devbest}
\end{table}

\subsection{All 22 non-development images at one seed}
\label{sec:supp-22}

\Cref{tab:supp-22} repeats the protocol on all 22 non-development images at
seed 4096, the eight test images and the remaining 14. The ordering of the
main table holds on every architecture. \fsd{}-J's margins over \iga{} at
$T$ are $+0.71$ (ReLU+PE), $+0.52$ (ReLU), $+1.50$ (SIREN), $+0.16$ (FINER),
$+0.38$ (Gauss-FINER) and $+0.34$\,dB (WIRE-FINER). The time to target
is $0.52$--$0.64\times$ \iga{}'s where \iga{} reaches it (FINER $0.31$ vs.\ $0.59\,T$). On
SIREN, \iga{} reaches the target on $45\%$ of the images. On FINER,
\fsd{}-J reaches \adam{}'s final PSNR on $86\%$ of the images and \iga{} on
$95\%$.

\begin{table*}[t]
\centering\small
\setlength{\tabcolsep}{3pt}
\resizebox{\linewidth}{!}{%
\begin{tabular}{@{}l ccccc ccccc ccccc@{}}
\toprule
 & \multicolumn{5}{c}{PSNR@$T$ (dB)} & \multicolumn{5}{c}{AUC$[0,T]$ (dB)} & \multicolumn{5}{c}{Reach / median time to \adam{} final} \\
\cmidrule(lr){2-6}\cmidrule(lr){7-11}\cmidrule(l){12-16}
Arch & A & I & F & F-J$_{\mathrm{iso}}$ & F-J & A & I & F & F-J$_{\mathrm{iso}}$ & F-J & A & I & F & F-J$_{\mathrm{iso}}$ & F-J \\
\midrule
ReLU+PE     & 29.38 & 32.12 & 32.36 & 32.62 & \textbf{32.83} & 27.66 & 30.45 & 30.79 & 31.01 & \textbf{31.24} & 55\%/0.99 & 100\%/0.20 & 100\%/0.15 & 100\%/0.14 & 100\%/\textbf{0.12} \\
ReLU        & 22.82 & 23.09 & 23.33 & \textbf{23.70} & 23.60 & 21.87 & 22.34 & 22.22 & \textbf{22.73} & 22.69 & 59\%/0.99 & 91\%/0.53 & 86\%/0.40 & 100\%/\textbf{0.30} & 100\%/\textbf{0.30} \\
SIREN       & 33.18 & 33.27 & 34.25 & 33.76 & \textbf{34.77} & 31.59 & 31.55 & 32.36 & 32.20 & \textbf{32.80} & 77\%/0.97 & 45\%/-- & 100\%/0.41 & 82\%/0.39 & 100\%/\textbf{0.31} \\
FINER       & 35.44 & 36.11 & 36.10 & 36.18 & \textbf{36.27} & 34.01 & 34.46 & 34.56 & 34.76 & \textbf{34.81} & 73\%/0.97 & 95\%/0.59 & 95\%/0.44 & 86\%/\textbf{0.31} & 86\%/\textbf{0.31} \\
Gauss-FINER & 34.46 & 34.75 & 35.12 & \textbf{35.15} & 35.13 & 32.64 & 33.01 & 33.45 & \textbf{33.55} & 33.53 & 50\%/-- & 73\%/0.78 & 95\%/0.55 & 95\%/0.51 & 95\%/\textbf{0.50} \\
WIRE-FINER  & 31.44 & 32.06 & 32.38 & \textbf{32.44} & 32.40 & 29.87 & 30.91 & 31.23 & \textbf{31.33} & 31.29 & 68\%/0.99 & 100\%/0.48 & 100\%/0.30 & 100\%/\textbf{0.28} & 100\%/\textbf{0.28} \\
\bottomrule
\end{tabular}}
\caption{\textbf{Kodak, all 22 non-development images, seed 4096, matched time.}
A/I/F denotes \adam{}/\iga{}/\fsd{}, and F-J$_{\mathrm{iso}}$ and F-J are the isotropic
and anisotropic forward-mode variants. Settings and costs are as in
\cref{tab:supp-selected,tab:t2-cost}. Best in bold. Reach: fraction of images whose
best-so-far PSNR reaches the final PSNR of the \adam{} run of the same image within
$T$. Time: median over images as a fraction of $T$ (--: fewer than half reach it).}
\label{tab:supp-22}
\end{table*}

\subsection{Add-on to a published method: FR-INR}
\label{sec:supp-addon}

\paragraph{Recipe.} FR-INR~\cite{shi2024frinr} (CVPR 2024) reparameterizes each
layer's weights in a fixed Fourier basis. We use its released 2D-fitting code and
configuration: Kodak, \adam{}, $10\,000$ full-batch iterations, learning rate
$\times0.1$ at iteration 3000, a first layer plus three Fourier-reparameterized
layers of 256 units, $128/128/32$ high/low/phase bases ($8192$ per layer),
$\alpha=0.05$ (ReLU) or $0.01$ (sine), $\omega_0=30$, and NeRF positional encoding
with 6 octaves for the ReLU+PE variant. The two rows are the paper's
``MLP+ReLU+PE+FR'' and ``MLP+Sin+FR''. We register the frozen bases as buffers
instead of non-trainable parameters, so that the JVP probe draws tangents along
trainable directions alone. The forward pass and the \adam{} trajectory are
unchanged. Every arm is tuned on the development images by the rule
of \cref{sec:supp-protocol-new}. \adam{} is tuned over its learning rate (selected
$5\times10^{-4}$ for ReLU+PE, where $1.25\times10^{-3}$ collapses, and the paper's
$10^{-4}$ for sine). \fsd{}-J is tuned over learning rate $\times$ $k_{\mathrm{ref}}$
(selected $2.5\times10^{-4}$ with $k_{\mathrm{ref}}=32$, and $10^{-4}$ with
$k_{\mathrm{ref}}=16$). \iga{} as an add-on is tuned over a six-cell learning rate $\times$
$m$ grid (selected $2.5\times10^{-4}$, $m=30$, on both variants). All arms train
for \adam{}'s 10k-iteration idle time $T$. \adam{} and \fsd{}-J keep the recipe's
decay at iteration 3000 (for \fsd{}-J, $0.33$ of its $9214$--$9268$ steps). \iga{}
runs $1921$ (ReLU+PE) and $2384$ (SIREN) steps and decays at $0.3$ of them.
Idle per-step costs (ms) are $39.1$, $42.4$ and $203$ for ReLU+PE \adam{}, $+$\fsd{}-J
and $+$\iga{}, and $52.4$, $56.6$ and $220$ for sine. The FR-INR repository has no
licence file, so we cite the paper.

\paragraph{Result.} On the 8 test images $\times$ 3 seeds (\cref{tab:supp-addon}),
\fsd{}-J adds $2.1$ and $2.0$\,dB at matched time and reaches \adam{}'s final PSNR
at $0.33$ and $0.36\,T$, on $100\%$ and $96\%$ of the runs. Its runs are $8\%$
shorter in iterations ($9214$--$9267$), so the equal-iteration gap is at least
the matched-time gap. \iga{} as an add-on costs $5.2\times$ and
$4.2\times$ \adam{} per step on this $6.3$M-parameter network, since its Jacobian
cost scales with the parameter count ($1.5$--$2\times$ on the main-grid networks).
At matched time it ends below \adam{} by $2.70$ and $0.86$\,dB ($[-3.17,-2.22]$ and
$[-1.26,-0.47]$, beating \adam{} at $T$ in $0$ and $4$ of $24$ runs) and reaches
\adam{}'s final PSNR on $0\%$ and $17\%$ of the runs. \fsd{}-J leads it by $4.81$
and $2.81$\,dB in $24$ of $24$ runs. Without the decay (\iga{}'s runs end before
iteration 3000), \iga{} reaches $32.35$\,dB on ReLU+PE, $1.4$\,dB below \adam{}.

\begin{table}[h]
\centering\small
\setlength{\tabcolsep}{3pt}
\resizebox{\linewidth}{!}{%
\begin{tabular}{@{}llccccc@{}}
\toprule
FR-INR variant & arm & cost & PSNR@$T$ & AUC$[0,T]$ & reach & time \\
\midrule
ReLU+PE    & \adam{} (tuned)   & $1.00\times$ & 33.77 & 31.05 & 67\%  & 0.99 \\
           & $+$\iga{}         & $5.21\times$ & 31.08 & 29.55 & 0\%   & -- \\
           & $+$\fsd{}-J       & $1.09\times$ & \textbf{35.88} & \textbf{33.49} & 100\% & \textbf{0.33} \\
\midrule
SIREN      & \adam{} (tuned)   & $1.00\times$ & 37.09 & 35.01 & 71\%  & 0.99 \\
           & $+$\iga{}         & $4.19\times$ & 36.23 & 33.50 & 17\%  & -- \\
           & $+$\fsd{}-J       & $1.08\times$ & \textbf{39.05} & \textbf{36.82} & 96\%  & \textbf{0.36} \\
\bottomrule
\end{tabular}}
\caption{\textbf{FR-INR with its own recipe, plus \iga{} or \fsd{}-J as an add-on.}
Kodak test images \texttt{01}--\texttt{04} and \texttt{07}--\texttt{10} $\times$
seeds $\{4096,1,2\}$ ($n=24$) at matched idle time $T$ ($391$\,s ReLU+PE, $524$\,s
SIREN). Mean PSNR in dB. Reach and median time to the final PSNR of the \adam{}
run of the same image and seed, as in the main paper's Table~1.}
\label{tab:supp-addon}
\end{table}

\subsection{DIV2K}
\label{sec:supp-div2k}

We fit the first eight DIV2K validation images~\cite{agustsson2017div2k}
(\texttt{0801}--\texttt{0808}, centre $1536{\times}1024$ crop, downsampled to
$768{\times}512$, the Kodak size) with ReLU+PE and SIREN, using the step-indexed Kodak
configurations unchanged (\cref{tab:supp-hparams}, seed 4096, \iga{}'s step-indexed
schedule) and the idle, pinned-core Kodak per-step costs of the same architecture
(\cref{tab:t2-cost}, with \fsd{} at $1.224\times$/$1.212\times$ and \iga{} at
$1.910\times$/$1.736\times$ \adam{} for ReLU+PE/SIREN). \Cref{tab:supp-div2k} shows
the Kodak pattern: \fsd{} leads at $T/2$ and in AUC on both architectures.
On ReLU+PE, \iga{} is $0.13$\,dB ahead at $T$ and has the higher final PSNR
($0.57$\,dB, all eight images), whereas on SIREN \fsd{} is ahead at every metric on
all eight images. Median time to \adam{}'s final PSNR, as a fraction of $T$, is
$0.24$ for \iga{} and $0.17$ for \fsd{} on ReLU+PE ($1.47\times$) and $1.08$ and
$0.50$ on SIREN ($2.17\times$, with \iga{} reaching it on $7/8$). On the
single-bench Kodak clock of \cref{sec:supp-oldprotocol}, cells differ by at most
$0.07$\,dB and the ratios are $1.45\times$ and $2.14\times$.

\begin{table}[h]
\centering\small
\setlength{\tabcolsep}{2.5pt}
\resizebox{\linewidth}{!}{%
\begin{tabular}{@{}llccc c@{}}
\toprule
Arch & metric & \adam{} & \iga{} & \fsd{} & \fsd{}$-$\iga{} (wins) \\
\midrule
ReLU+PE & PSNR@$T/4$ & 24.91 & 26.78 & \textbf{27.17} & $+0.39$ (6/8) \\
        & PSNR@$T/2$ & 25.55 & 27.82 & \textbf{28.26} & $+0.44$ (7/8) \\
        & PSNR@$T$   & 26.64 & \textbf{29.19} & 29.05 & $-0.13$ (4/8) \\
        & AUC$[0,T]$ & 25.13 & 27.45 & \textbf{27.65} & $+0.21$ (7/8) \\
        & final      & 26.65 & \textbf{29.87} & 29.30 & $-0.57$ (0/8) \\
        & max        & 26.66 & \textbf{29.95} & 29.32 & $-0.63$ (0/8) \\
\midrule
SIREN   & PSNR@$T/4$ & 28.55 & 28.32 & \textbf{28.73} & $+0.40$ (8/8) \\
        & PSNR@$T/2$ & 29.93 & 28.89 & \textbf{30.87} & $+1.98$ (8/8) \\
        & PSNR@$T$   & 30.71 & 30.75 & \textbf{31.45} & $+0.70$ (8/8) \\
        & AUC$[0,T]$ & 29.31 & 29.00 & \textbf{29.70} & $+0.71$ (8/8) \\
        & final      & 30.69 & 31.13 & \textbf{31.49} & $+0.36$ (8/8) \\
        & max        & 30.73 & 31.17 & \textbf{31.57} & $+0.40$ (8/8) \\
\bottomrule
\end{tabular}}
\caption{\textbf{Transfer to DIV2K.}
Mean PSNR (dB) on eight validation images at $768\times512$,
seed 4096, on the idle pinned-core Kodak clock. Parentheses count \fsd{} wins over
\iga{}, and metrics follow \cref{tab:supp-main}.}  %
\label{tab:supp-div2k}
\end{table}

\subsection{Method variants, and where the gains are large}
\label{sec:supp-negative}

\paragraph{Method variants.} Each was tested on the development images at matched
time, on top of the selected \fsd{}-J cell, and the numbers are mean development AUC.
\emph{Reference annulus.} AUC is flat near the selected $k_{\mathrm{ref}}$ and falls
away from it. For ReLU+PE, $k_{\mathrm{ref}}=2$: $25.50$, $16$: $27.36$, $32$: $27.66$,
$64$: $26.13$. For SIREN, $8$: $29.47$, $16$: $29.70$, $32$: $29.94$, $64$: $29.95$,
$128$: $27.75$. For FINER, $32$: $32.43$, $64$: $31.36$. For ReLU, $4$: $20.04$, $8$:
$19.99$, $16$: $18.7$, $32$: $15.3$. \emph{Damping floor} $s_{\min}$: ReLU+PE
($k_{\mathrm{ref}}=16$) none $27.36$, $0.05$: $26.38$, $0.1$: $25.91$, and ReLU $0.05$:
$19.89$ vs.\ $19.99$. \emph{Probing \adam{}'s preconditioned kernel} (tangents scaled
by $D^{1/2}$): ReLU+PE $24.69$ vs.\ $27.66$. This uses \fsd{}-J's JVP
tangents. With backward probes on plain \fsd{}, the same proxy leaves
ReLU+PE unchanged (\cref{tab:supp-basis}). \emph{Windowed (space--frequency)
\fsd{}}: per-block annulus rates from a sine-windowed short-time Fourier transform
of the same JVP map (50\% overlap, overlap-add), ReLU+PE, 300 steps: global
$21.52$\,dB, blocks of $256$: $21.16$, $128$: $20.73$, $64$: $20.51$, at $6$--$23\%$
extra cost. The kernel is close to shift invariant, so localization adds
estimator noise and no structure. A learning rate of $5\times10^{-3}$ collapses on every
architecture.

\paragraph{Where the gains are large.} Measured on the exact \eNTK{} in the Fourier
basis (\texttt{kodim05}), the SIREN kernel is isotropic within an annulus
(coefficient of variation $0.03$), the ReLU+PE kernel has axis-to-diagonal rate
ratios up to $12$--$26\times$, and the ReLU kernel is anisotropic with a steep radial
spectrum. In the NeRF ray basis, $0.93$--$0.98$ of the kernel's energy is
off-diagonal. The leads over \iga{} follow this ordering: SIREN and FINER ahead of
the other FINER variants and of the ReLU networks. The within-annulus anisotropy is
the structure that \fsd{}-J's anisotropic model captures (\cref{sec:supp-proof-unbiased}).

\subsection{Results under \iga{}'s step-indexed protocol}
\label{sec:supp-oldprotocol}

Under \iga{}'s protocol, \adam{} and \iga{} use \iga{}'s published settings,
every method takes $10$k full-batch steps with a $\times0.1$ learning-rate decay at
step $3000$, and a single 300-step bench converts steps to time. Settings
(\cref{tab:supp-hparams}) are shared across all 24 images, and \iga{} uses
$32\times32$ patches. Under this protocol our \adam{} and \iga{} runs reproduce
\iga{}'s published Kodak numbers: the mean maximum PSNR on
\texttt{kodim01}--\texttt{08} matches the reported value to within $0.2$\,dB for
every row except FINER \iga{} ($-0.34$\,dB, \cref{tab:supp-repro}).
\Cref{tab:supp-main} gives the 24-image results at seed 4096. Over seeds 4096, 1
and 2 (\cref{tab:supp-seeds}), \fsd{}'s AUC and PSNR@$T/2$ lead over \iga{} is
positive on every seed of every architecture. DIV2K (\cref{sec:supp-div2k}) and
the ablations (\cref{sec:supp-ablations}) use this protocol's settings and
schedule.

\begin{table}[h]
\centering\small
\setlength{\tabcolsep}{4pt}
\begin{tabular}{@{}lccccc@{}}
\toprule
 & \adam{} & \multicolumn{2}{c}{\iga{}} & \multicolumn{2}{c}{\fsd{}} \\
\cmidrule(lr){2-2}\cmidrule(lr){3-4}\cmidrule(l){5-6}
Arch & lr & lr & $m$ & lr & $k_{\mathrm{ref}}$ \\
\midrule
ReLU+PE     & $10^{-3}$ & $5\!\times\!10^{-3}$ & 20 & $2.5\!\times\!10^{-3}$ & 16 \\
ReLU        & $10^{-3}$ & $5\!\times\!10^{-3}$ & 25 & $10^{-3}$ & 8 \\
SIREN       & $10^{-3}$ & $10^{-3}$ & 20 & $10^{-3}$ & 32 \\
FINER       & $10^{-3}$ & $10^{-3}$ & 20 & $10^{-3}$ & 32 \\
Gauss-FINER & $10^{-3}$ & $10^{-3}$ & 20 & $10^{-3}$ & 16 \\
WIRE-FINER  & $10^{-3}$ & $10^{-3}$ & 20 & $10^{-3}$ & 16 \\
\bottomrule
\end{tabular}
\caption{\textbf{Kodak hyperparameters, step-indexed protocol.} Settings are shared across
all images for each architecture. $m$ is \iga{}'s cutoff index, and
$k_{\mathrm{ref}}$ is \fsd{}'s reference frequency.}
\label{tab:supp-hparams}
\end{table}

\begin{table*}[t]
\centering\footnotesize
\setlength{\tabcolsep}{2.6pt}
\resizebox{\linewidth}{!}{%
\begin{tabular}{@{}l c c c c c c c c@{}}
\toprule
Arch ($n$) & Final A/I/F & Max A/I/F & PSNR@$T$ A/I/F & PSNR@$T/2$ A/I/F & PSNR@$T/4$ A/I/F & AUC$[0,T]$ A/I/F & $\Delta$(F$-$I) (F wins/$n$): final; max; @$T$; AUC & ms/step A/I/F \\
\midrule
relu+pe (24) & 29.17/\textbf{32.96}/32.52 & 29.18/\textbf{33.03}/32.55 & 29.16/32.23/\textbf{32.25} & 27.92/30.67/\textbf{31.35} & 27.24/29.41/\textbf{29.86} & 27.47/30.30/\textbf{30.58} & $-0.44$(3); $-0.48$(3); $+0.03$(9); $+0.28$(21) & \textbf{28.8}/54.1/35.3 \\
relu$^\dagger$ (24) & 22.30/22.26/\textbf{23.43} & 22.30/\textbf{23.53}/23.44 & 22.29/22.94/\textbf{23.22} & 21.68/21.98/\textbf{22.68} & 21.32/21.33/\textbf{22.19} & 21.42/21.61/\textbf{22.22} & $+1.17$(22); $-0.09$(10); $+0.28$(18); $+0.60$(22) & \textbf{26.6}/52.2/32.9 \\
sin (24)     & 32.91/33.21/\textbf{34.09} & 32.97/33.41/\textbf{34.22} & 32.95/32.91/\textbf{34.07} & 32.08/30.88/\textbf{33.37} & 30.41/30.09/\textbf{30.66} & 31.37/30.94/\textbf{31.99} & $+0.89$(21); $+0.81$(24); $+1.16$(24); $+1.05$(24) & \textbf{37.8}/65.2/46.1 \\
finer$^\ddagger$ (24) & \textbf{35.22}/34.95/35.12 & 35.27/35.69/\textbf{35.72} & 35.25/35.39/\textbf{35.63} & 34.61/34.62/\textbf{35.24} & 33.02/33.03/\textbf{33.25} & 33.81/33.70/\textbf{34.07} & $+0.17$(6); $+0.03$(6); $+0.24$(11); $+0.37$(19) & \textbf{52.5}/85.5/63.3 \\
gauss\_finer (24) & 34.20/\textbf{34.86}/\textbf{34.86} & 34.24/34.91/\textbf{34.95} & 34.23/34.51/\textbf{34.82} & 33.28/33.53/\textbf{33.95} & 31.24/31.39/\textbf{31.85} & 32.41/32.48/\textbf{33.05} & $+0.00$(20); $+0.05$(23); $+0.31$(23); $+0.57$(23) & \textbf{92.5}/141.4/110.2 \\
wire\_finer (24) & 30.92/32.07/\textbf{32.20} & 30.93/32.09/\textbf{32.21} & 30.92/31.82/\textbf{32.12} & 29.78/31.42/\textbf{31.68} & 28.97/30.48/\textbf{31.01} & 29.27/30.68/\textbf{30.96} & $+0.13$(22); $+0.13$(21); $+0.30$(24); $+0.28$(24) & \textbf{107.3}/161.0/127.2 \\
\bottomrule
\end{tabular}}
\caption{\textbf{Kodak fitting efficiency and endpoints.}
Mean PSNR (dB) over 24 images, seed 4096.
A/I/F denotes \adam{}/\iga{}/\fsd{}. Parentheses count \fsd{} wins over \iga{}.
$T$ is \adam{}'s training time. Final and maximum PSNR describe the
full schedule, while budgeted PSNR and AUC measure fitting efficiency.
Late-training drops: $\dagger$ on ReLU, \iga{}'s maximum exceeds its final PSNR by
1.27\,dB on average, and $\ddagger$ on FINER, the gaps are 0.74\,dB for \iga{} and 0.60\,dB for \fsd{}.}  %
\label{tab:supp-main}
\end{table*}

\begin{table}[h]
\centering\small
\setlength{\tabcolsep}{3pt}
\begin{tabular}{@{}llccc@{}}
\toprule
Arch & Arm (our lr, $m$) & reported & ours & $\Delta$ \\
\midrule
ReLU        & \adam{} ($10^{-3}$)                    & 21.78 & 21.83 & $+0.05$ \\
ReLU        & \iga{} ($5\!\times\!10^{-3}$, 25)      & 22.99 & 22.98 & $-0.02$ \\
ReLU+PE     & \adam{} ($10^{-3}$)                    & 28.64 & 28.64 & $-0.01$ \\
ReLU+PE     & \iga{} ($5\!\times\!10^{-3}$, 20)      & 32.46 & 32.44 & $-0.02$ \\
SIREN       & \adam{} ($10^{-3}$)                    & 32.65 & 32.72 & $+0.07$ \\
SIREN       & \iga{} ($10^{-3}$, 20)                 & 33.48 & 33.43 & $-0.05$ \\
FINER       & \adam{} ($10^{-3}$)                    & 35.12 & 35.32 & $+0.20$ \\
FINER       & \iga{} ($10^{-3}$, 20)                 & 35.55 & 35.21 & $-0.34$ \\
Gauss-FINER & \adam{} ($10^{-3}$)                    & 33.79 & 33.60 & $-0.19$ \\
Gauss-FINER & \iga{} ($10^{-3}$, 20)                 & 34.45 & 34.44 & $-0.01$ \\
WIRE-FINER  & \adam{} ($10^{-3}$)                    & 30.37 & 30.37 & $0.00$ \\
WIRE-FINER  & \iga{} ($10^{-3}$, 20)                 & 31.49 & 31.51 & $+0.02$ \\
\bottomrule
\end{tabular}
\caption{\textbf{Reproduction of the published baselines.}
Mean maximum PSNR (dB) on the first eight Kodak images.
Reported values are from \citet{shi2025iga}, and ours use the same
architectures and settings.}
\label{tab:supp-repro}
\end{table}

\begin{table}[h]
\centering\small
\setlength{\tabcolsep}{3pt}
\resizebox{\linewidth}{!}{%
\begin{tabular}{@{}llccccc@{}}
\toprule
Arch & metric & seed 4096 & seed 1 & seed 2 & mean $\pm$ sd & wins \\
\midrule
ReLU+PE & AUC & $+0.28$ & $+0.23$ & $+0.39$ & $+0.30\pm0.08$ & 64/72 \\
 & @$T/2$ & $+0.68$ & $+0.53$ & $+0.80$ & $+0.67\pm0.13$ & 70/72 \\
 & final & $-0.44$ & $-0.59$ & $-0.33$ & $-0.46\pm0.13$ & 11/72 \\
ReLU & AUC & $+0.60$ & $+0.62$ & $+0.74$ & $+0.65\pm0.08$ & 70/72 \\
 & @$T/2$ & $+0.70$ & $+0.78$ & $+0.85$ & $+0.78\pm0.07$ & 70/72 \\
 & final & $+1.17$ & $+0.95$ & $+0.81$ & $+0.98\pm0.18$ & 68/72 \\
SIREN & AUC & $+1.05$ & $+1.11$ & $+0.99$ & $+1.05\pm0.06$ & 72/72 \\
 & @$T/2$ & $+2.49$ & $+2.51$ & $+2.38$ & $+2.46\pm0.07$ & 72/72 \\
 & final & $+0.89$ & $+1.05$ & $+0.91$ & $+0.95\pm0.09$ & 64/72 \\
FINER & AUC & $+0.37$ & $+0.36$ & $+0.46$ & $+0.39\pm0.06$ & 64/72 \\
 & @$T/2$ & $+0.62$ & $+0.62$ & $+0.70$ & $+0.65\pm0.05$ & 68/72 \\
 & final & $+0.17$ & $+0.21$ & $+0.76$ & $+0.38\pm0.33$ & 19/72 \\
Gauss-FINER & AUC & $+0.57$ & $+0.65$ & $+0.51$ & $+0.57\pm0.07$ & 68/72 \\
 & @$T/2$ & $+0.43$ & $+0.52$ & $+0.36$ & $+0.43\pm0.08$ & 68/72 \\
 & final & $+0.00$ & $-0.13$ & $-0.31$ & $-0.15\pm0.16$ & 59/72 \\
WIRE-FINER & AUC & $+0.28$ & $+0.24$ & $+0.28$ & $+0.27\pm0.03$ & 71/72 \\
 & @$T/2$ & $+0.25$ & $+0.20$ & $+0.23$ & $+0.23\pm0.02$ & 72/72 \\
 & final & $+0.13$ & $+0.08$ & $+0.12$ & $+0.11\pm0.03$ & 60/72 \\
\bottomrule
\end{tabular}}
\caption{\textbf{Consistency across random seeds.}
Paired \fsd{}$-$\iga{} differences (dB), averaged over Kodak-24.
The aggregate is mean$\pm$sd across three seeds, and
wins count the 72 image--seed pairs.}  %
\label{tab:supp-seeds}
\end{table}

\subsection{Paired statistics, last iterate and per-iteration efficiency}
\label{sec:supp-stats}

\Cref{tab:supp-stats} gives paired statistics for Table~1
($95\%$ bootstrap intervals over the eight test images, resampling each
image with its three seeds, $10^4$ resamples, with wins out of 24
image--seed runs). Every interval excludes zero, and the weakest margin is
FINER against \iga{}.

\begin{table}[h]
\centering\scriptsize
\setlength{\tabcolsep}{2pt}
\resizebox{\linewidth}{!}{%
\begin{tabular}{@{}lcccc@{}}
\toprule
 & \multicolumn{2}{c}{\fsd{}-J $-$ \adam{}} & \multicolumn{2}{c}{\fsd{}-J $-$ \iga{}} \\
\cmidrule(lr){2-3}\cmidrule(l){4-5}
Arch & PSNR@$T$ & AUC & PSNR@$T$ & AUC \\
\midrule
ReLU+PE & $+3.50$ [2.93, 4.05] 24 & $+3.65$ [3.12, 4.17] 24 & $+0.55$ [0.40, 0.70] 21 & $+0.68$ [0.53, 0.83] 23 \\
ReLU & $+0.80$ [0.56, 1.07] 24 & $+0.85$ [0.63, 1.06] 24 & $+0.57$ [0.45, 0.69] 24 & $+0.37$ [0.29, 0.46] 24 \\
SIREN & $+1.46$ [0.98, 1.96] 24 & $+1.14$ [0.78, 1.52] 24 & $+1.31$ [1.01, 1.61] 24 & $+1.06$ [0.84, 1.29] 24 \\
FINER & $+0.98$ [0.69, 1.29] 23 & $+0.97$ [0.73, 1.21] 23 & $+0.39$ [0.10, 0.65] 22 & $+0.49$ [0.31, 0.65] 23 \\
Gauss-FINER & $+1.02$ [0.67, 1.39] 24 & $+1.15$ [0.81, 1.46] 24 & $+0.52$ [0.44, 0.60] 24 & $+0.63$ [0.53, 0.72] 24 \\
WIRE-FINER & $+0.95$ [0.70, 1.19] 24 & $+1.42$ [1.13, 1.67] 24 & $+0.32$ [0.24, 0.40] 24 & $+0.36$ [0.26, 0.45] 24 \\
\bottomrule
\end{tabular}}
\caption{\textbf{Paired statistics for Table~1.} Mean difference (dB),
$95\%$ bootstrap interval, and wins out of 24.}
\label{tab:supp-stats}
\end{table}

\paragraph{Where the speedup over \iga{} comes from.} The time-to-target
ratio factors into a step ratio (\iga{}'s steps to target over \fsd{}-J's)
and a per-step cost ratio. On ReLU+PE the step ratio is $0.93$ and the
cost ratio $1.74$: \iga{} needs slightly fewer steps, and \fsd{}-J's
speedup comes from its lower cost. On ReLU, SIREN, FINER, Gauss-FINER and
WIRE-FINER the step ratios are $1.39$, $1.82$, $1.22$, $1.11$ and $1.13$, so
\fsd{}-J also needs fewer steps. At \iga{}'s final step count, \fsd{}-J (still
mid-schedule) trails \iga{} on ReLU+PE by $0.22$\,dB ($6/24$ wins) and
leads on the other architectures by $0.08$--$0.98$\,dB (on ReLU and FINER
the interval includes zero: $+0.08$ $[-0.01,0.16]$, $17/24$ wins, and
$+0.21$ $[-0.08,0.44]$).
Counting FLOPs with PyTorch's counter, \fsd{}-J costs $1.05\times$
\adam{} per step (one JVP costs about one forward--backward pass),
and the FLOP-normalized time-to-target ratio over \iga{} is $1.33\times$ on
ReLU+PE and $2.61\times$ on SIREN.

\paragraph{Last iterate and sustained attainment.} \fsd{}-J's
best-so-far PSNR@$T$ exceeds its last iterate by $0.01$--$0.10$\,dB on
average (at most $0.36$\,dB in a run), and its last iterate leads every
other arm's on all six architectures. \iga{} on ReLU oscillates after its
single decay: its best-so-far exceeds its last iterate by $0.31$\,dB on
average ($0.93$ at most), and its last iterate ($23.06$\,dB) ends below
\adam{}'s. If the target must be held for the
rest of the run on the 50-step evaluation curve, \fsd{}-J's median time
is $29$, $30$, $31$, $30$, $41$ and $30\%$ of $T$ (ReLU+PE, ReLU, SIREN,
FINER, Gauss-FINER, WIRE-FINER), against \iga{}'s $30\%$, never, never,
$56$, $70$ and $45\%$. Each probe refresh produces a brief transient
5--13 steps later (median dip $0.05$--$0.3$\,dB, deepest $2.6$\,dB on
SIREN and $4.4$\,dB on ReLU), affecting $0.07$--$0.9\%$ of steps. These
fall between the 50-step evaluation points. On per-step logs, the
sustained medians rise to $65$--$96\%$ of $T$ on ReLU, SIREN, FINER and
Gauss-FINER. Video shows the same pattern: ReLU+PE dips of up to
$3.2$\,dB after refreshes, while SIREN is unaffected.

\paragraph{Main-paper teaser.}
The teaser uses \texttt{kodim23} with ReLU+PE and the frozen test configurations
of Table~1 (tuned \adam{}, \iga{} as published, \fsd{}-J). It shows the last
50-step snapshot within 30\,s: 1100 steps for \adam{} (29.9\,s, 28.42\,dB),
550 for \iga{} (28.6\,s, 32.21\,dB), and 1000 for \fsd{}-J (29.8\,s, 33.37\,dB).

\subsection{Perceptual metrics and error by frequency}
\label{sec:supp-perceptual}

\paragraph{Protocol.} Each matched-time run ends at $T$, and its saved
checkpoint holds the weights of its last step. We reconstruct every
Table~1 run from that checkpoint (8-bit output, as in \iga{}'s code) and
compute SSIM~\cite{wang2004ssim}, MS-SSIM~\cite{wang2003msssim}, and
LPIPS~\cite{zhang2018lpips} with the AlexNet backbone. No run was
retrained. The seed-4096 \adam{} runs of SIREN, FINER, and Gauss-FINER
come from \iga{}'s repository runs, whose metrics were computed with the
same code but whose reconstructions were not kept. The band analysis
below therefore uses seeds 1 and 2 on these three architectures. The
final-model PSNR is within $0.2$\,dB of the best-so-far PSNR@$T$ of
Table~1 on average for every method and architecture except \iga{} on
ReLU ($-0.31$\,dB).

\paragraph{Results.} \fsd{}-J has the best mean SSIM and LPIPS on all
six architectures (main paper, Table~1) and wins most paired runs
(\cref{tab:supp-perceptual}): against \iga{}, $21$--$24$ of $24$ in SSIM
and $19$--$24$ in LPIPS. In MS-SSIM it is best or tied on five
architectures. On FINER, \iga{} is higher by $0.0003$. \iga{} has a
worse LPIPS than \adam{} on SIREN. As an add-on to FR-INR, \fsd{}-J raises
SSIM from $0.895$ to $0.924$ (ReLU+PE) and from $0.942$ to $0.958$
(SIREN) and lowers LPIPS from $0.131$ to $0.080$ and from $0.041$
to $0.029$, while \iga{} worsens both metrics on both variants
(main paper, Table~2).

\begin{table}[h]
\centering\small
\setlength{\tabcolsep}{2.5pt}
\resizebox{\linewidth}{!}{%
\begin{tabular}{@{}l cccc cccc cccc@{}}
\toprule
 & \multicolumn{4}{c}{AUC$[0,T]$ (dB) $\uparrow$} & \multicolumn{4}{c}{MS-SSIM at $T$ $\uparrow$} & \multicolumn{4}{c}{\fsd{}-J wins (of 24)} \\
\cmidrule(lr){2-5}\cmidrule(lr){6-9}\cmidrule(l){10-13}
 & & & & & & & & & \multicolumn{2}{c}{vs.\ \adam{}} & \multicolumn{2}{c}{vs.\ \iga{}} \\
Arch & \adam{} & \iga{} & \fsd{} & \fsd{}-J & \adam{} & \iga{} & \fsd{} & \fsd{}-J & SSIM & LPIPS & SSIM & LPIPS \\
\midrule
ReLU+PE & 28.18 & 31.15 & 31.43 & \textbf{\boldmath 31.83} & 0.9514 & 0.9733 & 0.9755 & \textbf{\boldmath 0.9766} & 24/24 & 24/24 & 23/24 & 23/24 \\
ReLU & 22.10 & 22.58 & 22.43 & \textbf{\boldmath 22.95} & 0.7217 & 0.7472 & 0.7566 & \textbf{\boldmath 0.7752} & 23/24 & 24/24 & 24/24 & 24/24 \\
SIREN & 32.34 & 32.42 & 33.09 & \textbf{\boldmath 33.48} & 0.9842 & 0.9837 & 0.9843 & \textbf{\boldmath 0.9867} & 24/24 & 22/24 & 24/24 & 24/24 \\
FINER & 34.89 & 35.37 & 35.37 & \textbf{\boldmath 35.86} & 0.9897 & \textbf{\boldmath 0.9912} & 0.9900 & 0.9909 & 23/24 & 22/24 & 21/24 & 19/24 \\
Gauss-FINER & 33.16 & 33.68 & 34.20 & \textbf{\boldmath 34.31} & 0.9839 & 0.9858 & \textbf{\boldmath 0.9869} & \textbf{\boldmath 0.9869} & 24/24 & 24/24 & 23/24 & 24/24 \\
WIRE-FINER & 30.61 & 31.67 & 31.94 & \textbf{\boldmath 32.02} & 0.9725 & 0.9763 & 0.9772 & \textbf{\boldmath 0.9773} & 24/24 & 22/24 & 24/24 & 23/24 \\
\bottomrule
\end{tabular}}
\caption{\textbf{Kodak at matched time: AUC, MS-SSIM, and paired wins.}
Same runs as the main paper's Table~1 (8 test images $\times$ 3 seeds).
AUC integrates the best-so-far PSNR over $[0,T]$. MS-SSIM is computed on
the model at the end of each run. Wins: runs in which \fsd{}-J has the
higher SSIM or the lower LPIPS than the same image and seed of the other
method.}
\label{tab:supp-perceptual}
\end{table}

\begin{figure*}[t]
\centering
\includegraphics[width=\linewidth]{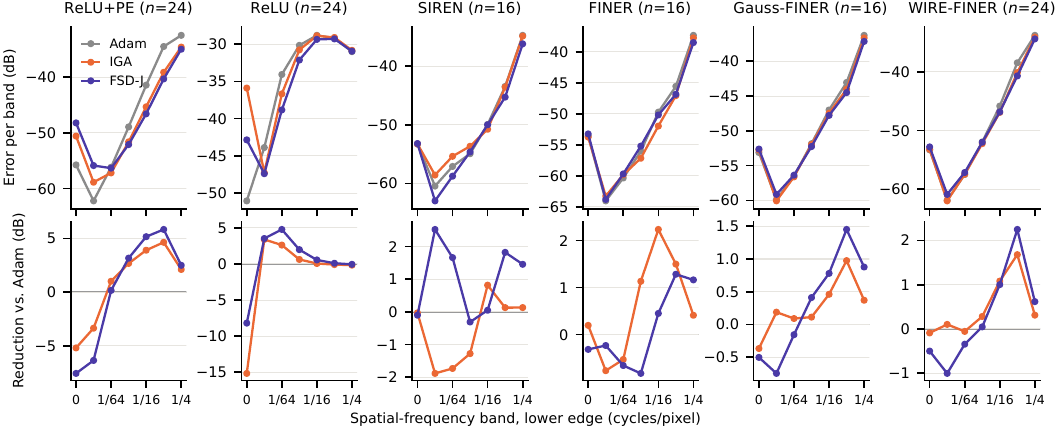}
\caption{\textbf{Reconstruction error by spatial frequency at matched time.}
Top: error energy per octave band (dB, lower is better), mean over runs.
Bottom: reduction relative to \adam{} on the same image and seed (dB,
higher is better). Kodak, 8 test images with 3 seeds ($n=24$), or seeds 1 and 2
($n=16$) where the seed-4096 \adam{} reconstructions were not kept.}
\label{fig:supp-banderror}
\end{figure*}

\paragraph{Error by frequency.} \Cref{fig:supp-banderror} splits the
reconstruction error of each run into octave bands of spatial frequency
(by Parseval, the bands sum to the MSE). Most of \adam{}'s remaining error
lies above $1/16$ cycles per pixel ($95$--$98\%$ on every architecture
except ReLU, $70\%$). \fsd{}-J lowers the error there most: in the
$1/8$--$1/4$ band by $5.8$\,dB on ReLU+PE and $1.3$--$2.3$\,dB on SIREN
and the FINER variants. The lowest band, which holds $0.3$--$3\%$ of
\adam{}'s error, ends with more error than under \adam{}, as expected from
damping the fast directions: training effort moves from frequencies that
are already fit to those that are not, and the loss there is negligible
in the MSE. On ReLU, whose error is spread over lower bands, both
preconditioners gain most between $1/128$ and $1/32$ cycles per pixel.

\section{Per-step cost, memory, FLOPs and hardware}
\label{sec:supp-cost}

\paragraph{Runtime and memory.}
The measurements in \cref{tab:supp-cost,tab:t2-cost} include all
preconditioning work. On Kodak, the pinned-core bench of
\cref{sec:supp-protocol-new} gives \fsd{} 1.19--1.23$\times$ \adam{}
per step, \fsd{}-J 1.07--1.10$\times$ and \iga{} 1.49--1.99$\times$
(\cref{tab:t2-cost}). A second pinned bench agrees to within 0.7\%, and a
full run on the idle GPU to within 1.3\%. The step-indexed protocol's 300-step benchmark on
\texttt{kodim01} (setup and three probe refreshes included, one run per
architecture and method, $k_{\mathrm{ref}}=16$ and \iga{} cutoff $m=20$
throughout) gave 1.19--1.24$\times$ and 1.50--1.96$\times$. This is the
clock of \cref{sec:supp-oldprotocol} and of the ablations.
We do not time runs from logged elapsed times, which include GPU contention
and job pauses. With 17 probes every 100 steps, probing costs 0.17 backward
passes per step on average (\cref{tab:complexity}).

\fsd{} runs its probes before the training forward pass, so the probe
graph never coexists with the training graph. Its peak allocation is then
1.00--1.02$\times$ \adam{} on every architecture, and \fsd{}-J's is
1.01--1.41$\times$ \adam{} (0.57--1.15$\times$ \iga{}). The two JVP
probes add the most on the smaller ReLU networks (\cref{tab:mem}).
Refreshing the probes after the forward pass instead keeps the two graphs
alive together and raises the peaks to 1.6--2.0$\times$ \adam{}, with
bit-identical trajectories. At 6.3\,MP, \iga{} fits in 15\,GB.

\paragraph{Time axis of the cross-modality figure.}
Time is the number of training steps multiplied by the idle-GPU per-step
cost, including probing and preconditioning. The target is \adam{}'s final
quality on the same image, run, or scene. Kodak rows use the matched-time,
tuned protocol of Table~1 (\fsd{}-J against tuned \adam{} and \iga{}, median
over the 24 image--seed runs). DIV2K, DIV8K, and 3D rows use plain \fsd{}
under \iga{}'s published protocol on the idle-GPU clock (Secs.~D.5, I and K,
with seed 4096 for 3D). NeRF rows use the standard schedule of
\cref{sec:supp-nerf}, median over seeds 4096, 21, and 1024 (unreached if
reached on fewer than two seeds). \iga{} reaches the target on one Drums
seed and collapses on two Ficus seeds. Video uses medians across three seeds.
At $6.3$\,MP \iga{} was benchmarked for step cost only, so that row is
omitted, and quality at that size is reported for \adam{} and \fsd{}. \iga{} has
no video implementation. \Cref{sec:supp-flops} gives FLOP-normalized timing.
$T$ is \adam{}'s full scheduled training time, not its first-attainment
time, so $T/t_{\fsd{}}$ is the reduction relative to the scheduled budget.
Unreached cases count as unreached and receive no crossing time.

\begin{table}[h]
\centering\small
\setlength{\tabcolsep}{3pt}
\resizebox{\linewidth}{!}{%
\begin{tabular}{@{}lccc@{}}
\toprule
Setting (ReLU+PE unless noted) & pixels & \fsd{} & \iga{} \\
\midrule
Kodak, six architectures & 0.39\,M & \textbf{1.19--1.23} (\fsd{}-J \textbf{1.07--1.10}) & 1.49--1.99 \\
DIV8K $768{\times}512$ & 0.39\,M & \textbf{1.17} & 1.84 \\
DIV8K $1536{\times}1024$ (SIREN) & 1.6\,M & \textbf{1.17} (\textbf{1.28}) & 2.95 (2.96) \\
DIV8K $3072{\times}2048$ & 6.3\,M & \textbf{1.44} & 8.84 \\
DIV8K $6144{\times}4096$ & 25\,M & 1.57 & -- \\
Sphere $256{\times}512$ (SIREN) & 0.13\,M & \textbf{1.23} (\textbf{1.22}) & 2.96 (2.50) \\
NeRF, $32^2$ rays $\times$ 192 samples & -- & \textbf{1.05} & 2.27 \\
3D occupancy, $64^3$ cubes & 0.26\,M & \textbf{1.62} & 2.1--3.7 \\
\bottomrule
\end{tabular}}
\caption{\textbf{Per-step overhead across modalities and resolutions.}
Runtime relative to \adam{} on an idle L40S, including probing,
transforms, and kernel adjustment. A dash indicates an unmeasured setting.}
\label{tab:supp-cost}
\end{table}

\begin{table}[t]
\centering\small
\resizebox{\linewidth}{!}{%
\begin{tabular}{@{}lccc@{}}
\toprule
 & anchor/probe & spectral structure & apply \\
\midrule
\iga{} & $O(N)$ select, $n$ bwd. & $O(n^3)$ eigh (every step) & $O(N)$ broadcast \\
\fsd{} & $R$ bwd.\ / $T_{\mathrm{probe}}$ steps & closed-form $s(k)$ & $O(N\log N)$, 2 FFT \\
\bottomrule
\end{tabular}}
\caption{\textbf{Computational structure.}
\iga{} builds and decomposes a sampled kernel each step.
\fsd{} combines periodic band probes with fast transforms.
$n$ is the sampled-kernel size, $R$ the probe count, and
$T_{\mathrm{probe}}$ the refresh interval.}
\label{tab:complexity}
\end{table}

\begin{table}[t]
\centering\small
\setlength{\tabcolsep}{3pt}
\resizebox{\linewidth}{!}{%
\begin{tabular}{@{}lccccccc@{}}
\toprule
Arch & Adam & \fsd{} & \fsd{}-J & \iga{} & \fsd{}/A & \fsd{}-J/A & \iga{}/A \\
\midrule
relu+pe     & \textbf{27.2}  & 33.3  & 29.8  & 52.0  & $1.22\times$ & {\boldmath$1.10\times$} & $1.91\times$ \\
relu        & \textbf{25.3}  & 31.1  & 27.8  & 50.2  & $1.23\times$ & {\boldmath$1.10\times$} & $1.99\times$ \\
sin         & \textbf{36.5}  & 44.2  & 39.7  & 63.4  & $1.21\times$ & {\boldmath$1.09\times$} & $1.74\times$ \\
finer       & \textbf{51.3}  & 61.5  & 55.7  & 83.9  & $1.20\times$ & {\boldmath$1.09\times$} & $1.64\times$ \\
gauss\_finer& \textbf{91.4}  & 108.6 & 98.2  & 139.7 & $1.19\times$ & {\boldmath$1.07\times$} & $1.53\times$ \\
wire\_finer & \textbf{106.0} & 125.7 & 113.8 & 158.2 & $1.19\times$ & {\boldmath$1.07\times$} & $1.49\times$ \\
\bottomrule
\end{tabular}}
\caption{\textbf{Measured per-step runtime on Kodak.}
Milliseconds per step at $512\times768$ on an exclusive GPU with pinned cores
(median of three interleaved rounds, \cref{sec:supp-protocol-new}).
All preconditioning and probing costs are included. The step-indexed protocol's
single-bench values are in the last column of \cref{tab:supp-main}.}
\label{tab:t2-cost}
\end{table}

\begin{table}[t]
\centering\small
\resizebox{\linewidth}{!}{%
\begin{tabular}{@{}lcccccc@{}}
\toprule
Arch & Adam & \iga{} & \fsd{} & \fsd{}-J & \fsd{}/\iga{} & \fsd{}-J/\iga{} \\
\midrule
relu+pe      & \textbf{2085} & 2574 & 2123 & 2926 & $0.82\times$ & $1.14\times$ \\
relu         & \textbf{2044} & 2516 & 2081 & 2883 & $0.83\times$ & $1.15\times$ \\
sin          & \textbf{3252} & 5083 & 3289 & 3292 & $0.65\times$ & $0.65\times$ \\
finer        & \textbf{4461} & 6744 & 4497 & 4896 & $0.67\times$ & $0.73\times$ \\
gauss\_finer & \textbf{6072} & 9763 & 6108 & 6111 & $0.63\times$ & $0.63\times$ \\
wire\_finer  & \textbf{7446} & 13196 & 7483 & 7486 & $0.57\times$ & $0.57\times$ \\
\bottomrule
\end{tabular}}
\caption{\textbf{Peak GPU memory on Kodak.}
Memory in MB at $512\times768$ (\texttt{max\_memory\_allocated}, Table~1 settings, kodim01, 300 steps, probes
scheduled before the training forward pass). \fsd{} matches \adam{}'s peak, and \fsd{}-J's JVP probes add 1--41\%.}
\label{tab:mem}
\end{table}

\subsection{FLOP accounting and cross-hardware check}
\label{sec:supp-flops}

To make the cost claims independent of one GPU, we count per-step matmul FLOPs
(PyTorch's flop registry under a dispatch mode, checked against an analytic count
to $0.1\%$) and add FFTs and eigendecompositions analytically.
\fsd{}'s overhead is mainly the periodic probes, since FFTs and spherical
transforms contribute less than 0.5\% of the network FLOPs.
\iga{}'s runtime also reflects small-operation latency: its Kodak
step uses about 1350 kernel launches and 57 host synchronizations,
compared with 109 and 2 for \adam{}. Arithmetic and runtime therefore
measure different costs (\cref{tab:supp-flops}).

\begin{table}[h]
\centering\small
\setlength{\tabcolsep}{3pt}
\resizebox{\linewidth}{!}{%
\begin{tabular}{@{}llccc@{}}
\toprule
Setting & arm & GFLOP/step & FLOPs $\times$\adam{} & wall $\times$\adam{} (idle) \\
\midrule
Kodak ReLU+PE & \adam{} & \textbf{321.5} & \textbf{1.00} & \textbf{1.00} \\
              & \fsd{}  & 376.2 & 1.17 & 1.22 \\
              & \iga{}  & 484.1 & 1.51 & 1.91 \\
Kodak SIREN   & \adam{} & \textbf{311.9} & \textbf{1.00} & \textbf{1.00} \\
              & \fsd{}  & 364.9 & 1.17 & 1.21 \\
              & \iga{}  & 469.0 & 1.50 & 1.74 \\
Sphere ReLU+PE& \adam{} & \textbf{110.5} & \textbf{1.00} & \textbf{1.00} \\
              & \fsd{}  & 129.7 & 1.17 & 1.23 \\
              & \iga{} (our adaptation) & 187.8 & 1.70 & 2.96 \\
Sphere SIREN  & \adam{} & \textbf{104.1} & \textbf{1.00} & \textbf{1.00} \\
              & \fsd{}  & 122.2 & 1.17 & 1.22 \\
              & \iga{} (our adaptation) & 174.8 & 1.68 & 2.50 \\
\bottomrule
\end{tabular}}
\caption{\textbf{Arithmetic cost and measured runtime.}
Per-step FLOPs and idle-GPU runtime, normalized by \adam{}.
The difference reflects implementation and hardware costs beyond arithmetic.}
\label{tab:supp-flops}
\end{table}

\paragraph{FLOP-normalized time to quality.} \cref{tab:supp-flopnorm} recomputes
the time to reach \adam{}'s final quality with each method's per-step FLOP ratio in
place of its idle-GPU time ratio, using the same runs and targets (for Kodak, the
step-indexed runs of \cref{sec:supp-oldprotocol} on the single-bench clock).
\fsd{} stays ahead by smaller margins: on Kodak ReLU+PE the margin goes from
$1.31\times$ to $1.10\times$, on SIREN from $2.19\times$ to $1.99\times$, and on
the sphere from $3.2$--$3.4\times$ to $1.9$--$2.4\times$.

\begin{table}[h]
\centering\small
\setlength{\tabcolsep}{2.5pt}
\resizebox{\linewidth}{!}{%
\begin{tabular}{@{}lcccccc@{}}
\toprule
 & \multicolumn{3}{c}{estimated compute time (idle GPU)} & \multicolumn{3}{c}{FLOP-normalized} \\
\cmidrule(lr){2-4}\cmidrule(l){5-7}
Setting & \fsd{} & \iga{} & \iga{}/\fsd{} & \fsd{} & \iga{} & \iga{}/\fsd{} \\
\midrule
Kodak ReLU+PE & \textbf{0.165} & 0.216 & $1.31\times$ & \textbf{0.158} & 0.173 & $1.10\times$ \\
Kodak SIREN   & \textbf{0.442} & 0.970$^\ast$ & $2.19\times$ & \textbf{0.424} & 0.846$^\ast$ & $1.99\times$ \\
\midrule
Sphere ReLU+PE & \textbf{0.154} & 0.495 & $3.22\times$ & \textbf{0.147} & 0.285 & $1.94\times$ \\
Sphere SIREN   & \textbf{0.499} & 1.685 & $3.38\times$ & \textbf{0.478} & 1.134 & $2.37\times$ \\
\bottomrule
\end{tabular}}
\caption{\textbf{Time to target under two cost measures.}
Median cost to reach \adam{}'s final quality, normalized by its full run.
Kodak uses 24 images, and panoramas use 18 image--seed pairs.
$\ast$Target unreached on 5/24 images.}  %
\label{tab:supp-flopnorm}
\end{table}

\paragraph{Sphere \iga{} with a GPU eigendecomposition.} Our sphere adaptation of
\iga{} runs its $512\times512$ eigendecomposition on the CPU. With the same
decomposition on the GPU (\texttt{torch.linalg.eigh}, identical preconditioner to
within $2\times10^{-4}$ relative error), an interleaved 300-step bench (three rounds, both
variants in the same contention on a shared GPU) gives \iga{}-GPU/\iga{}-CPU per-step
time $1.61$ (ReLU+PE) and $1.57$ (SIREN): the CPU variant used in the paper is
faster, so the sphere timings stand. In the same contended bench, \iga{}-CPU costs
$2.21\times$/$1.82\times$ \adam{} and \fsd{} $1.21\times$/$1.18\times$. With these costs
for all arms, \fsd{} reaches \adam{}'s final quality $2.5\times$ ($2.46$/$2.55$) sooner
than \iga{}, against $3.2$--$3.4\times$ with idle-GPU costs.

\paragraph{Cross-hardware.} The same Kodak bench (kodim01, 300 steps, 3
interleaved rounds) on an idle NVIDIA RTX 2080 Ti gives \fsd{}/\iga{} at
$1.25\times$/$1.81\times$ \adam{} (ReLU+PE) and $1.21\times$/$1.69\times$ (SIREN),
against $1.23\times$/$1.88\times$ and $1.22\times$/$1.72\times$ on the L40S: the
ratios (previous single bench) agree to within $4\%$.

\paragraph{Idle-GPU protocol.} For every modality, all our jobs on the GPU were
suspended, then each arm ran in its own process, interleaved over three rounds
(30 warm-up and 100 timed steps each, probes at their real rate), and the cost is the
median over rounds of the mean step time. The Kodak bench reproduces a separate
idle measurement to within $0.3\%$. The Kodak costs of the matched-time protocol come
from the separate pinned-core bench of \cref{sec:supp-protocol-new}.

\paragraph{\iga{} implementation.} With a cutoff
index $m$ (\cref{tab:supp-selected,tab:supp-hparams}), the per-representative
transform, as implemented in \iga{}'s official code, is
\begin{equation}
  \label{eq:iga-op}
  \tilde\bS_{\iga} = I - \sum_{i=1}^{m}\Bigl(1-\tfrac{\tilde\lambda_{m+1}}{\tilde\lambda_i}\Bigr)\tilde v_i\tilde v_i^\top ,
\end{equation}
i.e.\ the main paper's Eq.~(2) with $\lambda_{\mathrm{ref}}=\tilde\lambda_{m+1}$:
the top $m$ directions are damped to the rate of the $(m{+}1)$-th
(\texttt{replace\_start}$=0$, \texttt{replace\_end}$=$\texttt{xuhao}$=m$ in the
code's 0-based indexing, cf.\ Eq.~5 of~\citet{shi2025iga}). The correction computed at each
representative is then \emph{broadcast}, added identically to every sample in
its patch, so $\bS_{\iga}$ spreads one representative point's correction across
the whole patch.

\section{Ablations}
\label{sec:supp-ablations}

The ablations use \iga{}'s step-indexed protocol (\cref{sec:supp-oldprotocol}).
Periodic rate measurements improve time-integrated quality, refresh intervals
can be long, and the best reference frequency depends on the architecture. No
alternative basis or damping rule improves consistently on the DFT with clipped
inverse-rate damping.

\paragraph{Network depth.}
Adding two hidden layers preserves the AUC advantage over \iga{}
(\cref{tab:supp-depth}). The deeper networks have five hidden layers
of 256 units and fit \texttt{kodim01}--\texttt{04}, seed 4096.
ReLU+PE retains its benchmark learning rates. All deeper SIREN arms
use $5\times10^{-4}$: at $10^{-3}$ every method had large transient
drops and \fsd{}'s final PSNR collapsed on two of the four images.

\begin{table}[h]
\centering\scriptsize
\setlength{\tabcolsep}{2.5pt}
\resizebox{\linewidth}{!}{%
\begin{tabular}{@{}lccc@{}}
\toprule
 & PSNR@$T/2$ & AUC$[0,T]$ & final \\
 & A / I / F & A / I / F & A / I / F \\
\midrule
ReLU+PE & 32.05 / 35.03 / \textbf{37.23} & 31.43 / 34.62 / \textbf{35.84} & 33.60 / 38.25 / \textbf{38.90} \\
SIREN & 38.30 / 36.91 / \textbf{41.78} & 37.05 / 38.18 / \textbf{39.31} & 40.51 / \textbf{43.27} / 43.10 \\
\midrule
\fsd{}$-$\iga{} ReLU+PE & $+2.20$ (4/4) & $+1.21$ (4/4) & $+0.65$ (3/4) \\
\fsd{}$-$\iga{} SIREN & $+4.87$ (4/4) & $+1.13$ (4/4) & $-0.17$ (3/4) \\
\bottomrule
\end{tabular}}
\caption{\textbf{Transfer to deeper networks.}
Five hidden layers instead of three, averaged over four Kodak images.
A/I/F denotes \adam{}/\iga{}/\fsd{}. Parentheses count \fsd{} wins over \iga{}.}  %
\label{tab:supp-depth}
\end{table}

\begin{table}[t]
\centering\small
\begin{tabular}{@{}lcc@{}}
\toprule
$T_{\mathrm{probe}}$ & \texttt{kodim01} & \texttt{kodim02} \\
\midrule
1    & 28.71 & 34.63 \\
10   & 28.81 & 34.63 \\
100 (default) & 28.75 & 34.62 \\
1000 & 28.72 & 34.55 \\
\bottomrule
\end{tabular}
\caption{\textbf{Sensitivity to refresh frequency.}
Maximum PSNR varies by at most 0.1\,dB across refresh intervals
of 1--1000 steps on two ReLU+PE fits.}
\label{tab:cadence}
\end{table}

\paragraph{Refresh frequency.}
Periodic measurements track the evolving kernel without probing at every
step. On two ReLU+PE images, refresh intervals from 1 to 1000 steps change
maximum PSNR by at most 0.1\,dB (\cref{tab:cadence}, $k_{\mathrm{ref}}=16$,
learning rate $2.5\times10^{-3}$, seed 4096). The default is 100 steps.

Freezing the initial rate profile for all 10k steps lowers AUC on all six
architectures (\cref{tab:supp-probeonce}, \texttt{kodim01}--\texttt{04} and
\texttt{kodim07}--\texttt{kodim10}, seed 4096). Probing at initialization
alone costs $12.66$\,dB AUC on SIREN and $3.50$\,dB on FINER, which never
recover from their initial low-frequency damping. The variant stays within 0.1\,dB AUC
of periodic probing on none of the six architectures, whereas the pre-specified
adoption criterion required five. It is charged the same per-step cost as periodic
probing.

\begin{table}[h]
\centering\scriptsize
\setlength{\tabcolsep}{2.5pt}
\resizebox{\linewidth}{!}{%
\begin{tabular}{@{}lcccc@{}}
\toprule
 & AUC$[0,T]$ & \multicolumn{3}{c}{once $-$ \fsd{} (wins of 8)} \\
\cmidrule(l){3-5}
 & \fsd{} / once & AUC$[0,T]$ & PSNR@$T/2$ & final \\
\midrule
ReLU+PE & 31.57 / 31.31 & $-0.26$ (0/8) & $-0.26$ (0/8) & $-0.24$ (1/8) \\
ReLU & 22.74 / 22.57 & $-0.17$ (2/8) & $+0.03$ (5/8) & $-0.15$ (2/8) \\
SIREN & 33.00 / 20.34 & $-12.66$ (0/8) & $-13.50$ (0/8) & $-12.72$ (0/8) \\
FINER & 35.24 / 31.74 & $-3.50$ (0/8) & $-2.68$ (0/8) & $-2.56$ (0/8) \\
Gauss-FINER & 34.12 / 34.00 & $-0.12$ (0/8) & $-0.09$ (0/8) & $-0.03$ (4/8) \\
WIRE-FINER & 31.99 / 31.00 & $-0.99$ (0/8) & $-0.64$ (0/8) & $-0.66$ (0/8) \\
\bottomrule
\end{tabular}}
\caption{\textbf{Initial rates versus periodic measurements.}
Mean results over eight Kodak images. Differences compare
initialization-only probing with a refresh every 100 steps.
Parentheses count wins for initialization-only probing.}  %
\label{tab:supp-probeonce}
\end{table}

\paragraph{Basis at the image border (DCT).} The DFT treats the image as periodic.
Replacing it by an orthonormal DCT-II basis (even reflection, no wrap-around, same
shells, probes, $k_{\mathrm{ref}}$ and learning rate) does not reduce the \eNTK{}'s
off-diagonal energy (exact kernels at initialization and after training, downsampled
grids: DCT/DFT $=0.98$--$1.11$), and the NeRF-style encoding is itself periodic on the
domain. Wrap-around leaks into SIREN's weak high-frequency band rates at
initialization and vanishes after the first probe interval. In training
(\cref{tab:supp-basis}) the DCT matches the DFT within $0.1$\,dB AUC.

\paragraph{Probing with Adam's parameter scaling.}
\fsd{} supplies the gradient
$q_t=\bJ_t^\top W\bS_t\be_t/N$ to \adam{}. With bias-corrected
first moment $\hat m_t$ and second moment $\hat v_t$, its linearized
update is $\Delta f_t\approx-\eta\bJ_tD_t\hat m_t$, where
$D_t=\diag(1/(\sqrt{\hat v_t}+\epsilon))$.
Holding $D_t$ fixed and replacing the first moment by the current
gradient gives the proxy kernel $\bK_{D,t}=\bJ_tD_t\bJ_t^\top$.
The proxy captures parameter scaling and omits momentum.

We test probes of this proxy,
$\hat\lambda_D(r)=\norm{D^{1/2}\bJ^\top Wu_r}^2$,
using the plain kernel for the first measurement. Relative to standard
\fsd{}, non-DC damping weights change by factors of 0.87--1.2.
AUC is unchanged on ReLU+PE and improves by 0.22\,dB on SIREN, with
wins on all eight images (\cref{tab:supp-basis}). The main results use
the plain-kernel probes.

\begin{table}[h]
\centering\scriptsize
\setlength{\tabcolsep}{3pt}
\resizebox{\linewidth}{!}{%
\begin{tabular}{@{}llccc@{}}
\toprule
 & & \multicolumn{3}{c}{variant $-$ \fsd{}: mean $\pm$ sd (wins of 8)} \\
\cmidrule(l){3-5}
Variant & Arch. & AUC$[0,T]$ & PSNR@$T/2$ & final \\
\midrule
DCT basis & ReLU+PE & $-0.05{\pm}0.15$ (3) & $-0.01{\pm}0.18$ (3) & $-0.06{\pm}0.15$ (2) \\
          & SIREN   & $+0.08{\pm}0.12$ (6) & $+0.11{\pm}0.11$ (6) & $+0.09{\pm}0.17$ (6) \\
Probes on $\bK_D$ & ReLU+PE & $-0.01{\pm}0.06$ (2) & $+0.01{\pm}0.09$ (4) & $-0.05{\pm}0.08$ (1) \\
          & SIREN   & $+0.22{\pm}0.13$ (8) & $+0.22{\pm}0.15$ (8) & $+0.17{\pm}0.15$ (7) \\
\bottomrule
\end{tabular}}
\caption{\textbf{Alternative bases and rate probes.}
Paired changes relative to standard \fsd{} on eight Kodak images,
seed 4096. Both variants retain the AUC advantage over \iga{}.}
\label{tab:supp-basis}
\end{table}

\begin{figure*}[t]
\centering
\includegraphics[width=0.9\linewidth]{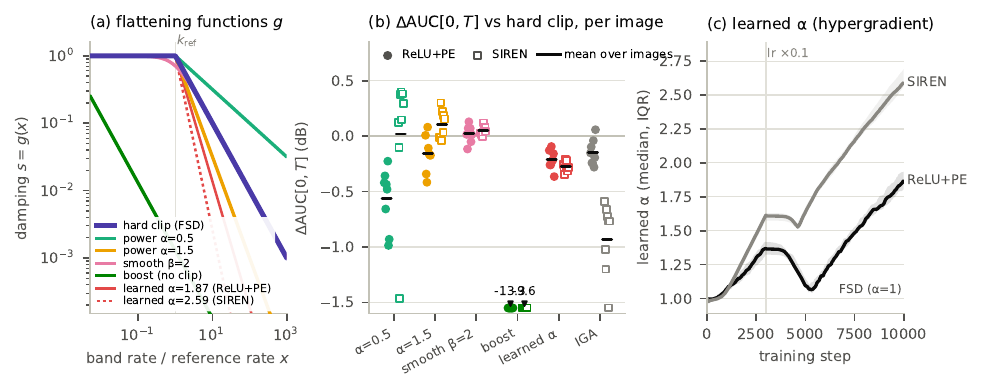}
\caption{\textbf{Effect of the damping rule.}
(a) Filters as a function of normalized band rate.
(b) Per-image AUC changes relative to clipping.
(c) The learned exponent favors stronger damping during training.}
\label{fig:supp-flatten}
\end{figure*}

\paragraph{Alternative damping rules.}
No alternative improves consistently on clipped inverse-rate damping
(\cref{tab:supp-flatten,fig:supp-flatten}).
Using $x=\hat\lambda(|k|)/\lambda_{\mathrm{ref}}$, we compare
$g(x)=\min(1,1/x)$ with power laws $\min(1,x^{-\alpha})$ for
$\alpha\in\{0.5,1.5\}$, a smooth clip $(1+x^2)^{-1/2}$,
and an unclipped inverse rate normalized to $\max s=1$.
We also learn $\alpha$ from an initial value of 1 using
hypergradient descent~\cite{baydin2018hypergradient}. This variant
adds one backward pass and one JVP every ten steps, with its
hyper-step selected on the development image.

The paired comparison uses eight images and the benchmark probe,
reference-frequency, and learning-rate settings. The predefined
improvement criterion is an AUC gain of at least 0.1\,dB with
at least seven wins out of eight, and degradation uses the opposite
thresholds. No variant meets the improvement criterion.
Weaker damping hurts ReLU+PE, and boosting slow bands harms both
architectures. Stronger damping and the smooth clip meet neither
threshold. Learned exponents rise to median values of 1.87
and 2.59 for ReLU+PE and SIREN, but reduce AUC by 0.2--0.3\,dB
and add 14--16\% to the step cost.
The boosting variant is below the plotted range, at $-13.4$ and
$-9.6$\,dB AUC. We keep simple clipping.

\begin{table}[h]
\centering\scriptsize
\setlength{\tabcolsep}{3pt}
\begin{tabular}{@{}lcc@{}}
\toprule
 & \multicolumn{2}{c}{AUC$[0,T]$: variant $-$ clip, mean $\pm$ sd (wins of 8)} \\
\cmidrule(l){2-3}
$g$ & ReLU+PE & SIREN \\
\midrule
power $\alpha=0.5$ & $-0.56{\pm}0.27$ (0) worse & $+0.02{\pm}0.62$ (6) \\
power $\alpha=1.5$ & $-0.16{\pm}0.16$ (2) & $+0.11{\pm}0.13$ (5) \\
smooth clip & $+0.02{\pm}0.08$ (6) & $+0.05{\pm}0.04$ (7) \\
boost (no clip) & $-13.35{\pm}1.62$ (0) worse & $-9.63{\pm}4.52$ (0) worse \\
learned $\alpha$ & $-0.21{\pm}0.09$ (0) worse & $-0.28{\pm}0.05$ (0) worse \\
\bottomrule
\end{tabular}
\caption{\textbf{Alternative damping rules.}
Paired changes relative to clipped inverse-rate damping on eight
Kodak images, seed 4096. Runtime includes each variant's additional cost.
Decision criteria are given in the text.}
\label{tab:supp-flatten}
\end{table}

\paragraph{Reference frequency and learning rate.}
This study uses \iga{}'s step-indexed protocol (Sec.~D.7). The matched-time selection grid and the
reference-annulus sweep of \fsd{}-J are in \cref{sec:supp-protocol-new,sec:supp-devgrid-new,sec:supp-negative}.
On ReLU+PE (mean of \texttt{kodim05/06}) at learning rate $2.5\times10^{-3}$,
$k_{\mathrm{ref}}=16$ and 32 give final PSNR within 0.03\,dB, while values 8 and 4
reduce it by 0.74\,dB and 1.29\,dB, respectively. \texttt{kodim06} drives this
ordering. On \texttt{kodim05}, all four values span 0.21\,dB and
$k_{\mathrm{ref}}=4$ is best. Changing the learning rate to $10^{-3}$ or
$5\times10^{-3}$ lowers quality by 1.7\,dB or 1.2\,dB. The full grid covers
12 \fsd{}, nine \iga{}, and three \adam{} settings on \texttt{kodim05/06},
seed 4096 (\cref{tab:supp-devgrid}).

\subsection{Parameter sensitivity and initialization}

\begin{table}[h]
\centering\scriptsize
\begin{tabular}{@{}lc@{}}
\toprule
Setting (\texttt{kodim05/06}) & mean final PSNR \\
\midrule
\iga{} end20 lr5e-3 (used) & \textbf{29.59} \\
\iga{} end30 lr5e-3 & 29.43 \\
\fsd{} $k_{\mathrm{ref}}{=}16$ lr2.5e-3 & 29.00 \\
\fsd{} $k_{\mathrm{ref}}{=}32$ lr2.5e-3 & 28.97 \\
\iga{} end20 lr2.5e-3 & 28.82 \\
\iga{} end10 lr2.5e-3 & 28.62 \\
\iga{} end30 lr2.5e-3 & 28.57 \\
\fsd{} $k_{\mathrm{ref}}{=}8$ lr2.5e-3 & 28.26 \\
\iga{} end10 lr5e-3 & 28.17 \\
\fsd{} $k_{\mathrm{ref}}{=}8$ lr5e-3 & 28.08 \\
\fsd{} $k_{\mathrm{ref}}{=}16$ lr5e-3 & 27.80 \\
\fsd{} $k_{\mathrm{ref}}{=}4$ lr2.5e-3 & 27.71 \\
\fsd{} $k_{\mathrm{ref}}{=}32$ lr1e-3 & 27.59 \\
\fsd{} $k_{\mathrm{ref}}{=}32$ lr5e-3 & 27.35 \\
\fsd{} $k_{\mathrm{ref}}{=}16$ lr1e-3 & 27.30 \\
\iga{} end10 lr1e-3 & 27.29 \\
\fsd{} $k_{\mathrm{ref}}{=}8$ lr1e-3 & 27.26 \\
\iga{} end20 lr1e-3 & 27.12 \\
\fsd{} $k_{\mathrm{ref}}{=}4$ lr5e-3 & 26.97 \\
\iga{} end30 lr1e-3 & 26.71 \\
\fsd{} $k_{\mathrm{ref}}{=}4$ lr1e-3 & 26.06 \\
Adam lr2.5e-3 & 25.93 \\
Adam lr1e-3 & 25.92 \\
Adam lr5e-3 & 23.22 \\
\bottomrule
\end{tabular}
\caption{\textbf{Sensitivity to reference frequency and learning rate.}
Mean final PSNR on two ReLU+PE Kodak fits, seed 4096.}
\label{tab:supp-devgrid}
\end{table}

\paragraph{Warm-up and the initial transient.}
A 100-step \adam{} warm-up before enabling \fsd{} reduces final
PSNR by 0.6--1.0\,dB on four SIREN and three FINER fits.
Without warm-up, strong initial DC damping delays recovery of
the image mean: at steps 50--100, PSNR falls to 8--10\,dB,
about 16\,dB below \adam{}. By about step 200, \fsd{}
recovers and leads the Kodak-24 mean by 0.6\,dB on SIREN and
1.1\,dB on FINER. The reported method uses no warm-up.

\paragraph{Automatic reference selection.}
We tested three predefined rules based on the initial rate profile:
half of the non-DC trace, two decades of decay, and the log-log knee.
The first and third place the reference within a factor of two of
the benchmark value on four of six architectures, and the second does
so on five, meeting the predefined screening criterion.
Training with the second rule on four images changes mean final PSNR
by more than the allowed 0.15\,dB on five of six architectures (all but
WIRE-FINER), so the benchmark keeps the architecture-specific reference.

\section{Controls}
\label{sec:supp-controls}

\paragraph{Frequency-weighting controls.}
A coarse frequency weight recovers part of the gain, and neither
control matches \fsd{} (\cref{tab:controls}).
On four ReLU+PE images, \fsd{} improves final PSNR over \adam{}
by 3.1\,dB and a two-band filter by 1.2\,dB, while
Focal Frequency Loss~\cite{jiang2021ffl} ends 1.6\,dB below \adam{}.
Both controls use \fsd{}'s learning rate $2.5\times10^{-3}$
and one setting each (two-band $\beta=10$).

\begin{table}[t]
\centering\small
\begin{tabular}{@{}lcc@{}}
\toprule
Method & final PSNR & vs.\ Adam \\
\midrule
Adam & 30.7 & --- \\
Focal Frequency Loss~\cite{jiang2021ffl} & 29.1 & $-1.6$ \\
2-band Fourier weight ($\beta{=}10$) & 31.9 & $+1.2$ \\
\fsd{} (ours) & 33.8 & $+3.1$ \\
\iga{} & \textbf{34.3} & $+3.6$ \\
\bottomrule
\end{tabular}
\caption{\textbf{Frequency-weighting controls.}
Mean final PSNR on four ReLU+PE Kodak fits, seed 4096.
Both controls use one setting at \fsd{}'s learning rate.}
\label{tab:controls}
\end{table}

\paragraph{Tuned fixed filter.}
We replace \fsd{}'s measured rates by a fixed clipped power law,
$s(k)=\min\bigl(1,(|k|/k_{\mathrm{ref}})^{p}\bigr)$, keeping \fsd{}'s
$k_{\mathrm{ref}}$, learning rate, and schedule, and running no probes
(step cost $1.01$--$1.05\times$ \adam{}). The exponent is searched over
$p\in\{0.5,1,1.5,2,2.5,3\}$ for each architecture on the two development
images with the selection rule of the main experiments, then frozen and
tested on the eight test images at three seeds at matched time
(\cref{tab:supp-fixedfilter}). On the isotropic architectures the tuned
power law matches \fsd{}-J to within $0.3$\,dB, so the measured
spectrum is close to a power law there and \fsd{} finds its exponent
without a search. In AUC the tuned power law is slightly ahead on ReLU, SIREN, FINER and
WIRE-FINER ($0.01$--$0.23$\,dB), and the measured rates reach this level
without an exponent search. On ReLU+PE, whose kernel is anisotropic
(Sec.~D.6), no isotropic power law reaches \fsd{}-J: the best one ends
$1.15$\,dB lower at $T$ in all 24 runs. The best exponent differs across
architectures ($0.5$ to $2$), and using $p=2$, the best exponent for
ReLU, lowers development AUC by $2.1$\,dB on SIREN, $2.4$\,dB on
Gauss-FINER, and $6.4$\,dB on FINER. Without clipping, a Sobolev weight
$((1{+}|k|)/(1{+}k_{\mathrm{ref}}))^{p}$ that amplifies frequencies above
$k_{\mathrm{ref}}$ ends $7.8$\,dB (ReLU+PE) and $4.6$\,dB (SIREN) below
\fsd{} with its best of four learning rates ($p=1.85$, development
images, \iga{}'s step-indexed protocol).

\begin{table}[t]
\centering\small
\setlength{\tabcolsep}{2.5pt}
\resizebox{\linewidth}{!}{%
\begin{tabular}{@{}lccccc c@{}}
\toprule
 & & \multicolumn{3}{c}{PSNR at $T$} & \multicolumn{2}{c}{\fsd{}-J $-$ fixed} \\
\cmidrule(lr){3-5}\cmidrule(l){6-7}
Arch & $p$ & \adam{} & fixed & \fsd{}-J & PSNR at $T$ & AUC$[0,T]$ \\
\midrule
ReLU+PE     & 1.0 & 29.89 & 32.24 & \textbf{33.39} & $+1.15$ (24/24) & $+1.04$ (24/24) \\
ReLU        & 2.0 & 23.13 & \textbf{24.00} & 23.94 & $-0.07$ (8/24) & $-0.13$ (3/24) \\
SIREN       & 1.0 & 34.02 & 35.39 & \textbf{35.47} & $+0.08$ (18/24) & $-0.23$ (1/24) \\
FINER       & 1.0 & 36.45 & 37.27 & \textbf{37.43} & $+0.16$ (19/24) & $-0.01$ (11/24) \\
Gauss-FINER & 0.5 & 34.97 & 35.79 & \textbf{35.99} & $+0.20$ (21/24) & $+0.27$ (22/24) \\
WIRE-FINER  & 1.0 & 32.20 & 33.04 & \textbf{33.16} & $+0.12$ (17/24) & $-0.02$ (13/24) \\
\bottomrule
\end{tabular}}
\caption{\textbf{Tuned fixed filter.} \fsd{} with its measured rates
replaced by $\min(1,(|k|/k_{\mathrm{ref}})^{p})$, $p$ tuned per
architecture on the development images. Kodak, 8 test images $\times$
3 seeds, matched time. \adam{} and \fsd{}-J are as in the main paper's
Table~1. Parentheses count \fsd{}-J wins.}
\label{tab:supp-fixedfilter}
\end{table}

\section{Krylov analysis: details}
\label{sec:supp-krylov-sec}

\paragraph{Which part of the correction is useful?}
Projecting \iga{}'s correction onto the residual-seeded Krylov space
keeps its benefit. At \iga{}'s correction magnitude, the projected
component reaches 46.6\,dB on grain and 52.7\,dB on a smooth DIV2K
crop, compared with 36.0\,dB and 45.0\,dB for \iga{}. At Kodak
resolution it gives comparable quality, and the remainder alone harms
fitting on all three targets (one seed). The useful part of the
spectral correction lies in the Krylov space, so it can be approximated
without reproducing all of \iga{}'s operator.

\paragraph{Direct Krylov filtering.}
We also compute $q_t=\varphi(\bK_t)\be_t$ directly by Lanczos
in $K_m(\bK_t,\be_t)$, using
$\varphi(\theta)=\min(1,\theta_m/\theta)$ on the Ritz values.
At $256^2$, an order-eight filter reaches maximum PSNR of
52.4\,dB on grain and 53.2\,dB on the smooth crop, compared with
39.1\,dB and 38.4\,dB for \iga{} in the same code (the projection
experiment above uses a separate implementation). Correction cosines are 0.97--0.98
on average over training, with minima of 0.82--0.90.

At Kodak resolution the direct filter falls behind.
On \texttt{kodim01}, its maximum PSNR is 25.6\,dB, compared with
29.1\,dB for \iga{} and 26.1\,dB for \adam{}.
Capping the damping ratio at 10 or 30 gives 24.5\,dB and 26.0\,dB,
and an order-eight step requires 16 kernel products.
We therefore use Krylov projections as a diagnostic, not as an optimizer.

\subsection{Krylov diagnostic runs (full table)}
\label{sec:supp-krylov}

\Cref{tab:supp-krylov} lists the direct Krylov runs, including variants
that reuse a Ritz basis for $K$ steps. Without a specified $K$, the
basis is recomputed every step. DIV2K and grain targets use $256^2$
resolution. Correction cosines are medians over training, sampled
every 100 steps, and PSNR columns report final and maximum values.

\begin{table}[h]
\centering\scriptsize
\resizebox{\linewidth}{!}{%
\begin{tabular}{@{}lcc@{}}
\toprule
Run (target, $m$, variant) & final / max PSNR & $\cos(q{-}e,\,d_I)$ \\
\midrule
DIV2K 0801, $m{=}4$, end$=m/2$ & 27.49/27.52 & 0.01 \\
DIV2K 0801, $m{=}4$, end$=m$ & 39.85/42.57 & 0.97 \\
DIV2K 0801, $m{=}8$, end$=m$ & 52.39/53.23 & 0.98 \\
DIV2K 0801, $m{=}8$, $K{=}10$ & 45.87/46.01 & 0.89 \\
DIV2K 0801, $m{=}8$, $K{=}50$ & 43.40/44.08 & 0.87 \\
DIV2K 0801, $m{=}16$, end$=m$ & 46.09/49.38 & 0.96 \\
grain, $m{=}8$, end$=m$ & 51.56/52.42 & 0.97 \\
grain, $m{=}8$, $K{=}10$ & 29.54/31.34 & 0.96 \\
grain, $m{=}8$, $K{=}50$ & 38.50/38.97 & 0.95 \\
kodim01, $m{=}4$, end$=m$ & 24.82/25.40 & 0.95 \\
kodim01, $m{=}8$, end$=m$ & 25.39/25.58 & 0.97 \\
kodim01, $m{=}8$, $K{=}10$ & 22.74/25.03 & 0.98 \\
kodim01, causal $d_\parallel$ ($K_8$) & 28.71/29.53 & 0.96 \\
kodim01, causal $d_\perp$ & 23.53/23.57 & 0.94 \\
kodim01, $m{=}8,K{=}10$, cap $\rho{=}10$ & 24.49/24.50 & 0.05 \\
kodim01, $m{=}8,K{=}10$, cap $\rho{=}30$ & 26.02/26.03 & 0.12 \\
kodim01 finer, $m{=}8$, $K{=}10$ & 26.75/28.20 & 0.55 \\
kodim01 sin, $m{=}8$, $K{=}10$ & 26.29/27.86 & 0.44 \\
\bottomrule
\end{tabular}}
\caption{\textbf{Direct Krylov-filter diagnostics.}
PSNR is final / maximum over training, using one seed.
$K$ denotes the Ritz-basis refresh interval, and ``end'' is the reference
Ritz index. The last column measures correction alignment with \iga{}.}
\label{tab:supp-krylov}
\end{table}

\subsection{Correction geometry}

On the diagnostic suite (two
$256^2$ targets, checkpoints at steps 300/1000/3000, $m\in\{4,8,16\}$), the
$K$-norm share of $d_I$ inside the residual-seeded Krylov space is
$97$--$100\%$ on both the grain-texture and DIV2K targets, whereas its
$\ell^2$ share is $22$--$80\%$ (lowest at step 300). With
$d_K=\varphi(K_m)\be-\be$ the Krylov-filter correction, the cosine
$\cos(\bJ^\top d_K, \bJ^\top d_I)$ is $0.99$--$1.00$ at all checkpoints
except the grain target at step 300 ($-0.16$ to $-0.18$). The $e$-removed
$\cos(d_K, d_I)$ is $0.46$--$0.77$ on the smooth target at steps
1000/3000 ($0.08$--$0.13$ at step 300) and $0.57$--$0.61$ on grain at steps
1000/3000 ($\approx0$ at step 300), and a directly computed net-update
correlation satisfies $|C_K|\leq0.09$ throughout.
Both operators cancel most of the dominant gradient in the same way and differ
in a small remainder. Training with the non-Krylov remainder $d_\perp$ alone
does not help (\cref{tab:supp-krylov}).

\section{3D occupancy: protocol details and IoU vs.\ estimated compute time}
\label{sec:supp-3d}

\paragraph{Shared sampling protocol.}
We fit four occupancy volumes with ReLU+PE for 200 epochs at learning
rate $2\times10^{-3}$ and evaluate IoU on the full grid.
All methods sample random $64^3$ sub-cubes, enabling \fsd{}'s 3D FFT.
\iga{} uses $8^3$-voxel groups within each cube. \fsd{} uses
$k_{\mathrm{ref}}=4$ and measures band rates every 20 steps.

\iga{} uses a common cutoff $m=6$ across shapes, while its original
configurations use 6 for Thai and Armadillo, 7 for Bunny, and 13 for
Lucy. We do not retune the cutoff for the cube sampler. The volume,
sampler, and learning rate are identical across methods.

\paragraph{Volumes.}
Thai statue uses WIRE's original $512^3$ volume.
For Armadillo, Bunny, and Lucy, we voxelize the marching-cubes meshes
distributed with \iga{}, using a ray-parity inside test on a $256^3$
grid and then upsampling to $512^3$.

\paragraph{Timing and fitting efficiency.}
\fsd{} reduces the cost of spectral adjustment and, in the $200$-epoch runs,
reaches the common quality target sooner than \iga{}. We convert steps to time
using idle-GPU costs averaged over Thai and Lucy: 23.4\,ms for
\adam{}, 37.8\,ms for \fsd{}, and 63.3\,ms for \iga{}.
The shared cube size gives the same per-step workload across shapes.
\iga{} varies from 2.1--3.7$\times$ \adam{} across timing rounds.
With its fastest measured cost (and its decay stretched to $154$ epochs),
\iga{} is level with \fsd{} at \fsd{}'s full training-time budget, 0.9742
versus 0.9745 (\fsd{} higher on three of four shapes).

\adam{} leads at shorter budgets. At its own full-run
time, with every method's decay stretched to that time, mean IoU is 0.9711
for \adam{}, 0.9698 for \fsd{}, and 0.9667 for \iga{} using the latter's
fastest measured cost (0.9632 at its median cost).
The main qualitative examples use Thai at 100\,s and Lucy at 75\,s,
from 41-epoch snapshot runs (snapshots every 2 epochs). Their IoUs are 0.906/0.837 for
\adam{}, 0.888/0.808 for \fsd{}, and 0.850/0.743 for \iga{}.

Over the eight shape--seed units (Thai and Lucy at three seeds, Armadillo and
Bunny at one), with each method's learning-rate decay stretched to \adam{}'s
time $T$ (\fsd{} $123$ epochs, \iga{} $74$, or $95$ at its fastest cost), \adam{}
and \fsd{} are level at $T$ (mean IoU $0.9679$ versus $0.9678$, with \adam{} higher
on five of eight), and \adam{} leads both balancing methods at $T/4$ on all eight.
Within $T$, \fsd{} reaches \adam{}'s final IoU on four of eight units
($0.90$--$0.99\,T$) and \iga{} on one. In the $200$-epoch runs, first attainment
is at a median $1.30T$ for \fsd{} and $2.38T$ for \iga{} ($1.84T$ at its fastest
cost). \fsd{}'s lead over \iga{} holds on all eight units at $T/2$ ($+0.040$) and
on seven of eight at $T$ ($+0.013$), but at $T/4$ it depends on \iga{}'s step
cost: $7/8$ ($+0.035$) with its median bench round ($2.70\times$ \adam{}) and
$1/8$ ($-0.021$) with its fastest round ($2.10\times$). At equal epochs the two
balancing methods tie ($+0.0003$ IoU, $5/8$).

\begin{table}[t]
\centering\small
\setlength{\tabcolsep}{3pt}
\begin{tabular}{@{}lcccc@{}}
\toprule
 & \multicolumn{3}{c}{Final (200 epochs)} & At \fsd{}'s time \\
\cmidrule(lr){2-4}\cmidrule(l){5-5}
Shape & \adam{} & \iga{} & \fsd{} & \iga{} \\
\midrule
Thai statue & 0.9753 & 0.9784 & \textbf{0.9802} & 0.9706 \\
Lucy        & 0.9540 & \textbf{0.9617} & 0.9600 & 0.9491 \\
Armadillo   & 0.9638 & \textbf{0.9752} & 0.9652 & 0.9734 \\
Bunny       & 0.9911 & \textbf{0.9930} & 0.9923 & 0.9902 \\
\midrule
Mean        & 0.9711 & \textbf{0.9771} & 0.9744 & 0.9708 \\
\bottomrule
\end{tabular}
\caption{\textbf{3D occupancy at equal epochs and matched time.}
IoU after 200 epochs, seed 4096. The last column evaluates \iga{}
within \fsd{}'s training time, with its decay stretched to that time ($119$ epochs).}
\label{tab:supp-occfull}
\end{table}

\begin{table}[h]
\centering\small
\setlength{\tabcolsep}{4pt}
\begin{tabular}{@{}lcccc@{}}
\toprule
 & \multicolumn{3}{c}{IoU at \fsd{}'s training time} & \\
\cmidrule(lr){2-4}
Shape & \adam{} & \iga{} & \fsd{} & \fsd{}$-$\iga{} \\
\midrule
Thai statue & \textbf{0.9815} & 0.9706 & 0.9802 & +0.0095 \\
Lucy        & \textbf{0.9653} & 0.9491 & 0.9600 & +0.0109 \\
Armadillo   & 0.9645 & \textbf{0.9734} & 0.9655 & $-$0.0080 \\
Bunny       & \textbf{0.9924} & 0.9902 & 0.9923 & +0.0020 \\
\midrule
Mean        & \textbf{0.9759} & 0.9708 & 0.9745 & +0.0036 \\
\bottomrule
\end{tabular}
\caption{\textbf{3D occupancy under a shared time budget.} All methods are
evaluated within \fsd{}'s $200$-epoch training time (best IoU within the budget),
and each learning-rate decay is stretched to the budget (\adam{} $323$, \fsd{} $200$, \iga{} $119$ epochs). Seed 4096. Higher IoU is better.
Equal-epoch endpoints are in \cref{tab:supp-occfull}, and additional seeds in \cref{tab:supp-occseeds}.}
\label{tab:3d}
\end{table}

\begin{figure}[h]
\centering
\includegraphics[width=\linewidth]{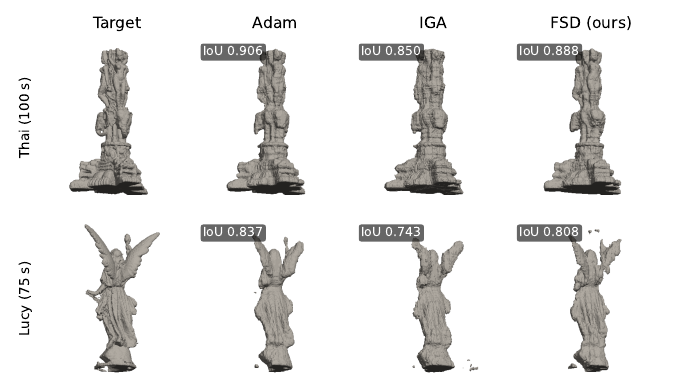}
\caption{\textbf{3D occupancy at matched time.} After $100$\,s on Thai statue
and $75$\,s on Lucy, \fsd{} is sharper than \iga{}, while \adam{}, which applies
no balancing, is sharpest at these budgets.}
\label{fig:qual3d}
\end{figure}

\paragraph{Consistency across seeds.}
Thai statue and Lucy also use seeds 1 and 2, while Armadillo and Bunny
use seed 4096. At \fsd{}'s total training-time budget, \fsd{}
outperforms \iga{} on both shapes in every seed, with mean gains
of $0.009\pm0.002$ and $0.015\pm0.005$ IoU, respectively.
\Cref{tab:supp-occseeds} reports the equal-epoch endpoints and
both shared time budgets, using \iga{}'s median benchmark cost.
At \fsd{}'s time, \adam{} is run for the same time ($323$ epochs, its learning-rate
decay stretched to that length). \adam{} and \fsd{} are then level: mean IoU $0.9737$
versus $0.9736$ over the eight shape--seed runs, with \adam{} higher on four
(seed 4096: $0.9759$ versus $0.9745$ over the four shapes).

\begin{table*}[t]
\centering\scriptsize
\setlength{\tabcolsep}{2.5pt}
\begin{tabular}{@{}llccc@{}}
\toprule
Shape & Seed & Final A / I / F & At \adam{}'s time A / I / F & At \fsd{}'s time A / I / F \\
\midrule
Thai & 4096 & 0.9753 / 0.9784 / \textbf{0.9802} & \textbf{0.9753} / 0.9577 / 0.9704 & \textbf{0.9815} / 0.9706 / 0.9802 \\
     & 1    & 0.9721 / 0.9757 / \textbf{0.9758} & \textbf{0.9725} / 0.9600 / 0.9723 & 0.9771 / 0.9670 / \textbf{0.9774} \\
     & 2    & 0.9723 / 0.9749 / \textbf{0.9758} & \textbf{0.9723} / 0.9595 / 0.9714 & \textbf{0.9795} / 0.9698 / 0.9769 \\
     & mean$\pm$sd & 0.9732$\pm$.0018 / 0.9763$\pm$.0019 / \textbf{0.9772}$\pm$.0025 & \textbf{0.9734}$\pm$.0017 / 0.9591$\pm$.0012 / 0.9714$\pm$.0010 & \textbf{0.9794}$\pm$.0022 / 0.9691$\pm$.0019 / 0.9781$\pm$.0018 \\
\midrule
Lucy & 4096 & 0.9540 / \textbf{0.9617} / 0.9600 & \textbf{0.9540} / 0.9377 / 0.9537 & \textbf{0.9653} / 0.9491 / 0.9600 \\
     & 1    & 0.9532 / 0.9593 / \textbf{0.9640} & 0.9570 / 0.9388 / \textbf{0.9573} & 0.9631 / 0.9508 / \textbf{0.9654} \\
     & 2    & 0.9572 / 0.9636 / \textbf{0.9710} & 0.9572 / 0.9315 / \textbf{0.9622} & 0.9662 / 0.9509 / \textbf{0.9710} \\
     & mean$\pm$sd & 0.9548$\pm$.0021 / 0.9616$\pm$.0022 / \textbf{0.9650}$\pm$.0056 & 0.9561$\pm$.0018 / 0.9360$\pm$.0039 / \textbf{0.9577}$\pm$.0043 & 0.9649$\pm$.0016 / 0.9503$\pm$.0010 / \textbf{0.9655}$\pm$.0055 \\
\bottomrule
\end{tabular}
\caption{\textbf{3D occupancy across three seeds.}
IoU for Thai statue and Lucy at the endpoint and shared time budgets (A: \adam{}, I: \iga{}, F: \fsd{}).
Budgeted values use the best reconstruction within the budget, from runs whose learning-rate decay is stretched to it (\fsd{} $123$/$200$, \iga{} $74$/$119$ epochs at \adam{}'s/\fsd{}'s time).}  %
\label{tab:supp-occseeds}
\end{table*}

\subsection{Occupancy fitting curves}
\label{sec:supp-iou-seconds}

\begin{figure}[h]
\centering
\includegraphics[width=\linewidth]{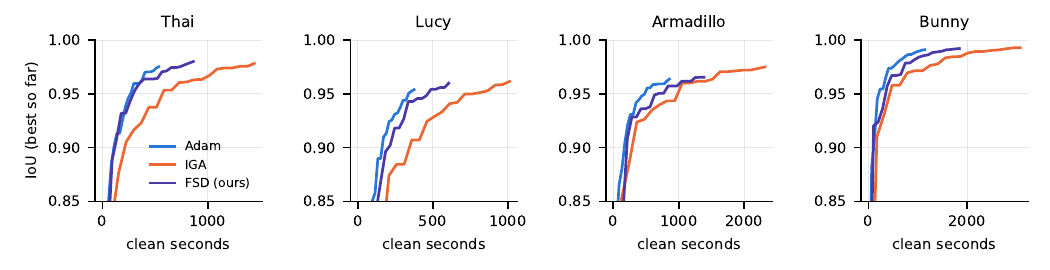}
\caption{\textbf{Volumetric fitting over time.}
Best-so-far IoU on four shapes under the shared cube-sampling protocol,
seed 4096. Time includes each method's preconditioning overhead.}  %
\label{fig:supp-iou-seconds}
\end{figure}

\section{Basis alignment toy example}
\label{sec:supp-toy}

\begin{figure}[h]
  \centering
  \includegraphics[width=\linewidth]{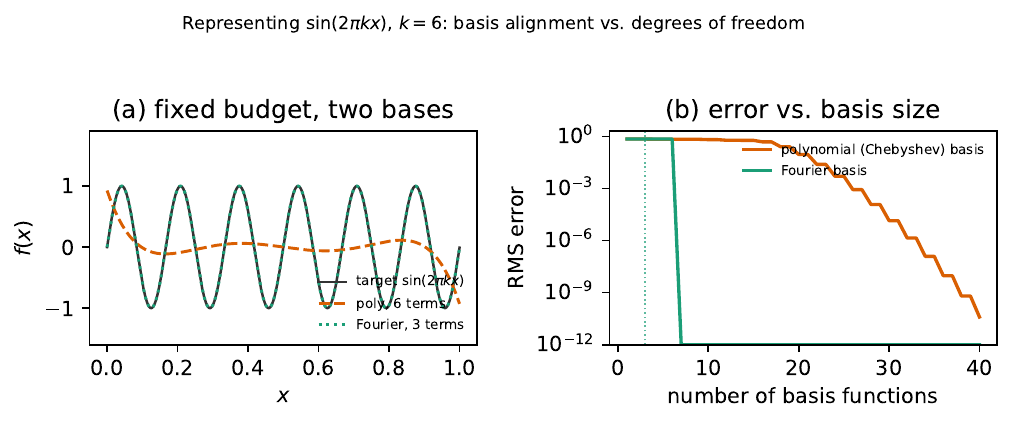}
  \caption{\textbf{A basis matched to the signal.}
Approximation of $\sin(2\pi kx)$ with $k=6$.
A matching Fourier mode represents the signal exactly, while
polynomial approximation improves with the number of terms.
Both bases are well conditioned in this illustrative example.}
  \label{fig:toy}
\end{figure}

\paragraph{Alignment and conditioning.}
The example separates two roles of the basis. A matching Fourier mode
represents a sinusoid exactly, whereas a polynomial expansion needs more
terms as frequency increases. For a fixed frequency, the sinusoid is
analytic, so polynomial approximation still converges rapidly. This is
representation efficiency, independent of conditioning.
Even in an aligned basis, widely separated kernel rates produce unequal
learning speeds. \iga{} balances these rates in the sampled kernel's
eigenbasis, whereas \fsd{} uses domain knowledge to fix the basis and measures
the evolving rates implicitly.

\section{Resolution scaling}
\label{sec:supp-scaling}

\paragraph{Setup.}
We evaluate four DIV8K photographs~\cite{gu2019div8k}
(0491, 0666, 1040, 1067), selected before training. Each is cropped
to $6144\times4096$ and downsampled to $3072\times2048$,
$1536\times1024$, and $768\times512$.
Networks and learning rates are inherited from Kodak. Runs are
step-indexed ($10$k steps, $\times0.1$ decay at step $3000$, as in
\cref{sec:supp-div2k}), except the $6.3$\,MP \fsd{} run, which is
time-matched: $\mathrm{round}(T/c)=6969$ steps with its decay at $0.3$ of
its own steps (step $2091$).
The reference frequency scales as a fixed fraction of the image side:
$1/32$ for ReLU+PE and $1/16$ for SIREN, without resolution-specific
tuning. \iga{} uses its default $32\times32$ patches.
Training uses chunks of 262,144 pixels and an 8\,GB activation budget,
with gradients equivalent to unchunked training.

\paragraph{Coverage and results.}
At 1.6\,MP, \fsd{} outperforms \iga{} on all four ReLU+PE images
at every tested time budget (\cref{tab:supp-scaling}). At 6.3\,MP,
quality is evaluated on two images selected beforehand, 0491 and 0666.
\fsd{} improves on \adam{} at each budget, and \iga{} was benchmarked
for step cost only ($8.84\times$ \adam{}, 14.9\,GB). At 25\,MP we measure runtime and
memory.

\begin{table}[h]
\centering\small
\setlength{\tabcolsep}{2.5pt}
\resizebox{\linewidth}{!}{%
\begin{tabular}{@{}llcccccc@{}}
\toprule
Size & arch & budget & \adam{} & \iga{} & \fsd{} & \fsd{}$-$\adam{} & \fsd{}$-$\iga{} \\
\midrule
$768{\times}512$ & ReLU+PE & $T/4$ & 21.70 & 23.31 & \textbf{23.58} & $+1.88$ (4/4) & $+0.27$ (4/4) \\
 & & $T/2$ & 22.11 & \textbf{24.22} & \textbf{24.22} & $+2.11$ (4/4) & $-0.00$ (2/4) \\
 & & $T$ & 22.96 & \textbf{24.96} & 24.83 & $+1.87$ (4/4) & $-0.13$ (1/4) \\
 & & 10k steps & 22.95 & \textbf{25.41} & 24.96 & & \\
$768{\times}512$ & SIREN & $T/4$ & 24.52 & 24.35 & \textbf{24.61} & $+0.09$ (3/4) & $+0.26$ (4/4) \\
 & & $T/2$ & 25.52 & 24.77 & \textbf{25.90} & $+0.38$ (4/4) & $+1.13$ (4/4) \\
 & & $T$ & 25.96 & 25.98 & \textbf{26.23} & $+0.27$ (4/4) & $+0.25$ (4/4) \\
$1536{\times}1024$ & ReLU+PE & $T/4$ & 19.74 & 20.51 & \textbf{21.03} & $+1.29$ (4/4) & $+0.52$ (4/4) \\
 & & $T/2$ & 20.03 & 21.09 & \textbf{21.41} & $+1.39$ (4/4) & $+0.33$ (4/4) \\
 & & $T$ & 20.60 & 21.72 & \textbf{21.79} & $+1.19$ (4/4) & $+0.07$ (4/4) \\
 & & 10k steps & 20.60 & \textbf{22.15} & 21.85 & & \\
$1536{\times}1024$ & SIREN & $T/4$ & 21.50 & n/r & \textbf{21.59} & $+0.09$ (4/4) & \\
 & & $T/2$ & 22.09 & n/r & \textbf{22.35} & $+0.26$ (4/4) & \\
 & & $T$ & 22.32 & n/r & \textbf{22.53} & $+0.20$ (4/4) & \\
$3072{\times}2048$ & ReLU+PE & $T/4$ & 18.05 & n/r & \textbf{18.31} & $+0.26$ (2/2) & \\
 & & $T/2$ & 18.24 & n/r & \textbf{18.50} & $+0.26$ (2/2) & \\
 & & $T$ & 18.62 & n/r & \textbf{18.74} & $+0.13$ (2/2) & \\
 & & 10k steps & 18.61 & n/r & \textbf{18.81} & & \\
\bottomrule
\end{tabular}}
\caption{\textbf{Reconstruction quality as resolution increases.}
Best-so-far PSNR at matched time, averaged over four images
(two at 6.3\,MP). Parentheses count \fsd{} wins.
``n/r'': not run. $T$ is \adam{}'s training time at each resolution.}  %
\label{tab:supp-scaling}
\end{table}

\paragraph{Runtime and memory scaling.}
For ReLU+PE, \fsd{}'s step cost grows from 1.17$\times$ \adam{}
at 0.39--1.6\,MP to 1.44$\times$ at 6.3\,MP and 1.57$\times$
at 25\,MP. The corresponding SIREN ratios are 1.17, 1.28, and
1.48 through 6.3\,MP. \iga{} costs 1.84, 2.95, and 8.84$\times$
\adam{} on ReLU+PE through 6.3\,MP, as its sampled Gram matrix
grows with the number of patches.

Above 1.6\,MP, activation recomputation trades additional arithmetic
for a bounded memory footprint. The remaining chunks are recomputed
when their graphs cannot be stored, adding at most one third of the
forward--backward FLOPs. Non-probe steps alone cost 1.27$\times$
and 1.39$\times$ \adam{} at 6.3 and 25\,MP.
Peak ReLU+PE memory is 1.8, 5.7, 8.4, and 9.9\,GB across the four
resolutions, and \iga{} uses 15\,GB at 6.3\,MP.

\section{Spherical panorama fitting}
\label{sec:supp-sphere}

\begin{figure*}[t]
\centering
\includegraphics[width=\linewidth]{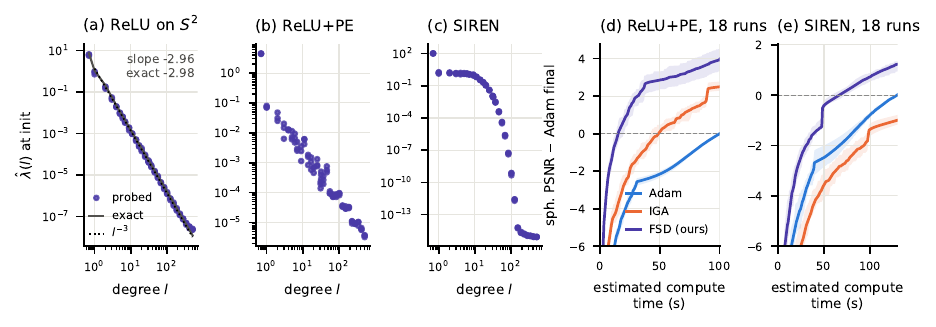}
\vspace{-1.5em}
\caption{\textbf{Harmonic rates and panorama fitting speed.}
(a--c) Initial degree-rate profiles for three architectures on one
development panorama. (d, e) Spherical PSNR relative to \adam{}'s
final quality over time, with means and interquartile bands across
six test panoramas and three seeds.}
\label{fig:supp-sphere}
\end{figure*}

\paragraph{Data and models.}
We use eight CC0 panoramas from Poly Haven~\cite{polyhaven},
resampled onto a $256\times512$ Gauss--Legendre grid with
torch-harmonics~\cite{bonev2023sfno}. The development set contains
\texttt{venice\_sunset} and \texttt{lebombo}, and the test set contains
\texttt{shanghai\_bund}, \texttt{forest\_slope},
\texttt{abandoned\_parking}, \texttt{hamburg\_hbf},
\texttt{cobblestone\_street\_night}, and \texttt{pine\_attic}.
The MLPs have three hidden layers of 256 units and receive unit
coordinates $(x,y,z)$. ReLU+PE uses eight octaves per coordinate, and
SIREN uses $\omega_0=30$. Quality is spherical PSNR, computed from
the quadrature-weighted MSE. All arms run $10$k steps with the
$\times0.1$ learning-rate decay at step $3000$ (step-indexed, as in
\cref{sec:supp-div2k}). Budgets are fractions of \adam{}'s time $T$.
The resolution was fixed before the development search and test runs.

\paragraph{Spectral adjustment.}
\fsd{} probes 16 log-spaced degrees and the reference degree every
100 steps, using random-sign real spherical harmonics and quadrature
weights. Our \iga{} adaptation selects the maximum-error coordinate
in each $16\times16$ latitude--longitude block, giving 512 groups,
then broadcasts the correction within each group. Its eigendecomposition
runs on the CPU, which is faster for this size (\cref{sec:supp-flops}).

\paragraph{Hyperparameter selection.}
Settings maximize spherical PSNR on the two development panoramas,
seed 0. We test three learning rates for each method and three reference
degrees or cutoff indices for \fsd{} and \iga{}.
For ReLU+PE, the selected learning rates are $10^{-3}$ for \adam{}
and \fsd{}, and $2.5\times10^{-3}$ for \iga{}, with
$l_{\mathrm{ref}}=16$ and cutoff 40.
For SIREN, all methods use $5\times10^{-4}$, with
$l_{\mathrm{ref}}=32$ and cutoff 10. These settings are then fixed
on the six test panoramas.

\paragraph{Early reconstruction.}
At $T/4$, \fsd{} leads \iga{} in every panorama--seed pair for
both architectures. Mean spherical PSNR is 37.21\,dB for ReLU+PE
and 38.90\,dB for SIREN, compared with 33.51/35.82\,dB for \iga{}
and 32.40/37.29\,dB for \adam{}.
The fitting curves in \cref{fig:supp-sphere} show earlier recovery
of detail across the test set. Maximum PSNR over the full schedule
improves over \iga{} by 0.22\,dB and 0.75\,dB, respectively.

\paragraph{Raw iterates and sustained attainment.}
The budgeted values above are best-so-far. On the raw iterate the leads over \iga{}
are larger, because \iga{}'s raw curve varies more. Requiring the raw PSNR
to stay above \adam{}'s final value until the end of the run, \fsd{} needs $24\%$ of $T$
on ReLU+PE and $50\%$ on SIREN, against $89\%$ and $169\%$ for \iga{} (first attainment:
$15\%$/$50\%$ against $50\%$/$169\%$). The raw PSNR at $T$ is $35.82$/$38.32$/$39.73$\,dB
(ReLU+PE) and $40.84$/$39.84$/$42.00$\,dB (SIREN) for \adam{}/\iga{}/\fsd{}.

\paragraph{Rate profiles.}
For an infinite-width ReLU MLP on $S^2$, we compute the kernel's
spectrum using Funk--Hecke and the arc-cosine recursion. Its fitted
log-log slope is $-2.98$ over degrees 16--256, close to the measured
initial slope of $-2.96$ across three seeds. Uniform and rotation-invariant
Gaussian first-layer initializations give similar slopes
($-2.955$ and $-2.956$), and probed rates are 0.8--0.95 times the exact
values for $l=16$--$256$. ReLU+PE has a flatter slope of $-1.6$, while SIREN remains nearly
flat to degree 30 and then decays sharply. The SIREN profile broadens
during training, which is why \fsd{} measures the rates from the network.

\section{Neural radiance fields}
\label{sec:supp-nerf}

\paragraph{Setup.}
We use \iga{}'s NeRF implementation, based on
nerf-pytorch~\cite{lin2020nerfpytorch}, on four Blender scenes at
half resolution for 25k iterations, with 64 coarse and 128 fine
samples per ray. All arms use nerf-pytorch's standard schedule,
learning rate $5\times10^{-4}$ with exponential decay, and seeds 4096,
21 and 1024. Seed 1 gives a dead initial density field on every
scene: no method receives a gradient, and \adam{}, \iga{} and \fsd{}
render the same flat background for all 25k iterations. We stopped
seed 2 after \iga{} stayed at the flat background on Lego and Chair,
before running \adam{} or \fsd{}. We then took the first two seeds from
\iga{}'s seed list (42, 21, 1024, 2048) that train under 500 \adam{}
steps on all four scenes (42 is also dead). This screen uses \adam{} alone.
\iga{} uses cutoff 25, or 30 for Ficus, as in its paper.
\Cref{sec:supp-nerf-old} reports runs at the released code's constant
learning rate $5\times10^{-5}$.

\paragraph{Structured ray sampling.}
Each step samples 1024 rays on a $32\times32$ grid spanning one
training image, with a shared random sub-cell offset. All methods
use this sampler. \fsd{} measures 16 band rates every 100 steps
from the fine network's channel-summed RGB, with
$k_{\mathrm{ref}}=3$ cycles per grid side.
On Lego, the official random-ray sampler gives 23.44\,dB for
\adam{} and 23.55\,dB for \iga{}, compared with 23.36\,dB and
23.38\,dB using the grid (constant learning rate). Under the standard
schedule, \adam{} reaches 27.10\,dB with random rays and 27.22\,dB with the grid. A contiguous $32\times32$ patch sampler
does not train.

\paragraph{Runtime and early-budget quality.}
Idle-GPU step costs measured on Lego are 64.1\,ms for \adam{},
67.3\,ms for \fsd{}, and 145.6\,ms for \iga{}.
We use these costs for all four scenes, which share the network,
batch size, and sampler, so $T=25\text{k}\times64.1$\,ms $=1601$\,s.

\paragraph{Results under the standard schedule.}
\Cref{tab:supp-nerf-std} gives test PSNR at $T/4$, $T/2$, $T$ and after
25k iterations, averaged over the three seeds. At matched time \fsd{}
matches \adam{}: the paired difference at $T$ is $-0.10$, $-0.08$ and
$-0.18$\,dB on Lego, Chair and Drums and $+0.18$\,dB on Ficus (per run
$-0.51$ to $+0.30$\,dB). \fsd{} reaches \adam{}'s final PSNR within $T$
in 6 of 12 runs (Ficus 3/3, Lego 2/3, Chair 1/3, Drums 0/3). \fsd{} leads \iga{} at $T/4$, $T/2$
and $T$ in all 12 runs. At $T$ the lead is $1.56$, $1.63$ and $1.23$\,dB on Lego,
Chair and Drums (per run $0.99$--$1.88$\,dB). On Ficus, \iga{} ($m=30$)
collapses to a flat background at $14.28$\,dB on seeds 4096 and 1024. On
seed 21 it trains, and \fsd{} leads it by $1.79$\,dB at $T$. At equal
iterations, \iga{} ends $0.22$\,dB above \fsd{} on Lego and level on Chair
($29.99$\,dB each), and \fsd{} ends above \adam{} on Chair, Drums and
Ficus in every seed. Standard deviations over seeds at $T$ are at most
$0.28$\,dB except for \iga{} on Ficus.

\begin{table}[t]
\centering\small
\setlength{\tabcolsep}{2pt}
\resizebox{\linewidth}{!}{%
\begin{tabular}{@{}lcccc@{}}
\toprule
Scene & @$T/4$ A / I / F & @$T/2$ A / I / F & @$T$ A / I / F & 25k A / I / F \\
\midrule
lego  & 23.96 / 22.53 / \textbf{24.11} & \textbf{25.50} / 24.07 / 25.32 & \textbf{27.13} / 25.47 / 27.04 & 27.13 / \textbf{27.30} / 27.08 \\
chair & 26.25 / 25.14 / \textbf{26.85} & \textbf{28.27} / 26.75 / 28.21 & \textbf{29.81} / 28.10 / 29.73 & 29.81 / \textbf{29.99} / \textbf{29.99} \\
drums & \textbf{20.75} / 19.77 / \textbf{20.75} & \textbf{22.29} / 20.73 / 22.05 & \textbf{23.42} / 22.01 / 23.24 & 23.42 / 23.41 / \textbf{23.48} \\
ficus & 22.27 / 16.79$^\dagger$ / \textbf{22.54} & \textbf{23.82} / 16.93$^\dagger$ / 23.70 & 25.32 / 17.41$^\dagger$ / \textbf{25.50} & 25.32 / 18.10$^\dagger$ / \textbf{25.55} \\
\bottomrule
\end{tabular}}
\caption{\textbf{NeRF under the standard learning-rate schedule.}
Test PSNR (dB) over 25 views, last evaluation within the budget, mean over
seeds 4096, 21 and 1024. A/I/F denotes \adam{}/\iga{}/\fsd{}, and $T$ is \adam{}'s
25k-iteration idle time. $^\dagger$\iga{} stays at a flat background (14.28\,dB)
on two of three seeds.}
\label{tab:supp-nerf-std}\label{tab:nerf}
\end{table}

\subsection{Constant learning rate}
\label{sec:supp-nerf-old}

With the released implementation's constant learning rate
$5\times10^{-5}$ for every arm and seeds 4096, 1, 2 and 3 (under
this rate, seeds 2 and 3 train), \fsd{} has 5\% step overhead over
\adam{} and higher mean PSNR at $T/4$ on every scene. Its lead over
\iga{} holds at $T/4$, $T/2$, and $T$ in all 11 paired
successful original-configuration runs, and full-budget differences from
\adam{} are small. The standard schedule above removes the early lead
over \adam{}.

\paragraph{Attempted runs and configuration changes.}
We ran seeds 4096, 1, 2, and 3. With seed 1, \adam{} and \iga{}
stayed at constant-background predictions on all four scenes, and
\fsd{} produced NaNs at zero-valued probes in the original
implementation. We fixed the rule for replacing a seed on which every
method fails after seed 1 and before running seed 3.

On Chair seed 2, the original \fsd{} configuration failed twice:
one attempt produced NaNs and a guarded retry stayed flat. A variant
that starts damping and probing after the 500-step precrop warm-up
trains, and we report it separately. Quality means use seeds 4096, 2,
and 3, except on Chair, where every method is averaged over the
paired seeds 4096 and 3.

\paragraph{Evaluation.}
Test PSNR averages 25 held-out views of the Blender test split (every
eighth, while training uses only the train split), evaluated every 2500 iterations and at
the endpoint. Budgeted PSNR uses the last available evaluation,
so target crossings are resolved at this cadence. At $T$,
\fsd{} and \iga{} are evaluated at 22.5k and 10k iterations,
respectively. \Cref{tab:supp-nerfseeds} separates the original and
warm-up configurations, and \cref{tab:supp-nerf-metrics} gives additional
endpoint metrics for seed 4096. The original \fsd{} configuration
has higher early-budget quality than \adam{} on the paired runs and
ends below \adam{}'s endpoint on Drums.

\begin{table*}[t]
\centering\scriptsize
\setlength{\tabcolsep}{2pt}
\begin{tabular}{@{}lcccc@{}}
\toprule
Scene & PSNR@$T/4$ A / I / F & PSNR@$T$ A / I / F & 25k iterations A / I / F & \fsd{}$-$\iga{} @$T$ (wins) \\
\midrule
lego & 19.28$\pm$0.13 / 18.54$\pm$0.06 / \textbf{19.87}$\pm$0.21 & 23.26$\pm$0.47 / 21.11$\pm$0.36 / \textbf{23.32}$\pm$0.29 & 23.26$\pm$0.47 / 23.09$\pm$0.38 / \textbf{23.45}$\pm$0.35 & $+2.22$ (3/3) \\
chair$^\ast$ & 20.94$\pm$0.03 / 20.24$\pm$0.29 / \textbf{22.07}$\pm$0.19 & \textbf{25.94}$\pm$0.21 / 23.53$\pm$0.58 / 25.82$\pm$0.20 & 25.94$\pm$0.21 / \textbf{26.34}$\pm$0.53 / 26.28$\pm$0.36 & $+2.29$ (2/2) \\
drums & 17.48$\pm$0.07 / 16.73$\pm$0.15 / \textbf{17.77}$\pm$0.08 & \textbf{20.32}$\pm$0.29 / 18.80$\pm$0.06 / 20.03$\pm$0.25 & \textbf{20.32}$\pm$0.29 / 19.98$\pm$0.21 / 20.12$\pm$0.24 & $+1.22$ (3/3) \\
ficus & 20.77$\pm$0.01 / 20.28$\pm$0.16 / \textbf{20.94}$\pm$0.09 & 22.31$\pm$0.09 / 21.47$\pm$0.09 / \textbf{22.34}$\pm$0.16 & 22.31$\pm$0.09 / 22.31$\pm$0.05 / \textbf{22.47}$\pm$0.16 & $+0.87$ (3/3) \\
chair$^\dagger$ & 21.22 / 19.90 / \textbf{21.72} & \textbf{26.18} / 23.93 / 26.13 & 26.18 / \textbf{26.82} / 26.55 & $+2.20$ (1/1) \\
\bottomrule
\end{tabular}
\caption{\textbf{NeRF at the constant learning rate, and the delayed-start variant.}
Mean$\pm$sd test PSNR (dB) on the three paired seeds,
except $\ast$: Chair seeds 4096 and 3.
$\dagger$: Chair seed 2 with \fsd{} starting after 500 steps,
compared with its same-seed baselines (the original \fsd{} configuration fails on this seed).
A/I/F denotes \adam{}/\iga{}/\fsd{}.}
\label{tab:supp-nerfseeds}
\end{table*}

\begin{table}[t]
\centering\small
\setlength{\tabcolsep}{3pt}
\begin{tabular}{@{}lcc@{}}
\toprule
Scene & SSIM A / I / F & LPIPS A / I / F \\
\midrule
Lego & 0.819 / 0.830 / 0.825 & 0.154 / 0.139 / 0.145 \\
Chair & 0.886 / 0.899 / 0.896 & 0.130 / 0.117 / 0.117 \\
Drums & 0.816 / 0.825 / 0.826 & 0.232 / 0.237 / 0.230 \\
Ficus & 0.864 / 0.869 / 0.871 & 0.153 / 0.147 / 0.142 \\
\bottomrule
\end{tabular}
\caption{\textbf{Additional NeRF endpoint metrics, constant learning rate.}
SSIM (higher is better) and AlexNet LPIPS (lower is better)
after 25k iterations, seed 4096, constant-rate configuration. A/I/F denotes \adam{}/\iga{}/\fsd{}.}
\label{tab:supp-nerf-metrics}
\end{table}

\section{Video}
\label{sec:supp-video}

\paragraph{Data and networks.}
We fit UVG videos~\cite{mercat2020uvg} as RGB volumes using a 3D
FFT over $(t,y,x)$. Each volume contains 64 frames sampled at
every second frame of a 120\,fps sequence, center-cropped to
$1080\times1080$ and downsampled to $256\times256$.
Bosphorus is the development clip, and Beauty and HoneyBee are held-out
test clips. We use ReLU+PE and SIREN with three coordinate inputs,
10k full-batch steps, and the Kodak learning rates and schedule.
The comparison is with \adam{}, since \iga{} has no video implementation.
All clip choices and selection rules were fixed before test runs.

\paragraph{Frequency bands and reference selection.}
A development diagnostic selects anisotropic shells for ReLU+PE,
whose measured kernel rates differ along space and time, and physical
$|k|$ shells for SIREN. ReLU+PE frequencies are measured in cycles
per sample and rescaled to spatial units.
We sweep $k_{\mathrm{ref}}\in\{8,16,32\}$ on Bosphorus and select
the highest PSNR within \adam{}'s time budget. Ties within 0.05\,dB
are broken by final PSNR. This selects $k_{\mathrm{ref}}=8$ for
both architectures. On the development clip, matched-time gains
over \adam{} are 1.70\,dB for ReLU+PE and 0.98\,dB for SIREN.

\paragraph{Timing and evaluation.}
\fsd{} costs 1.49$\times$ \adam{} per step for ReLU+PE and
1.48$\times$ for SIREN. Within \adam{}'s full training time $T$,
it completes 6716 and 6737 steps, respectively.
PSNR is measured over the full volume and SSIM is averaged across
frames. Budgeted \fsd{} PSNR is the best value within $T$, and
the SSIM comparison uses \fsd{} at $T$ and \adam{} at 10k steps.
We use seeds 4096, 1, and 2.

\begin{figure*}[t]
\centering
\includegraphics[width=0.8\linewidth]{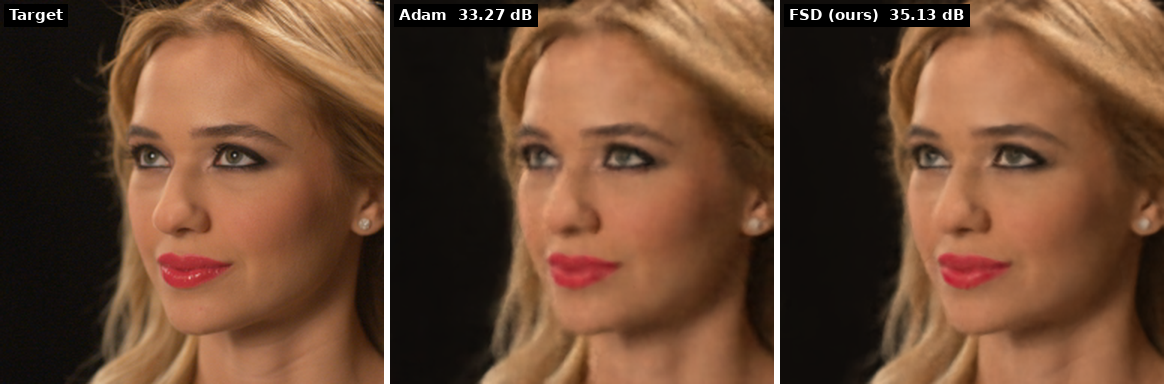}\\[2pt]
\includegraphics[width=0.8\linewidth]{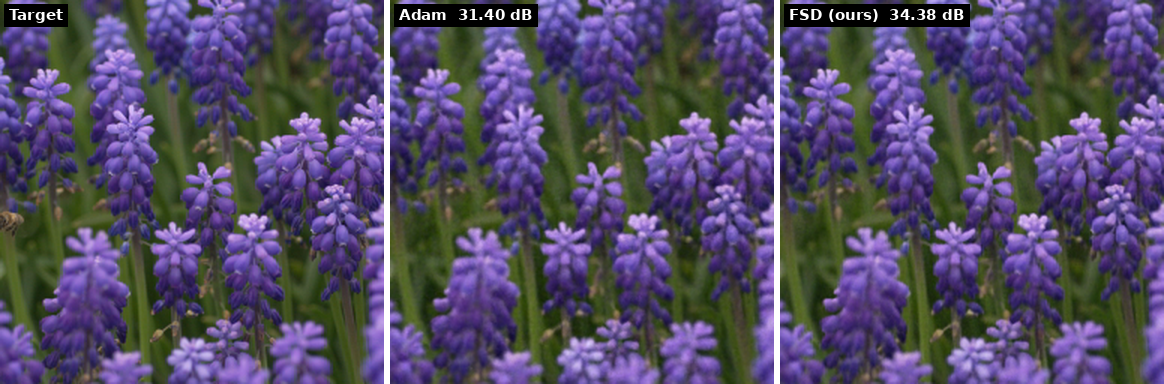}
\caption{\textbf{Video detail at half budget.}
ReLU+PE reconstructions of Beauty (top) and HoneyBee (bottom) at $T/2$.
Each row shows the target, \adam{}, and \fsd{}, and labels report whole-clip PSNR.
Frames \copyright{} UVG / Digiturk, CC BY-NC 3.0.}  %
\label{fig:supp-video}
\end{figure*}

\paragraph{Fitting efficiency.}
\fsd{} reaches \adam{}'s final PSNR using 18--33\% of its full
scheduled budget, taking the median over seeds for each clip and
architecture (\cref{tab:supp-video}). The corresponding budget
reduction factors are 4.8 and 5.7$\times$
on Beauty, and 5.6 and 3.1$\times$ on HoneyBee, for ReLU+PE and
SIREN, respectively. Individual runs range from 2.9--11.2$\times$.
At equal time, \fsd{} improves PSNR in all 12 runs, with mean
gains of 0.79--2.70\,dB across the four configurations, and mean SSIM
also improves in each configuration. These are best-so-far values. On the
raw iterate at $T$, \fsd{} leads in 11 of 12 runs. On SIREN Beauty, seed 1,
its best-so-far PSNR at $T$ is $0.25$\,dB above \adam{}'s final value, but
its raw PSNR at $T$ is $1.18$\,dB below, and it ends $0.91$\,dB below.
If the raw PSNR must stay above \adam{}'s final value until the end, the
budget reduction for the other 11 runs is $2.2$--$3.1\times$. The step-cost
bench used $k_{\mathrm{ref}}=16$ and the test runs $k_{\mathrm{ref}}=8$, with the
same probe count. The equal-time lead at $T$ holds for any step cost below
$4.3\times$ \adam{}. Both arms use the step-indexed schedule (decay at step 3000),
read at $T$.
\Cref{fig:supp-video} shows frame 32 at $T/2$ for seed 4096,
using 5000 \adam{} steps and 3300 \fsd{} steps.
The videos are licensed CC BY-NC 3.0.

\begin{table*}[t]
\centering\small
\setlength{\tabcolsep}{3.5pt}
\resizebox{\linewidth}{!}{%
\begin{tabular}{@{}llcccccccc@{}}
\toprule
 & & \multicolumn{2}{c}{Final PSNR (10k steps)} & & & \multicolumn{2}{c}{SSIM} & & \\
\cmidrule(lr){3-4}\cmidrule(lr){7-8}
Clip & Arch & \adam{} & \fsd{} & \fsd{}@$T$ & $\Delta$@$T$ (wins) & \adam{} & \fsd{}@$T$ & $\Delta$final & $T/t_{\fsd{}}$ (per seed) \\
\midrule
Beauty & ReLU+PE & $34.14{\pm}0.17$ & {\boldmath$35.82{\pm}0.09$} & $35.49{\pm}0.07$ & $+1.34{\pm}0.20$ (3/3) & $0.893$ & {\boldmath$0.910$} & $+1.68$ & $4.5, 5.7, 4.8\times$ \\
Beauty & SIREN & $35.68{\pm}0.14$ & {\boldmath$36.16{\pm}1.07$} & $36.48{\pm}0.34$ & $+0.79{\pm}0.48$ (3/3) & $0.909$ & {\boldmath$0.911$} & $+0.48$ & $7.7, 4.8, 5.7\times$ \\
HoneyBee & ReLU+PE & $32.65{\pm}0.12$ & {\boldmath$35.47{\pm}0.08$} & $34.95{\pm}0.06$ & $+2.30{\pm}0.16$ (3/3) & $0.947$ & {\boldmath$0.965$} & $+2.82$ & $5.3, 5.9, 5.6\times$ \\
HoneyBee & SIREN & $28.07{\pm}1.07$ & {\boldmath$31.88{\pm}0.50$} & $30.77{\pm}0.43$ & $+2.70{\pm}0.72$ (3/3) & $0.855$ & {\boldmath$0.921$} & $+3.81$ & $3.1, 2.9, 11.2\times$ \\
\bottomrule
\end{tabular}}
\caption{\textbf{Faster video fitting on held-out clips.}
Mean$\pm$sd across three seeds, PSNR in dB.
$T$ is \adam{}'s training time and $\Delta$ is the paired \fsd{} gain.
The last column divides the full Adam budget by \fsd{}'s time to
the Adam endpoint target.}  %
\label{tab:supp-video}
\end{table*}

\end{document}